\documentclass[a4paper,11pt,twoside,openany,notitlepage]{book}

\makeatletter
\def\bstctlcite{\@ifnextchar[{\@bstctlcite}{\@bstctlcite[@auxout]}}
\def\@bstctlcite[#1]#2{\@bsphack
 \@for\@citeb:=#2\do{%
   \edef\@citeb{\expandafter\@firstofone\@citeb}%
   \if@filesw\immediate\write\csname #1\endcsname{\string\citation{\@citeb}}\fi}%
 \@esphack}
\makeatother

\usepackage[utf8]{inputenc}
\usepackage[T1]{fontenc}
\usepackage{lmodern}
\usepackage{amsmath}
\usepackage{amssymb}
\usepackage{units}
\usepackage{amstext}
\usepackage{amsfonts}
\usepackage{theorem}
\usepackage{textcomp}
\usepackage{array}
\usepackage{multicol}
\usepackage{multirow}
\usepackage{lscape}
\usepackage{xspace}
\usepackage[pdftex]{graphicx}
\usepackage{subcaption}
\usepackage{indentfirst}
\usepackage{latexsym}
\usepackage{setspace}
\usepackage{algorithm}
\usepackage{algorithmic}
\usepackage{makeidx}
\usepackage{vmargin}
\usepackage{float}
\usepackage{enumerate}
\usepackage{verbatim}
\usepackage{floatflt}
\usepackage{rotating}
\usepackage{booktabs}  
\usepackage{longtable}
\usepackage[english]{varioref}
\usepackage[numbers,square]{natbib}
\usepackage{diagbox}
\usepackage{url}
\usepackage{pdfpages}
\usepackage{titlesec}
\usepackage{minitoc}
\usepackage{xcolor,lipsum}
\usepackage[framemethod=tikz]{mdframed}
\usepackage[french,english]{babel}

\definecolor{lightblue}{RGB}{173,216,230}

\newcommand{\bestperf}[1]{\cellcolor{lightblue}\textbf{#1}}

\usepackage{ragged2e}
\usepackage{ae,aecompl}
\usepackage[top=2.5cm, bottom=2cm,
			left=3cm, right=2.5cm,
			headheight=15pt]{geometry}
\usepackage{eso-pic}	
\usepackage{doi}

\definecolor{redTemplate}{RGB}{210,0,37}

\usepackage{hyperref}

\usepackage{fancyhdr}
\usepackage{adjustbox}
\usepackage{colortbl}

\makeindex

\mtcsettitle{minitoc}{Contents}

\begin{document}

\bstctlcite{IEEEexample:BSTcontrol}

\titlespacing*{\chapter}{0pt}{-40pt}{30pt}
\titlespacing*{\section}{0pt}{2ex plus 1ex minus .2ex}{1ex plus .2ex}
\setlength{\parskip}{3pt}
\raggedbottom


\dominitoc
\thispagestyle{empty}
\pagenumbering{gobble}
\newgeometry{
		top=10mm,
		bottom=10mm,
		inner=20mm,
		outer=20mm,
		includehead,
		ignorefoot,
		nomarginpar,
		headsep=5mm,
		footskip=5mm,
	}
\setmarginsrb{5mm}{10mm}{18mm}{5mm}{0mm}{0mm}{0mm}{0mm}
\vspace{-3cm}
\begin{minipage}[t]{0.5\textwidth}
    \centering
    \includegraphics[width=5cm]{images/ensam2}
\end{minipage}%
\begin{minipage}[t]{0.5\textwidth}
    \centering
    \raisebox{-0.5cm}{\includegraphics[width=4.5cm]{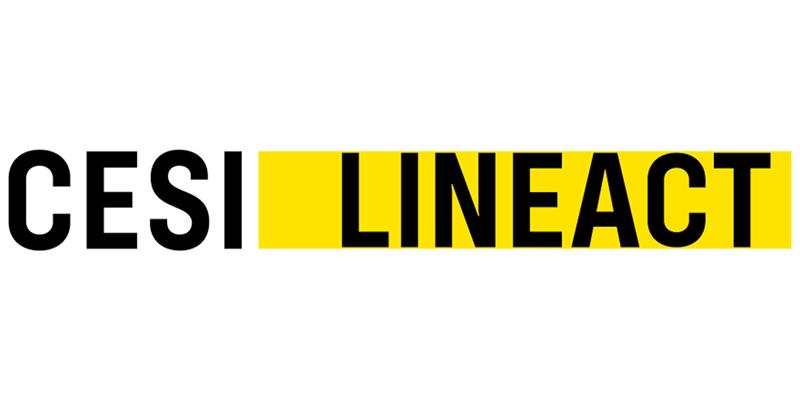}}
\end{minipage}
\vspace{0.5cm}
\makebox[\textwidth][c]{\large\textbf{DOCTORAL SCHOOL OF ENGINEERING SCIENCES (SMI432)}}\par
\vspace{0.1cm}
\makebox[\textwidth][c]{\normalsize\textit{École Doctorale Sciences et Métiers de l'Ingénieur (SMI432)}}\par
\vspace{0.3cm}
\makebox[\textwidth][c]{\large\textbf{CESI LINEACT UR7527 – Dijon Campus}}\par
\vspace{0.4cm}
\makebox[\textwidth][c]{\LARGE\textbf{PhD THESIS}}\par
\vspace{0.3cm}
\makebox[\textwidth][c]{\normalsize\textit{Presented by}: {\large\textbf{Tresor KOFFI}}}\par
\vspace{0.2cm}
\makebox[\textwidth][c]{\normalsize\textit{Defended on}: {\large\textbf{12 December 2025}}}\par
\vspace{0.2cm}
\makebox[\textwidth][c]{\normalsize\textit{to obtain the degree of} {\large\textbf{Doctor of Philosophy (PhD)}} \textit{awarded by}:}\par
\vspace{0.1cm}
\makebox[\textwidth][c]{\large\textbf{L’Ecole Nationale Supérieure d’Arts et Métiers ((ENSAM ParisTech)}}\par
\vspace{0.1cm}
\makebox[\textwidth][c]{\normalsize\textit{Major}: \textbf{Computer Science}}\par
\vspace{0.3cm}
\noindent\hspace{0.5cm}\makebox[\textwidth][c]{
\fcolorbox{redTemplate}{white}{
\parbox{0.95\textwidth}{%
\centering
\vspace{0.2cm}
\Large{\textbf{ACTIVITY RECOGNITION USING MULTIMODAL DATA AND ARTIFICIAL INTELLIGENCE: APPLICATION TO THE DETECTION OF THE IMPACT MOMENT IN HUMAN FALLS}}
\vspace{0.2cm}
}}
}

\vspace{0.3cm}
\makebox[\textwidth][c]{\textbf{\textsc{\normalsize Thesis supervised by:}}}\par
\vspace{0.2cm}
\makebox[\textwidth][c]{\normalsize\textbf{Yohan DUPUIS, Research Director, CESI, HDR}}\par
\vspace{0.1cm}
\makebox[\textwidth][c]{\textbf{\textsc{\normalsize and co-supervised by:}}}\par
\vspace{0.2cm}
\makebox[\textwidth][c]{\normalsize\textbf{Mohammed HINDAWI, Lecturer-Researcher}}\par
\makebox[\textwidth][c]{\normalsize\textbf{Youssef MOURCHID, Lecturer-Researcher}}\par
\vspace{0.8cm}
\makebox[\textwidth][c]{\textbf{\textsc{\normalsize Jury}}}\par
\vspace{0.3cm}
\noindent\makebox[\textwidth][c]{%
\hspace*{1.5cm}%
\footnotesize
\begin{tabular}{@{}p{4cm} p{7.3cm} p{2.6cm}@{}}
\textbf{Mr Paul HONEINE} & \mbox{Full Professor, Université de Rouen Normandie} & Chair \\[0.15cm]
\textbf{Ms Séverine \mbox{DUBUISSON}} & \mbox{Full Professor, Aix-Marseille Université} & Reviewer \\[0.15cm]
\textbf{Ms Enjie GHORBEL} & \mbox{Associate Professor, HDR, University of Manouba} & Reviewer \\[0.15cm]
\textbf{Mr Davy LAROCHE} & \mbox{Full Professor, Université de Bourgogne Europe} & Examiner \\[0.15cm]
\textbf{Mr Yohan DUPUIS} & \mbox{Research Director, CESI} & \mbox{Thesis supervisor} \\[0.15cm]
\textbf{Mr Mohammed HINDAWI} & \mbox{Lecturer-Researcher, CESI} & \mbox{Co-supervisor} \\[0.15cm]
\textbf{Mr Youssef MOURCHID} & \mbox{Lecturer-Researcher, CESI} & \mbox{Co-supervisor} \\
\end{tabular}%
\hspace{0.3cm}%
\raisebox{-1.7cm}{\includegraphics[height=3.8cm]{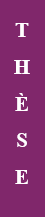}}%
}
\restoregeometry
\pagenumbering{arabic}
\setcounter{page}{2}

\thispagestyle{empty}


\setlength{\baselineskip}{1.5\baselineskip} 
\setlength{\voffset}{0pt}
\setlength{\topmargin}{0pt}
\setlength{\headheight}{30pt}
\setlength{\headsep}{30pt}
\setlength{\textheight}{620pt}
\setlength{\footskip}{30pt}
\setlength{\hoffset}{-15pt}
\setlength{\oddsidemargin}{0pt}
\setlength{\evensidemargin}{0pt}
\setlength{\marginparsep}{10pt}
\setlength{\marginparwidth}{40pt}
\parskip=4pt


\pagestyle{fancy}



\newpage
\thispagestyle{empty}
\null
\vspace{5cm}

\begin{flushright}
\textit{To my father,\\
To my mother,\\
To my sisters,}
\end{flushright}

\vspace{4cm}

\begin{center}
\end{center}

\newpage


\chapter*{Acknowledgements}
\addcontentsline{toc}{chapter}{Acknowledgements}
\adjustmtc
\markright{\MakeUppercase{Acknowledgements}}

\begin{center}
\textit{``A man can receive nothing, except it be given him from heaven.''}\\
\textit{John 3:27 (King James Version)}
\end{center}

\vspace{0.5cm}

This work could never have come to fruition without the contribution and support of many people, to whom I wish to express my deepest gratitude.

First and foremost, I give thanks to the Almighty, Creator of all things, Jesus Christ, for the life, the understanding and the perseverance He granted me throughout this doctoral journey. It is by His grace that I was able to complete this work and overcome the challenges I faced. To Him alone be all the glory.

I would then like to thank my thesis supervisor, Yohan DUPUIS, for his patience, his trust and his valuable contributions throughout these three years. His wise advice and scientific vision were decisive in bringing this work to completion.

I extend my most sincere thanks to my co-supervisors, Youssef MOURCHID and Mohammed HINDAWI, for their rigorous supervision and constant support. I particularly thank Youssef MOURCHID, with whom I spent these last three years on the Dijon campus. I benefited greatly from his proven expertise on the subject, his scientific rigor down to the smallest detail, and his valuable advice, which reached far beyond the academic sphere. Thank you for being an exceptional mentor and guide.

My thanks also go to all my colleagues at CESI Dijon for their kindness and daily support. I especially thank Amine BOHI, with whom I shared countless enriching conversations about everything and nothing\ldots{} Thank you, Amine!

I also wish to express my gratitude to all the interns who succeeded one another in our laboratory in Dijon: Mohammed, Heni, Shaima, Yassine, Aafaf and Nesrine. Our exchanges and discussions were enriching, and their enthusiasm helped create a stimulating and pleasant working atmosphere.

I warmly thank Mourad ZGHAL, regional head of research, for his rigor and his many pieces of advice, which were of great help to me throughout this journey. My thanks also go to Myriam LE MERDY, campus director, for her kindness and support.

Beyond the academic and professional sphere, I thank from the bottom of my heart my friends, who have become brothers and sisters over the years. I am thinking in particular of Cyrille, Léandre, Ask, Elvis, Ticoul, Nathalie, Ezechiel N'DA, Benji, Michael, my cousin Ezechiel, Fabrice Nanou, Nestor, Lampard, Jacques, Zlatan, Hills\ldots{} for their presence and unwavering support. Special thanks go to Jean-Michel KODJANE, whom I consider my mentor and who was the big brother from whom I learned so much during my stay in India. Without him, I might have missed decisive opportunities. I also thank my uncle Mathurin Konan and Iritié Sea, who were present throughout this journey.

My deepest thanks go to my family: my father, my mother and my sisters. Special thanks to my father, whose health is not at its best as this thesis comes to an end, and who has believed in me since I was very young. He had the courage and the vision to send me out of my comfort zone, first to India and then to China, to pursue my higher education, and he spared no effort to ensure that I could receive a quality education. He has always believed in science and in the importance of education, while leaving me free to choose my own path, without ever putting the slightest pressure on me. This thesis is yours too. Thank you, Dad!

To each and every one of you, thank you so much!

\vspace{0.5cm}

\begin{flushright}
\end{flushright}


\chapter*{Abstract}
\addcontentsline{toc}{chapter}{Abstract}
\adjustmtc
\markright{\MakeUppercase{Abstract}}
Global demographic aging is accompanied by a significant increase in falls among elderly people, representing the second leading cause of accidental death in this population. Facing this major public health challenge, this thesis proposes new approaches for precise detection of the impact moment during falls, a critical aspect for effective medical intervention and optimal emergency services mobilization.

Unlike existing systems that focus on global fall detection, our work specifically targets the identification of the exact moment when the body makes contact with the ground. This approach significantly reduces false alarms while optimizing the speed of medical intervention and the efficiency of emergency response.

Our first contribution establishes a robust baseline through the application of classical machine learning techniques combined with standard normalization and rigorous selection of the most discriminant inertial variables, achieving 99.5\% accuracy.

The second contribution consists of improving the UP-Fall dataset by developing optimized preprocessing techniques for inertial data and extracting 3D skeletons from image data, thereby creating a new publicly accessible dataset via Zenodo. This resource integrates precise impact annotations essential for training and evaluating algorithms.

The third contribution presents a hybrid STGCN-GRU-BiLSTM architecture that improves spatio-temporal relationship modeling in 3D skeletal data, outperforming standard approaches through the combination of graph convolutional networks and bidirectional recurrent networks.

Our fourth contribution lies in developing the Hypergraph-Mamba architecture, which integrates hypergraphs with selective state-space models for the first time. This novel approach enables capturing higher-order relationships between joints while efficiently processing temporal sequences with linear complexity. To optimize practical deployment, we developed DistillH-Mamba, a lightweight version using relational knowledge distillation that achieves 97.38\% accuracy with a 73.8\% reduction in inference time, enabling deployment on embedded devices without compromising performance.

Experimental validations conducted on three distinct datasets, our improved UP-Fall dataset, the public UMAFall dataset, and a proprietary dataset demonstrate the robustness and generalization capability of our approaches across different acquisition protocols and populations. These contributions open new perspectives for more accurate, efficient, and accessible medical surveillance systems, significantly contributing to improved fall management in elderly care and optimization of emergency services mobilization.

\textbf{Keywords:} fall detection, impact detection, spatio-temporal graphs, hypergraphs, state-space models, Mamba, relational knowledge distillation, 3D skeletal data, machine learning, deep learning, emergency services, elderly care.
\chapter*{Scientific output}
\addcontentsline{toc}{chapter}{Scientific output}
\adjustmtc
\markright{\MakeUppercase{Scientific output}}

\section*{Publications}

\subsection*{ACL (Articles in international peer-reviewed journals)}
\begin{enumerate}
\item \textbf{T. Y. Koffi}, Y. Mourchid, M. Hindawi, and Y. Dupuis. ``\href{https://link.springer.com/article/10.1007/s41666-025-00215-7}{Impact detection in fall events: Leveraging spatio-temporal graph convolutional networks and recurrent neural networks using 3D skeleton data}.'' \emph{Journal of Healthcare Informatics Research}, vol.~10, no.~1, pp.~209--245, 2026. IF: 3.7, Q1. \\
    DOI: \href{https://doi.org/10.1007/s41666-025-00215-7}{10.1007/s41666-025-00215-7}

    \item \textbf{T. Y. Koffi}, Y. Mourchid, M. Hindawi, and Y. Dupuis. ``\href{https://doi.org/10.1109/JSEN.2025.3620575}{DistillH-Mamba: A hypergraph-Mamba-based knowledge distillation model for efficient impact fall detection}.'' \emph{IEEE Sensors Journal}, vol.~26, no.~10, pp.~14841--14855, 2026. IF: 4.5, Q1. \\
    DOI: \href{https://doi.org/10.1109/JSEN.2025.3620575}{10.1109/JSEN.2025.3620575}
\end{enumerate}

\subsection*{C-ACTI (Papers in international conferences with proceedings)}
\begin{enumerate}
    \setcounter{enumi}{2}
    \item \textbf{T. Y. Koffi}, Y. Mourchid, M. Hindawi, and Y. Dupuis. ``\href{https://ieeexplore.ieee.org/abstract/document/10337682}{Machine learning and feature ranking for impact fall detection event using multisensor data}.'' In \emph{2023 IEEE 25th International Workshop on Multimedia Signal Processing (MMSP)}, pages 1--6. IEEE, 2023. \\
    DOI: \href{https://doi.org/10.1109/MMSP59012.2023.10337682}{10.1109/MMSP59012.2023.10337682}

    \item \textbf{T. Y. Koffi}, Y. Mourchid, M. Hindawi, and Y. Dupuis. ``\href{https://www.spiedigitallibrary.org/conference-proceedings-of-spie/13517/135170R/An-improved-3D-skeletons-UP-Fall-dataset--enhancing-data/10.1117/12.3055191.short}{An improved 3D skeletons UP-Fall dataset: enhancing data quality for efficient impact fall detection}.'' In \emph{Seventeenth International Conference on Machine Vision (ICMV 2024)}, Proc. SPIE 13517, 135170R (24 February 2025). \\
    DOI: \href{https://doi.org/10.1117/12.3055191}{10.1117/12.3055191}

    \item \textbf{T. Y. Koffi}, Y. Mourchid, and Y. Dupuis. ``\href{https://doi.org/10.1109/ICIP61757.2026.11630266}{FLASH: Efficient impact fall detection with unified hypergraph state-space model}.'' In \emph{2026 IEEE International Conference on Image Processing (ICIP)}, Tampere, Finland, September 2026. IEEE. \\
    DOI: \href{https://doi.org/10.1109/ICIP61757.2026.11630266}{10.1109/ICIP61757.2026.11630266}
\end{enumerate}

\subsection*{C-ACTN (Papers in national conferences with proceedings)}
\begin{enumerate}
    \setcounter{enumi}{5}
    \item \textbf{T. Y. Koffi}, Y. Mourchid, M. Hindawi, and Y. Dupuis. ``\href{https://hal.science/hal-05131292}{Vers une approche multimodale basée sur l'apprentissage automatique et profond pour la détection d'impact pendant la chute}'' [Toward a multimodal approach based on machine learning and deep learning for impact detection during falls]. In \emph{ORASIS 2025, French young researchers' conference on computer vision}, ISEN Yncréa Ouest, Le Croisic, France, June 2025. Review paper. \\
    HAL: \href{https://hal.science/hal-05131292}{hal-05131292}
\end{enumerate}

\section*{OR (Research tools)}

\subsection*{Datasets}
\begin{enumerate}
    \setcounter{enumi}{6}
    \item \textbf{T. Y. Koffi}, Y. Mourchid, M. Hindawi, and Y. Dupuis. ``\href{https://zenodo.org/records/12773013}{3D skeleton UP-Fall dataset}.'' Zenodo, 2024. \\
    DOI: \href{https://doi.org/10.5281/zenodo.12773013}{10.5281/zenodo.12773013} \\
    Source code: \url{https://github.com/Tresor-Koffi/3D_skeletons-UP-Fall-Dataset}
\end{enumerate}

\subsection*{Code}
\begin{enumerate}
    \setcounter{enumi}{7}
    \item \textbf{Impact detection with machine learning.} Implementation of classical machine learning algorithms (random forest, SVM, etc.) with variable selection for impact detection. \\
    Source code: \url{https://github.com/Tresor-Koffi/Fall-impact-detection}

    \item \textbf{STGCN-GRU-BiLSTM architecture.} PyTorch implementation of the hybrid architecture combining spatio-temporal graph networks and bidirectional recurrent networks for impact detection on 3D skeletal data. \\
    Source code: \url{https://github.com/Tresor-Koffi/impact-fall-detection-stgcn}

    \item \textbf{Hypergraph-Mamba and DistillH-Mamba architectures.} Advanced architecture combining hypergraphs and state-space models for impact detection, with its lightweight version optimized by relational knowledge distillation for deployment on resource-constrained devices.

    \item \textbf{FLASH.} Implementation of the unified single-matrix hypergraph state-space model for efficient impact fall detection. \\
    Source code: \url{https://github.com/Tresor-Koffi/FLASH-Impact-Fall-Detection}
\end{enumerate}


\chapter*{Résumé}
\addcontentsline{toc}{chapter}{Résumé}
\adjustmtc
\markright{\MakeUppercase{Résumé}}
Le vieillissement démographique mondial s'accompagne d'une augmentation significative des chutes chez les personnes âgées, représentant la deuxième cause de décès accidentels dans cette population. Face à ce défi de santé publique majeur, cette thèse propose de nouvelles approches pour la détection précise de l'instant d'impact lors des chutes, un aspect critique pour une intervention médicale efficace et une mobilisation optimale des services d'urgence.

Contrairement aux systèmes existants qui se concentrent sur la détection globale des chutes, nos travaux visent spécifiquement l'identification du moment exact où le corps entre en contact avec le sol. Cette approche permet de réduire significativement les fausses alarmes tout en optimisant la rapidité d'intervention médicale et l'efficacité de la réponse des services d'urgence.

Notre première contribution établit une base de référence robuste par l'application de techniques d'apprentissage automatique classiques combinées à une normalisation standard et une sélection rigoureuse des variables inertielles les plus discriminantes, atteignant 99,5\% de précision.

La deuxième contribution consiste en l'amélioration du jeu de données UP-Fall par le développement de techniques de prétraitement optimisées pour les données inertielles et l'extraction de squelettes 3D à partir des données images, créant ainsi un nouveau jeu de données publiquement accessible. Cette ressource intègre des annotations d'impact précises essentielles pour l'entraînement et l'évaluation des algorithmes.

La troisième contribution présente une architecture hybride STGCN-GRU-BiLSTM qui améliore la modélisation des relations spatio-temporelles dans les données squelettiques 3D, surpassant les approches standards grâce à la combinaison de réseaux de graphes convolutionnels et de réseaux récurrents bidirectionnels.

Notre quatrième contribution réside dans le développement de l'architecture Hypergraph-Mamba, qui intègre pour la première fois des hypergraphes avec des modèles d'état-espace sélectifs. Cette nouvelle approche permet de capturer des relations d'ordre supérieur entre articulations tout en traitant efficacement les séquences temporelles avec une complexité linéaire. Pour optimiser le déploiement pratique, nous avons développé DistillH-Mamba, une version allégée utilisant la distillation de connaissances relationnelle qui atteint 97,38\% de précision avec une réduction de 73,8\% du temps d'inférence, permettant le déploiement sur dispositifs embarqués sans compromettre les performances.

Les validations expérimentales sur les jeux de données UP-Fall amélioré, UMAFall et un jeu de données propriétaire démontrent la robustesse et la généralisation de nos approches à travers différents environnements d'acquisition. Ces contributions ouvrent de nouvelles perspectives pour des systèmes de surveillance médicale plus précis, efficaces et accessibles, contribuant significativement à l'amélioration de la prise en charge des chutes et à l'optimisation de la mobilisation des services d'urgence.

\textbf{Mots-clés :} détection de chutes, détection d'impact, graphes spatio-temporels, hypergraphes, modèles d'état-espace, Mamba, distillation de connaissances relationnelles, données squelettiques 3D, apprentissage automatique, apprentissage profond, services d'urgence, personnes âgées.


\tableofcontents
\listoftables
\addcontentsline{toc}{chapter}{\listtablename}
\adjustmtc
\listoffigures
\addcontentsline{toc}{chapter}{\listfigurename}
\adjustmtc


\chapter*{Introduction}
\addcontentsline{toc}{chapter}{Introduction}
\adjustmtc
\markright{\MakeUppercase{Introduction}}

\section*{Context and motivation}

Population ageing is a major demographic phenomenon worldwide. According to the World Health Organization, the population aged 65 and over is expected to grow from 727 million in 2020 to about 1.5 billion by 2050 \cite{stewart2015prevalence}. This demographic shift brings considerable public health challenges, in particular regarding the care of older adults and the prevention of risks that threaten their autonomy.
Among these risks, falls are the second leading cause of accidental injury death worldwide among older adults. About one third of people over 65 fall every year \cite{national2022falls}. Falls also have serious consequences such as fractures, head injuries and loss of autonomy. Beyond the immediate physical effect, falls have significant psychological consequences, such as the fear of falling again, which leads to activity restriction, loss of independence and reduced quality of life. The economic cost of falls is also considerable. In the United States, the direct medical cost of falls among older adults is estimated at more than 50 billion dollars per year, while in Europe this cost amounts to about 25 billion euros per year \cite{heinrich2010cost}. Given these major health and economic stakes, the development of effective fall detection and prevention systems is a public health priority.
In this context, the growth of information and communication technologies opens new perspectives for monitoring patients in a connected environment. These technologies make it possible to collect, analyze and transmit health data in real time, which facilitates remote monitoring of people at risk. The Internet of Things (IoT), wearable sensors, smart cameras and artificial intelligence algorithms are the pillars of these advanced monitoring systems. Automatic fall detection in particular is a fast-growing research field that aims to reduce the time to intervention after a fall, limit the severity of injuries and improve the chances of recovery.
However, despite significant progress in this field, many challenges remain. Current fall detection systems often suffer from a high false alarm rate and an inability to determine accurately the moment of impact during a fall \cite{liu2025real}. This limitation is particularly critical, because precise detection of the instant when a person hits the ground would allow faster and better-suited intervention, thereby reducing the risk of complications. Moreover, existing systems generally require substantial computational resources, which limits their large-scale deployment and their integration into embedded devices.
To address these challenges, our research aims to develop new approaches for precise impact detection during falls, by exploiting recent advances in machine learning and deep learning while ensuring a computational efficiency compatible with real-time applications.

\begin{figure}[ht]
\centering
\adjustbox{max width=0.85\textwidth, max height=0.6\textheight, keepaspectratio}{
\includegraphics{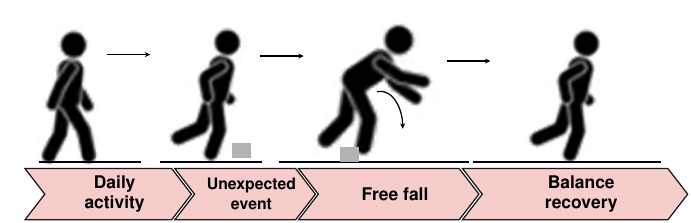}
}
\caption{Balance recovery sequence, illustrating that a loss of balance does not necessarily lead to an impact.}
\label{fig:fall_recovery}
\end{figure}

Figure~\ref{fig:fall_recovery} illustrates a common sequence in which an unexpected event causes a loss of balance, but the person manages to recover and avoids falling. This situation accounts for most balance perturbations and highlights a major challenge for automatic detection systems.

\begin{figure}[ht]
\centering
\adjustbox{max width=0.85\textwidth, max height=0.6\textheight, keepaspectratio}{
\includegraphics{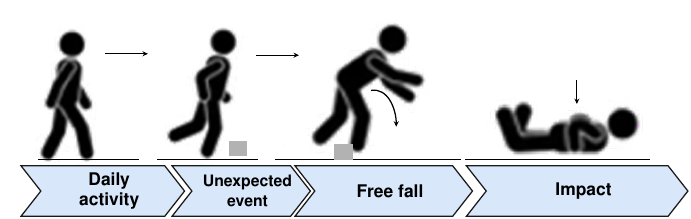}
}
\caption{The four phases of a fall event ending in an impact, namely daily activity, unexpected event, free fall and impact.}
\label{fig:fall_phases}
\end{figure}

Conversely, Figure~\ref{fig:fall_phases} illustrates the four distinct phases of a fall event that actually ends in an impact. These are the normal daily activity, the unexpected event that triggers the loss of balance, the free-fall phase itself, and the final instant of impact with the ground. This sequential decomposition helps understand the temporal dynamics of fall events and identify the critical moments for automatic detection.
This fundamental distinction between balance recovery and a fall with impact justifies our specific focus on impact detection rather than simple imbalance detection. Many existing systems fail to make this crucial distinction and raise false alarms during episodes of successful balance recovery.
While existing detection systems generally treat the free-fall and impact phases as a single global event, our research focuses specifically on the instant of impact within this sequence. This fine-grained approach separates simple losses of balance and free-fall phases (which can sometimes be recovered by catching reflexes) from actual impacts with the ground, the critical moment when the body actually comes into contact with the surface.
This precise temporal distinction offers several advantages. It significantly reduces false alarms by avoiding alerts during temporary losses of balance. It speeds up medical intervention by identifying the exact moment that requires assistance. It also improves the efficiency of the emergency response through a precise temporal localization of the critical event.

\section*{Problem statement and scientific challenges}

Fall detection raises considerable challenges, particularly when the goal is to identify precisely the moment of impact, that is the exact instant when the body comes into contact with the ground. This specific problem raises several scientific challenges that our research aims to address.
First, the quality and availability of training data are a major obstacle to developing robust impact detection models. Existing fall detection datasets have several critical limitations. Their availability remains limited, particularly for data involving older adults, because of privacy and ethical constraints \cite{altawalbeh2020ethical}. The available datasets also often suffer from labeling and annotation problems. For example, in the UP-Fall dataset \cite{martinez2019up}, some files labeled as ``falls'' actually contain non-fall sequences, that is losses of balance that do not lead to an impact with the ground. This labeling inconsistency compromises model training and can degrade performance. Moreover, most existing datasets do not provide precise annotations of the exact impact instant, although this information is crucial for our problem.

Second, precise impact detection during a fall faces the complexity and variability of movement patterns. Unlike other human activities that follow relatively predictable movement sequences, falls are sudden, unpredictable and varied \cite{stergiou2011human}. The dynamics of a fall can differ according to many factors, such as age, the physical condition of the person, the cause of the fall (slip, trip, faintness), the direction of the fall (forward, backward, lateral) or the environment in which it occurs. This variability makes modeling and automatic detection of the precise impact instant particularly difficult.

Third, expert approaches based on predefined thresholds quickly reach their limits. These methods rely on accelerometer thresholds and compare sensor values with predefined limits to determine whether a fall has occurred \cite{bourke2008threshold}. Although they are simple to implement, they often generate a high number of false positives, confusing daily activities (such as sitting down quickly, bending over or picking up an object from the floor) with falls, and they miss slower dynamics. These approaches are also unable to distinguish the different phases of a fall, in particular the precise moment of impact.

Fourth, classical machine learning methods also have significant limitations. Although they generally outperform threshold-based approaches in accuracy, they rely heavily on manual extraction of relevant variables, a laborious and often subjective process \cite{hellmers2023comparison, bartz2024bed}. These methods also struggle to capture the complex temporal dependencies of fall sequences, and more specifically the patterns that are specific to the impact.

Fifth, although deep learning has shown promising results in fall detection, existing architectures are not specifically designed for precise impact detection. Convolutional (CNN) and recurrent (RNN) networks have been widely used, but their application to identifying the impact moment remains limited \cite{noor2024survey}. Spatio-temporal graph convolutional networks (ST-GCN) were an advance because they model the structure of the human body as a graph \cite{dong2025hfgcn}, but these models are limited to pairwise relationships between joints \cite{keskes2021vision}. This proves insufficient to capture the complex dynamics of a fall, in which several joints interact simultaneously \cite{huang2024synchronized,wang2022skeleton,zhou2024attention}.

Finally, a major scientific challenge lies in the trade-off between detection accuracy and computational efficiency. The best-performing deep learning models are generally also the most complex and the most resource-hungry, which limits their deployment on embedded devices or in real-time constrained systems \cite{taylor2018adaptive}. This challenge is all the more crucial in connected health, where impact detection must be not only reliable but also fast enough to allow immediate intervention.

To address these scientific challenges, our research aims to develop a multimodal approach able to detect the impact instant precisely during a fall while ensuring a computational efficiency compatible with real-time applications.

\section*{Objectives and contributions of the thesis}

In this scientific context and given the challenges identified, this thesis pursues several interconnected objectives and makes significant contributions to fall detection, with a particular focus on precisely identifying the impact, when the person comes into contact with the ground. The main contributions of this research are the following.

\begin{enumerate}
\item \textbf{Machine learning and feature selection for impact detection.} \\
    Our first contribution explores classical machine learning techniques combined with a variable weighting and selection method. This approach allowed us to assess the relative importance of the sensor variables and then to select the most relevant ones for impact detection. This work established a solid baseline for impact detection and highlighted the most relevant features to exploit in this context.

\item \textbf{Improvement of the UP-Fall dataset for better data quality.} \\
Our second contribution enriches and improves the UP-Fall dataset \cite{martinez2019up}, a multimodal reference resource for fall detection. First, we developed preprocessing techniques for the existing inertial data in order to label impact instants correctly. Second, we built 3D skeletal data from the images of the UP-Fall dataset \cite{martinez2019up} and labeled them to create a new UP-Fall 3D skeleton dataset dedicated to impact detection. We made it publicly available on Zenodo (\nolinkurl{https://zenodo.org/records/12773013}) to support the reproducibility of our results and contribute to future advances in the fine-grained detection of fall phases.

    \item \textbf{A hybrid architecture based on spatio-temporal graphs and recurrent networks for impact detection.} \\
    To overcome the limitations of standard graph convolutional networks, we developed a hybrid architecture that improves the modeling of spatio-temporal relationships in 3D skeletal data. This approach combines the advantages of graph convolutional networks and bidirectional recurrent networks to capture complex spatio-temporal dependencies. This contribution significantly improved the accuracy of impact detection during falls.

\item \textbf{An approach combining hypergraph networks and state-space models with relational knowledge distillation for impact detection.}\\
    Our main contribution is a new architecture that, for the first time, integrates hypergraphs with state-space models for impact detection during falls. Unlike standard graphs limited to pairwise relationships, hypergraphs capture higher-order relationships between multiple joints, and the state-space model processes temporal sequences efficiently with linear complexity. We also developed a lightweight version that uses relational knowledge distillation to preserve the essential spatio-temporal relationships, allowing deployment on resource-limited devices without compromising accuracy.

\end{enumerate}

Together, these contributions directly address the scientific challenges identified by proposing advanced technical solutions for precise impact detection during falls, while ensuring a computational efficiency compatible with real-time applications. Our progressive approach, from establishing a baseline to optimizing models through knowledge distillation, offers a complete and coherent methodology for tackling this complex challenge.

\section*{Thesis outline}
This thesis is organized into five main chapters that reflect the logical progression of our research and the evolution of our contributions.

\textbf{Chapter~\ref{chap:sota}} presents a state of the art of fall detection techniques. We examine expert approaches based on inertial sensors and vision, as well as machine learning and deep learning methods. Particular attention is paid to the theoretical foundations of hypergraphs and state-space models (Mamba), and to knowledge distillation techniques. The chapter ends with a synthesis of the scientific challenges that our research aims to overcome.

\textbf{Chapter~\ref{chap:ml}} presents our first contribution on machine learning and the selection of inertial sensor variables for impact detection. We detail our approach based on random forest and feature weighting, together with the analysis of the results and the identification of the most discriminative variables, in order to establish a solid baseline for impact detection during falls.

\textbf{Chapter~\ref{chap:data}} is devoted to the presentation and preprocessing of the data. It introduces our second contribution, the improvement of the UP-Fall dataset. We detail the preprocessing techniques developed to label impact instants precisely in the inertial data, validated quantitatively by confusion matrices that show a significant improvement in annotation accuracy. We then present the construction of a new 3D skeletal dataset, built from the image sequences and specifically dedicated to impact detection. This new dataset is compared with existing datasets to highlight its added value for precise detection of the impact moment during a fall.

\textbf{Chapter~\ref{chap:stgcn}} presents our third contribution, a hybrid architecture based on spatio-temporal graph approaches for skeletal data analysis. We describe the model, its implementation, and analyze its performance against existing approaches, showing the improvements it brings to the modeling of spatio-temporal relationships.

\textbf{Chapter~\ref{chap:hmamba}} presents our main contribution, the development of hybrid models combining hypergraphs and state-space models for impact detection. We also detail the version optimized by relational knowledge distillation. The experimental results, compared with the state of the art, show the superior performance obtained.

Finally, the thesis concludes with a synthesis of our contributions, putting into perspective their scientific impact and their potential to improve medical monitoring systems and the management of falls.

\chapter{State of the art}
\label{chap:sota}
\minitoc
\newpage
This literature review presents the main approaches to fall detection. Although most existing work focuses on detecting fall events as a whole, we analyze all of these approaches by examining their potential and their limitations for precise impact detection. We organize this state of the art into three broad categories, namely sensor-based expert techniques, approaches based on classical machine learning, and methods relying on deep learning. This structure follows the evolution of the solutions proposed in the field and identifies their respective limitations, particularly regarding precise detection of the impact moment.
\begin{center}
\adjustbox{max width=0.8\textwidth, max height=0.6\textheight, keepaspectratio}{
\includegraphics[width=\textwidth]{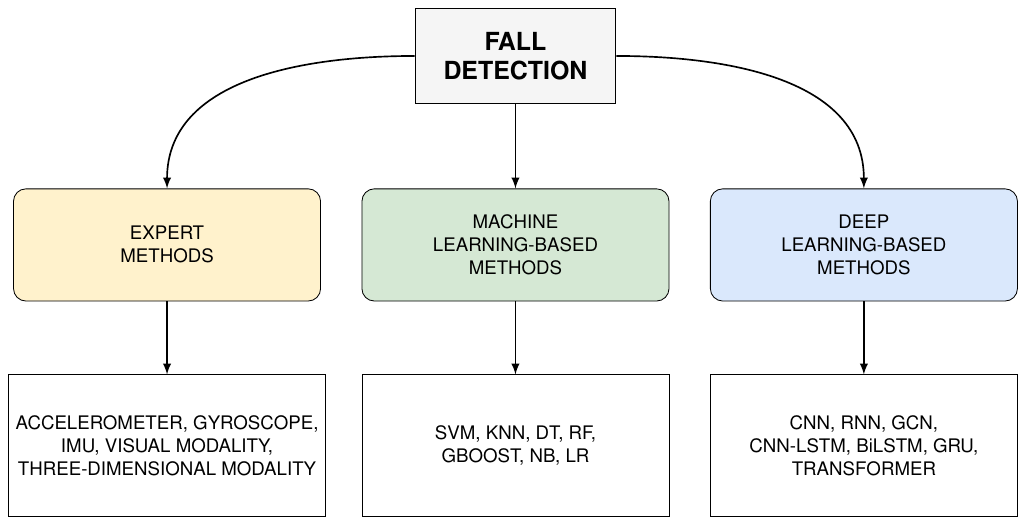}
}
\captionof{figure}{Different fall detection methods.}
\label{fig:methods_overview}
\end{center}

\section{Sensor-based expert approaches}
Expert fall detection approaches rely mainly on different types of sensors to measure body movements and identify the patterns that characterize falls. The general principle consists in continuously analyzing the sensor signals and comparing the measured values (acceleration, angular velocity, orientation, etc.) with predefined thresholds or reference models in order to distinguish falls from normal daily activities. When the measured parameters exceed certain critical thresholds, the system raises an alert. This section presents the main types of sensors used and their applications in this context.

\begin{center}
\adjustbox{max width=0.95\textwidth, max height=2\textheight, keepaspectratio}{
\includegraphics{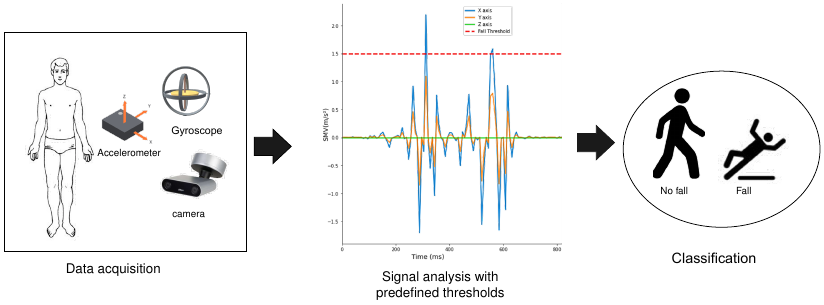}
}
\captionof{figure}{Principle of threshold-based fall detection, covering data acquisition, analysis of inertial signals and classification (fall or no fall).}
\label{fig:threshold}
\end{center}

\subsection{Accelerometers}
Accelerometers are among the most widely used sensors for fall detection. They measure linear acceleration along three axes ($x$, $y$, $z$), which captures body movements in three-dimensional space \cite{ramachandran2020survey}. Accelerometer-based approaches generally rely on the analysis of the acceleration magnitude, the Signal Magnitude Vector (SMV), computed as
\begin{equation}
\text{SMV} = \sqrt{a_x^2 + a_y^2 + a_z^2}
\end{equation}
where $a_x$, $a_y$ and $a_z$ are the acceleration components along the three axes.

The detection principle consists in identifying patterns that characterize falls, in particular an acceleration peak (often related to the free-fall phase) followed by a period of relative immobility corresponding to lying on the ground \cite{aphairaj2019fall}. Simple thresholding algorithms compare the SMV with predefined values, typically between 1g and 1.6g, to detect the occurrence of a fall \cite{bourke2008threshold}.
These sensors offer several advantages. They are compact, inexpensive, consume little energy and can be integrated into wearable devices such as watches, wristbands or smartphones \cite{chen2019intelligent}. However, they also have significant limitations, notably their sensitivity to sudden movements unrelated to falls (stumbling, sitting down quickly or being startled), which can generate false positives. In addition, methods based only on accelerometers often struggle to identify the precise moment of impact during a fall, because they only capture the local movements of the point where the sensor is attached.

\begin{center}
\adjustbox{max width=0.6\textwidth, max height=2\textheight, keepaspectratio}{
\includegraphics{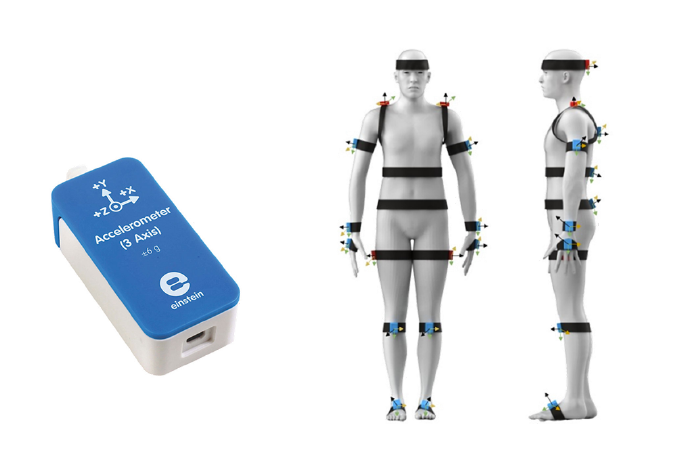}
}
\captionof{figure}{Triaxial accelerometers and their placement for fall detection\\ (source: \cite{aqueveque2023utilizing}).}
\label{fig:accel}
\end{center}

\subsection{Gyroscopes}
Gyroscopes complement accelerometers by measuring angular velocity along the three rotation axes, which makes it possible to detect rotations of the human body \cite{luinge2005measuring}. The detection principle relies on identifying rapid changes in orientation that characterize falls, especially large trunk rotations during loss of balance \cite{huynh2015optimization}.

This gyroscopic information is particularly useful to distinguish different types of falls (forward, backward, lateral) and to separate falls from other daily activities involving fast movements without significant rotation.
Combining accelerometers and gyroscopes significantly improves detection accuracy compared with approaches using accelerometers alone, notably by reducing false positives related to activities with large accelerations but no rotation \cite{li2009accurate}. However, this combination remains limited in its ability to identify the moment of impact precisely, because it only captures the movements of the point where the sensor is attached and provides no information on the overall body configuration.

\begin{figure}[ht]
\centering
\includegraphics[width=0.6\textwidth]{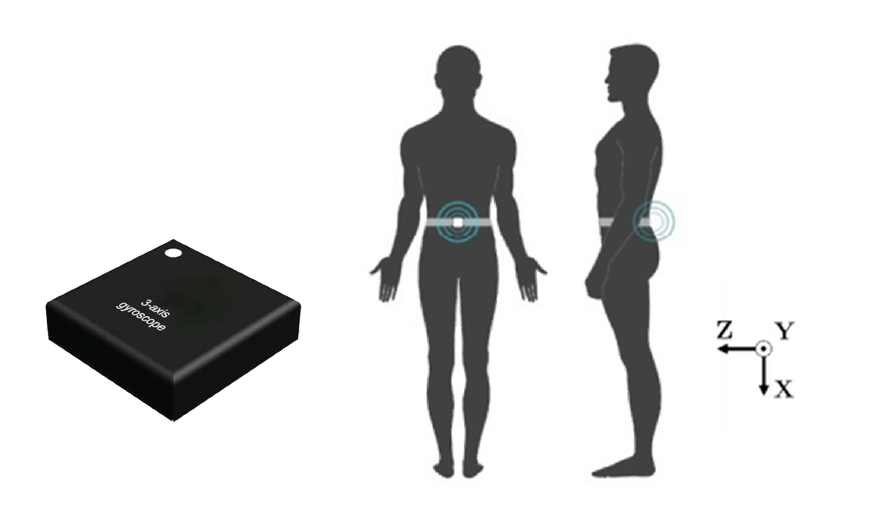}
\caption{Triaxial gyroscopes and their placement for fall detection \\(source: \cite{freeman2018instrumented}).}
\label{fig:gyro}
\end{figure}

\subsection{Inertial measurement units (IMU)}
IMUs generally integrate triaxial accelerometers, triaxial gyroscopes and sometimes magnetometers in a single device, which provides a complete measurement of motion in three-dimensional space \cite{semwal2023tracking}. This multimodal approach allows a richer characterization of body dynamics during a fall by combining linear acceleration, angular velocity and magnetic orientation \cite{yan2017accurate}.
IMU-based detection relies on the fusion of the data from the integrated sensors. IMU-based systems have shown better performance in distinguishing falls from daily activities, with generally lower false positive rates \cite{tang2024synthetic}. Nevertheless, they remain limited by their local view of motion and by their difficulty in capturing the complex relationships between body parts during a fall \cite{lin2023fall}. Moreover, precise identification of the impact instant remains problematic, since these systems only analyze the behavior of the body segment to which they are attached.

\begin{center}
\adjustbox{max width=0.6\textwidth, max height=2\textheight, keepaspectratio}{
\includegraphics{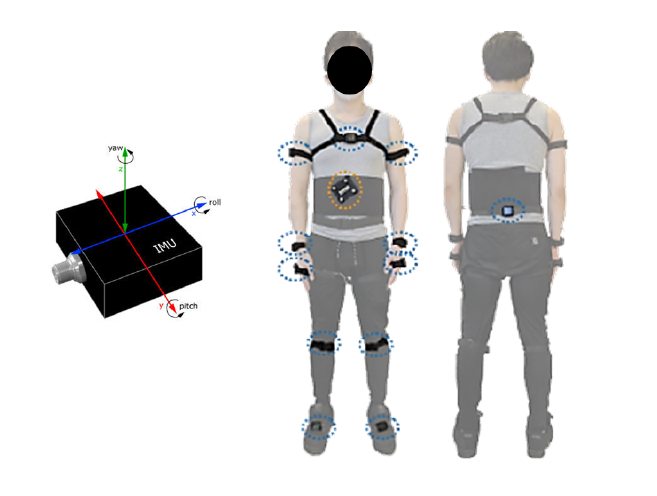}
}
\captionof{figure}{Triaxial IMUs and their placement for fall detection (source: \cite{gao2023modeling}).}
\label{fig:imu}
\end{center}

\subsection{Visual modalities}
\begin{figure}[htbp]
\centering
\includegraphics[width=0.65\textwidth]{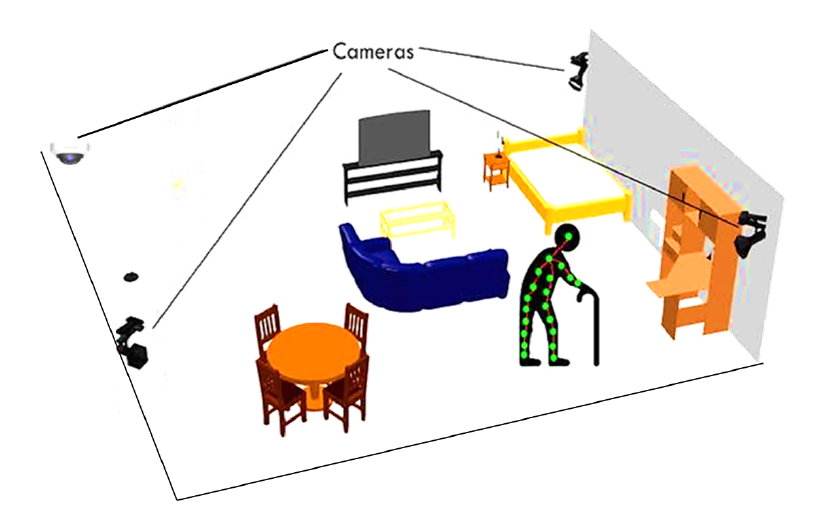}
\caption{Typical configuration of a visual monitoring system for fall detection, showing camera layout, sensor positioning and environment setup (source: \cite{wang2020possible}).}
\label{modalites_visuelles}
\end{figure}

Vision-based approaches use conventional RGB cameras or depth cameras to analyze body movements and detect falls through image processing. As illustrated in Figure~\ref{modalites_visuelles}, these systems can integrate different types of visual sensors for complete monitoring of the home environment.

These systems analyze temporal variations of the human silhouette, changes in the position of the center of gravity, and changes in body shape \cite{khalili2022elderly}. RGB cameras allow a global observation of movement without requiring any wearable device, by analyzing image sequences to identify the visual patterns that characterize falls. Processing techniques include detecting abrupt posture changes, analyzing the trajectory of the center of mass, and identifying abnormal positions (a person lying on the ground).

Depth cameras (such as Kinect sensors) enrich the analysis with three-dimensional information about the scene, which allows a better estimation of distances and body volumes. Infrared and dome cameras complete this monitoring with night vision and wider angular coverage. This modality offers greater robustness to lighting variations but remains sensitive to occlusions and requires optimal sensor placement.

Although these systems have the advantage of observing the whole body, they suffer from important limitations, including sensitivity to lighting conditions, vulnerability to occlusions, and difficulty in identifying the moment of impact precisely during a fall, particularly in complex environments.

\subsection{Three-dimensional data modalities}
\begin{figure}[htbp]
\centering
\includegraphics[width=\textwidth]{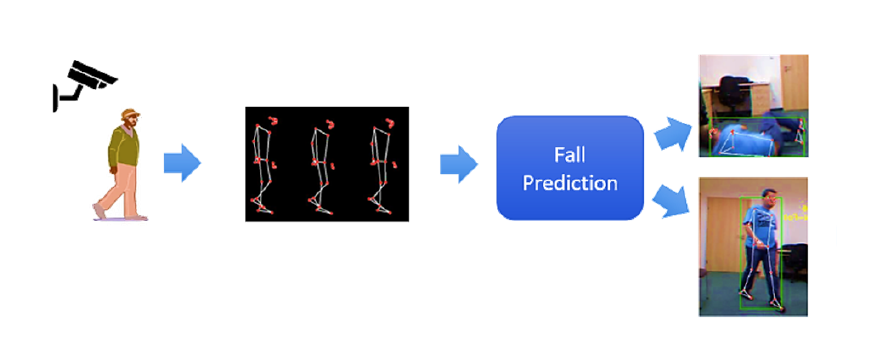}
\caption{3D skeleton-based fall detection architecture, covering video acquisition by camera, 3D skeleton extraction, analysis by prediction algorithms and classification of fall events (source: \cite{lau2022fall}).}
\label{fig:donnees_3d}
\end{figure}

Approaches based on 3D data exploit three-dimensional skeletal representations of the human body, obtained either by pose estimation from images or by dedicated motion capture systems. Figure~\ref{fig:donnees_3d} illustrates the complete pipeline of this approach, from video acquisition to fall prediction.
3D skeletal data represent the human body as a set of connected joints in three-dimensional space \cite{huang2018video}. This structured representation allows the analysis of spatial relationships between body parts and of their temporal evolution during movement. As shown in the figure, modern pose estimation systems (such as MediaPipe and OpenPose) can automatically extract this information from standard video streams \cite{chang2021pose}, turning image sequences into skeletal representations usable by classification algorithms.

This modality offers several advantages, namely a compact and structured representation of movement, invariance to lighting conditions once extracted, and the ability to model anatomical relationships between joints. It enables a fine-grained analysis of postural configurations and of the dynamic transitions that characterize fall events, as illustrated by the different output scenarios of the prediction system.

However, the quality of skeletal data depends strongly on the accuracy of pose extraction, which can be affected by partial occlusions, loose clothing or the presence of several people in the scene.

\subsection{Common limitations and need for advanced approaches}

Despite their respective contributions, these expert approaches share fundamental limitations for precise detection of the impact instant. Inertial sensors only provide a local view of movement, visual data are vulnerable to environmental conditions, and 3D representations depend on extraction quality.
More critically, these expert methods generally process each modality independently and apply relatively simple statistical processing, which limits their ability to capture the complex dynamics and multi-scale relationships that characterize fall events. This limitation motivates the development of new approaches based on machine learning and deep learning, able to exploit these modalities jointly and to model the complex interactions required for precise impact detection.

\section{Machine learning approaches}

Given the limitations of methods based on expert knowledge and threshold-based signal processing, machine learning techniques have emerged as more flexible and robust alternatives. They can exploit various data modalities, from accelerometer and gyroscope signals to RGB image sequences.

Camera-based vision systems illustrate this evolution toward more advanced approaches well. Unlike inertial sensors, which only provide local measurements, cameras offer a global observation of the body and of its interaction with the environment, by analyzing temporal variations of the human silhouette, the position of the center of gravity or changes in body shape \cite{khalili2022elderly}. They have the advantage of a complete view of movement and of not requiring any worn device, but they remain limited by their sensitivity to lighting conditions, their vulnerability to occlusions and their difficulty in identifying the moment of impact precisely.

In this context, machine learning approaches are of particular interest. Their ability to integrate a large number of variables simultaneously makes it possible to detect complex patterns that characterize falls, beyond the constraints of methods relying on simple thresholds. This section presents the main algorithms used specifically for fall detection.

\begin{center}
\adjustbox{max width=0.9\textwidth, max height=2\textheight, keepaspectratio}{
\includegraphics{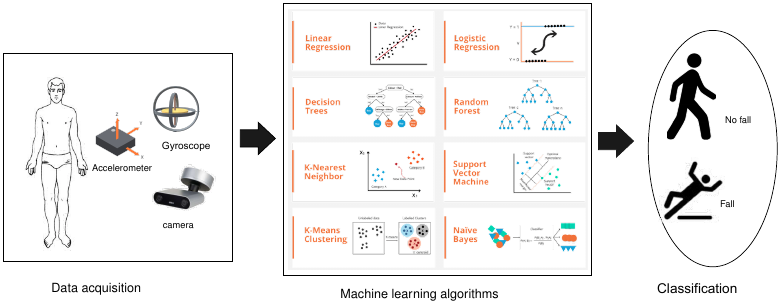}
}
\captionof{figure}{General architecture of machine learning-based fall detection systems, with multimodal sensors, feature extraction and classification by different algorithms.}
\label{fig:ml_general}
\end{center}

\subsection{Support Vector Machines (SVM)}
SVMs have been successfully applied to fall detection using various data sources. These models seek an optimal hyperplane that separates fall instances from normal activities in a high-dimensional feature space \cite{doukas2007patient, alizadeh2021support}.
Droghini et al. \cite{droghini2017combined} used SVMs to develop a fall detection system based on wearable sensors and showed their effectiveness, particularly when combined with a relevant selection of features extracted from inertial sensor data.
The robustness of SVMs to high-dimensional data and their ability to handle non-linear decision boundaries (through kernels) make them attractive methods for fall detection \cite{baldomero2021robust}.

\subsection{K-Nearest Neighbors (KNN)}
The KNN algorithm classifies a new observation according to the classes of its k nearest observations in the feature space. In fall detection, KNN has shown remarkable performance, reaching up to 99\% accuracy in some studies \cite{liu2010fall}.
Putra et al. \cite{palmerini2020accelerometer} explored the use of KNN for fall detection from accelerometer data, with an emphasis on dimensionality reduction to improve computational efficiency without compromising accuracy.
The conceptual simplicity of KNN and its ability to capture local patterns make it an attractive approach \cite{puthukulangara2024comparative}. However, in the context of fall detection, KNN has important limitations. Its performance degrades with the high dimensionality of multimodal data (inertial sensors, visual data), and its sensitivity to the choice of distance metric can affect the distinction between movement types (falls versus similar daily activities). In addition, KNN struggles to capture the temporal dependencies that are crucial to distinguish the successive phases of a fall event, which limits its effectiveness for precise impact detection without appropriate feature preprocessing.

\subsection{Decision trees (DT)}
Decision trees are an intuitive and easily interpretable method for fall classification. These algorithms recursively partition the feature space into regions, where each partition is determined by simple decision rules based on feature values \cite{leu2017fall}.
In fall detection, decision trees have been used to model explicit decision rules based on acceleration values, body orientation or postural changes \cite{leu2017fall}. Their main advantage lies in their interpretability, which allows researchers and practitioners to understand easily the criteria used to classify an activity as a fall \cite{fong2023factors}.
However, individual decision trees often tend to overfit and are highly sensitive to small variations in the training data. Moreover, their rigid structure can limit their ability to capture complex patterns or subtle non-linear relationships, which are essential to distinguish some falls from daily activities with similar dynamics.

\subsection{Random forest (RF)}
RF is an ensemble method that builds multiple decision trees during training and outputs the class that is the mode of the classes predicted by the individual trees \cite{kianoush2023random}. This approach significantly improves robustness and accuracy compared with individual decision trees by reducing overfitting.
In fall detection, RF has shown remarkable performance \cite{kim2019fall}. Its advantage lies in its ability to handle heterogeneous features efficiently and to provide feature importance measures, which helps identify the signals most relevant to fall detection \cite{gonzalez2025predicting}.
Moreover, RF naturally provides an estimate of the classification probability, which can be crucial to adjust the trade-off between sensitivity and specificity in fall detection applications, where minimizing false negatives (undetected falls) is particularly important.
However, random forest has some limitations for fall detection. The algorithm processes each feature vector independently, without modeling temporal relationships between consecutive samples. Although temporal information can be introduced through feature engineering (sliding windows, derived features), this approach remains limited for capturing the complex dynamics of fall sequences, particularly for identifying the precise moment of impact.

\subsection{Gradient Boosting (GBOOST)}
\textit{Gradient Boosting} is an ensemble technique that builds predictive models from a set of weak learners, typically decision trees. Unlike random forest, which builds trees in parallel, Gradient Boosting builds them sequentially, with each new tree correcting the errors of the previous ones.
This approach has shown promising results for fall detection, particularly its XGBoost (Extreme Gradient Boosting) variant, known for its high performance and computational efficiency \cite{monson2024extreme}. The ability of GBOOST to capture complex non-linear relationships in the data makes it well suited to identifying the subtle patterns that separate falls from daily activities \cite{cahoolessur2020fall}.
However, this method has some limitations. Its sequential construction makes it prone to overfitting, especially in the presence of noise or class imbalance. Moreover, like other classical methods, GBOOST does not account for temporal dependencies between successive observations, which limits its effectiveness for analyzing the temporal dynamics of a fall, in particular for precise impact detection.

\subsection{Naive Bayes (NB)}
The \textit{Naive Bayes} algorithm applies Bayes' theorem with the ``naive'' assumption of conditional independence between features. Despite this simplification, it has proven surprisingly effective in many applications, including fall detection.
Its main advantage lies in its simplicity and computational efficiency, which make it particularly suitable for real-time applications on resource-constrained devices. In fall detection, Naive Bayes has been used successfully on accelerometer and inertial sensor data, offering acceptable performance with low algorithmic complexity \cite{hassan2023cost}.
However, Naive Bayes has significant limitations for fall detection. Its conditional independence assumption is often violated in human motion data, where the signals from different sensors and joints are strongly correlated. This limitation is particularly problematic for impact detection, where the complex interactions between body parts are crucial.

\subsection{Logistic regression (LR)}
Despite its simplicity, logistic regression has been widely used for fall detection. It models the probability of class membership as a function of the explanatory variables, using the sigmoid function to turn a linear combination of features into a probability \cite{igual2013challenges}. In several comparative studies, logistic regression has served as a baseline to evaluate more complex approaches. It has the advantage of being computationally efficient and less prone to overfitting when data are limited.

\section{Deep learning approaches}

The advent of deep learning marked a major turning point in fall detection by transforming the way features are learned and exploited to capture complex spatio-temporal dependencies. Unlike classical machine learning methods, which require manual, expert-driven extraction of descriptors from raw data, deep architectures integrate representation learning directly into the optimization process.
This \textit{end-to-end} approach allows deep neural networks to process raw multimodal data directly, such as inertial sensor time series, RGB or depth image sequences, 3D skeletal representations, or combinations of these sources, and to learn automatically the optimal features for the detection task. The algorithm thus discovers complex patterns and non-linear relationships that human expertise could hardly identify or formalize explicitly.
As illustrated in Figure~\ref{fig:dl_general}, the general deep learning architecture stands out by its ability to process multimodal acquisition data directly (cameras, accelerometers, gyroscopes) through a deep learning algorithm that jointly learns the relevant representations and the classification function. This integration enables a global optimization of the detection system, in which each layer of the network adapts to the specific needs of the fall detection task.

This section presents the main deep neural network architectures applied to fall detection, highlighting their respective advantages and the challenges they raise, particularly for precise detection of the impact instant.

\begin{center}
\adjustbox{max width=0.9\textwidth, max height=2\textheight, keepaspectratio}{
\includegraphics{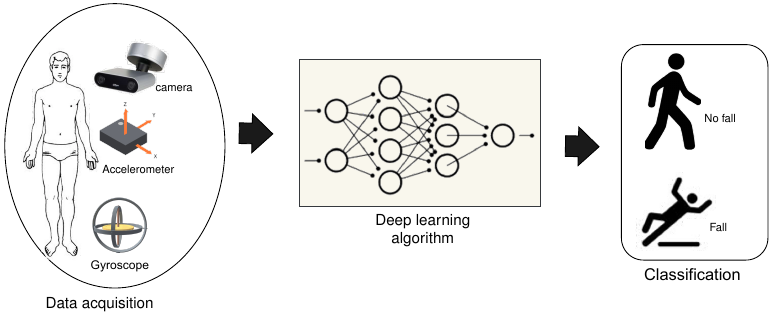}
}
\captionof{figure}{General architecture of deep learning approaches for fall detection.}
\label{fig:dl_general}
\end{center}

\subsection{Convolutional neural networks (CNN)}

Convolutional Neural Networks (CNNs) have deeply transformed image and signal processing thanks to their ability to extract hierarchical features automatically at different levels of abstraction \cite{zhao2024review}. In fall detection, CNNs have been widely adopted for their effectiveness in analyzing both temporal signals from inertial sensors and visual data captured by RGB or depth cameras.
These architectures avoid manual feature extraction by learning directly from raw data. CNNs can thus identify abnormal postures in individual images and detect the body dynamics that characterize a fall by analyzing image sequences \cite{carlos2024human, alanazi2022human}.
However, despite their effectiveness for spatial analysis, CNNs have limitations for precise detection of the impact phase. Their ability to model temporal dependencies remains limited, which can reduce their accuracy in identifying the exact moment of impact.
\begin{center}
\adjustbox{max width=1\textwidth, max height=2\textheight, keepaspectratio}{
\includegraphics{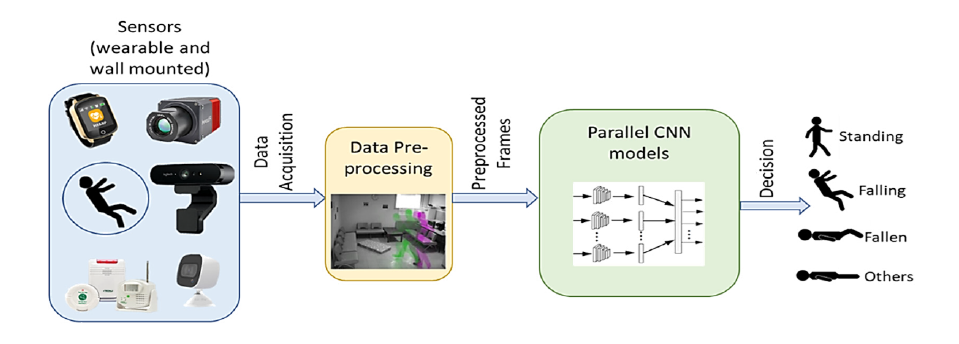}
}
\captionof{figure}{General architecture of CNN-based fall detection systems, with multimodal acquisition, data preprocessing and classification by parallel CNN models (source: \cite{alanazi2023robust}).}
\label{fig:cnn}
\end{center}

\subsection{Recurrent neural networks (RNN)}

\begin{figure}[ht]
\centering
\adjustbox{max width=0.9\textwidth, max height=2\textheight, keepaspectratio}{
\includegraphics{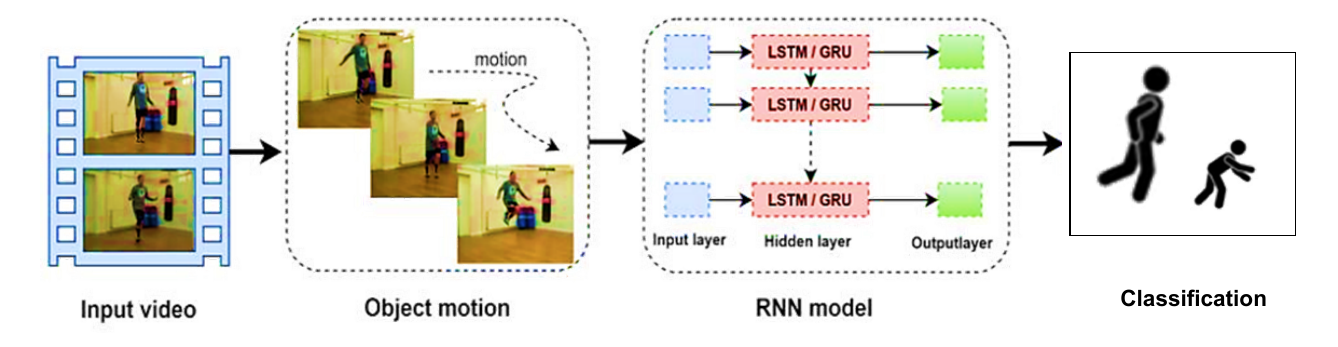}
}
\caption{General architecture of RNNs for fall detection, with sequential video processing, motion extraction and classification by LSTM or GRU models (source: \cite{muhamad2023comparative}).}
\label{fig:rnn_architecture}
\end{figure}

Recurrent Neural Networks (RNNs), and especially their LSTM (\textit{Long Short-Term Memory}) and GRU (\textit{Gated Recurrent Unit}) variants, are specifically designed to process temporal sequences. These architectures maintain an internal state that can capture long-term temporal dependencies, which makes them particularly suitable for analyzing signals during a fall \cite{al2024rnn}.
As illustrated in Figure~\ref{fig:rnn_architecture}, the RNN approach to fall detection follows a sequential architecture. Input video sequences are first processed to extract motion information about objects (people), and these temporal data are then analyzed by a multilayer RNN model using LSTM or GRU units. This architecture captures the complex temporal patterns that characterize fall events through the input, hidden and output layers of the recurrent network.
For fall detection, RNNs can model the temporal evolution of signals, which can help identify patterns characteristic of the impact \cite{butt2022fall}. The main advantage of this approach is its ability to process variable-length sequences and to keep a memory of past events, which is essential to place current movements within the global dynamics of the sequence. These architectures have shown a strong ability to distinguish falls from other similar dynamic activities, thanks to their modeling of temporal dependencies.
However, RNNs have some limitations for fall detection. Their sequential processing limits parallelization, which leads to long training and inference times that are problematic for real-time applications. Moreover, despite the improvements brought by LSTM and GRU, they can still suffer from vanishing gradients on very long sequences.

For impact detection specifically, standard RNNs do not explicitly model the graph structure of the human skeleton. Although they can process all joints simultaneously, they treat them as an unstructured vector rather than as a set of nodes linked by anatomical connections. This limitation reduces their ability to exploit the biomechanical constraints that characterize multi-joint coordination during ground contact, which motivates the graph-based approaches presented in the following sections.

\subsection{Hybrid architectures}

\begin{figure}[ht]
\centering
\adjustbox{max width=1.2\textwidth, max height=2\textheight, keepaspectratio}{
\includegraphics{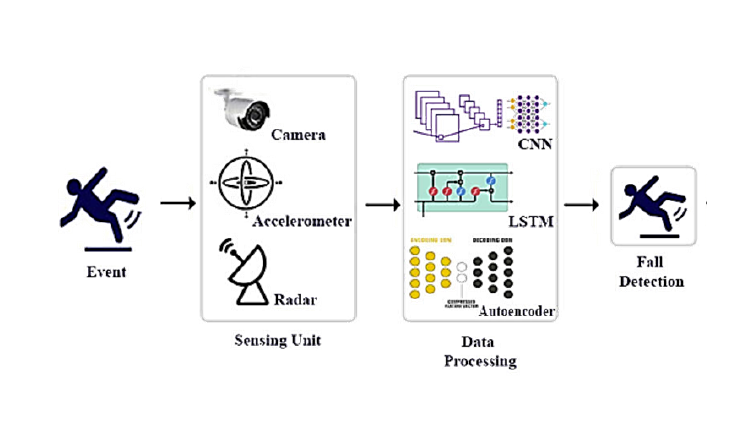}
}
\caption{Hybrid CNN-LSTM-Autoencoder architecture for fall detection, with multimodal acquisition (camera, accelerometer, radar) and sequential processing by CNN and LSTM with an autoencoder for dimensionality reduction (source: \cite{islam2020deep}).}
\label{fig:hybrid_pipeline}
\end{figure}

To exploit the complementary advantages of different architectures, various hybrid approaches have been proposed for fall detection. These approaches generally combine convolutional layers for local feature extraction with recurrent layers for modeling long-term temporal dependencies \cite{souza2020interpretable}.
As illustrated in Figure~\ref{fig:hybrid_pipeline}, modern hybrid architectures adopt a pipeline approach that integrates several sensor modalities. This representative architecture shows how a fall event is captured by a multimodal detection unit (camera, accelerometer, radar) and then processed by a data processing module combining CNN, LSTM and an autoencoder. The CNN extracts the relevant spatial features, the LSTM models the temporal dependencies in the sequence, and the autoencoder reduces dimensionality while preserving the information essential for the final classification.
Several works have explored these combinations. Hu et al. \cite{hu2025hybrid} proposed a CNN-LSTM architecture that uses 1D convolutions to extract local temporal features from sensor signals, followed by LSTM layers to capture long-term dependencies. Similarly, Musci et al. \cite{islam2020deep} developed a hybrid system combining CNN and GRU for real-time fall detection from wearable accelerometer data. These hybrid architectures have outperformed approaches using only CNNs or RNNs, reaching 95 to 98\% accuracy in some studies \cite{fu2022hybrid}. However, these hybrid approaches inherit the limitations of their individual components. They remain computationally expensive, combining the complexity of convolutions with that of sequential RNN processing. Moreover, they still do not explicitly model the complex spatial relationships between the joints of the human body, a critical limitation for precise impact detection upon ground contact. This limitation motivates the exploration of more advanced approaches based on structured representations of the human body, such as graph convolutional networks.

\subsection{Graph convolutional networks (GCN)}
Graph convolutional networks are a significant advance in processing structured data. They are particularly suited to skeletal data, where the spatial relationships between joints are naturally represented as a graph.

\begin{center}
\includegraphics[width=0.7\textwidth]{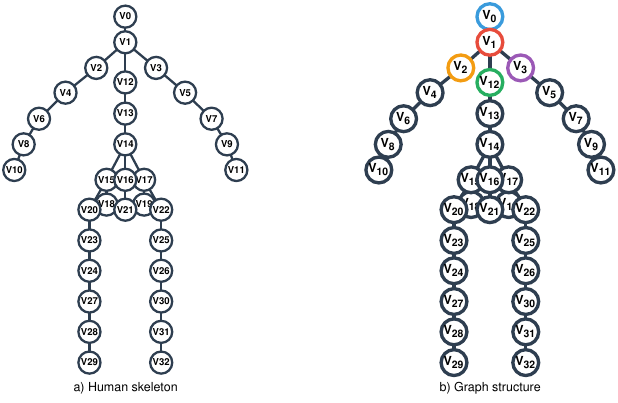}
\captionof{figure}{Representation of the human body as a graph. a) Human skeleton with joints. b) Corresponding graph structure, where each node is a joint and each edge an anatomical connection.}
\label{graph}
\end{center}

\subsubsection{Theoretical foundations of graphs}
A graph $G = (V, E)$ is defined by a set of vertices (nodes) $V = \{v_1, v_2, ..., v_n\}$ and a set of edges $E = \{e_1, e_2, ..., e_m\}$, where each edge $e_{ij} \in E$ connects exactly two vertices $v_i$ and $v_j$. For skeletal data, each vertex represents a joint of the human body and each edge represents a natural anatomical connection between two adjacent joints.

A graph can be represented by its adjacency matrix $A \in \mathbb{R}^{n \times n}$, where $A_{ij} = 1$ if vertices $v_i$ and $v_j$ are connected by an edge, and $A_{ij} = 0$ otherwise. The degree matrix $D$ is a diagonal matrix where $D_{ii} = \sum_j A_{ij}$ is the degree of vertex $v_i$.

\subsubsection{Principles of Graph Convolutional Networks}
\textit{Graph Convolutional Networks} (GCNs) extend the concept of convolution to graph-structured data, which makes it possible to process directly the spatial relationships between body joints represented as graph nodes \cite{el2023systematic}.

The graph convolution operation can be formalized as
\begin{equation}
H^{(l+1)} = \sigma(\tilde{D}^{-1/2}\tilde{A}\tilde{D}^{-1/2}H^{(l)}W^{(l)})
\end{equation}
where $H^{(l)}$ is the node feature matrix at layer $l$, $\tilde{A} = A + I$ is the adjacency matrix with added self-connections, $\tilde{D}$ is the corresponding degree matrix, $W^{(l)}$ is a learnable weight matrix, and $\sigma$ is a non-linear activation function.

\subsubsection{Spatial-Temporal Graph Convolutional Networks (ST-GCN)}
For fall detection, GCNs can learn representations that effectively capture postural configurations and their changes, which can reveal a fall \cite{qiu2025evolving}. \textit{Spatial-Temporal Graph Convolutional Networks} (ST-GCN) extend GCNs by explicitly incorporating the temporal dimension, which makes it possible to model how the spatial relationships between joints evolve over time \cite{mehmood2024human}.

The ST-GCN operation combines spatial and temporal convolution
\begin{equation}
H^{(l+1)} = \Lambda \odot (\tilde{D}^{-1/2}\tilde{A}\tilde{D}^{-1/2}(H^{(l)} * W))
\end{equation}
where $H^{(l)}$ and $H^{(l+1)}$ are the input and output features at layer $l$, $*$ denotes temporal convolution, $W$ is the temporal convolution kernel, and $\Lambda$ is a learned weighting matrix that balances the relative importance of the different spatial connections.

\subsubsection{Limitations of ST-GCNs}
Despite their advantages, ST-GCNs have several limitations. First, they can only model pairwise relationships between joints, without capturing higher-order interactions involving several joints simultaneously.
Second, their temporal convolution mechanisms have a limited receptive field, which restricts their ability to capture long-term dependencies. In the spatial domain, as illustrated in Figure~\ref{graph}, the receptive field is naturally constrained by the structure of the skeletal graph, where each joint can only directly access its immediate neighbors. In the temporal domain, this limitation is even more critical. Standard temporal convolutions in ST-GCNs generally use small kernels (typically 3 to 9 frames), which means that at each layer a joint can only integrate information over a small number of adjacent time steps. Capturing long-term temporal dependencies, for example the relationship between the onset of imbalance and the final impact several seconds later, would require stacking many convolutional layers. This considerably increases computational complexity and can lead to vanishing gradient problems, which limits learning efficiency.
This temporal limitation is particularly problematic for impact detection, where understanding the global context of the fall (from the first signs of imbalance to the post-impact consequences) is essential to distinguish a true impact from a similar but non-critical movement.
Finally, their standard architecture processes information in a single direction, which can be suboptimal for tasks that require a global understanding of the temporal context, such as precise detection of the impact moment during a fall.

\subsection{Hypergraph Neural Networks (HGCN)}
\label{sec:hgnn}

To overcome the limitations of standard GCNs, especially their inability to model higher-order relationships, \textit{Hypergraph Convolutional Networks} (HGCN) offer a promising approach by extending graphs to hypergraphs. Although HGCNs have proven effective in various applications such as action recognition \cite{gao2024hypergraph} and image classification \cite{gu2024hypergraph}, their specific application to fall detection, and particularly to precise identification of the impact instant, remains largely unexplored.

\subsubsection{Theoretical foundations of hypergraphs}

A hypergraph $H = (V, E)$ is defined by a set of vertices $V = \{v_1, v_2, ..., v_n\}$ and a set of hyperedges $E = \{e_1, e_2, ..., e_m\}$, where each hyperedge $e_j \subseteq V$ can connect an arbitrary number of vertices. This definition generalizes standard graphs, in which each edge can only connect two vertices \cite{zhu2022selective}.

For the human skeleton, this representation offers significant advantages over standard graphs. While a classical graph can only model direct anatomical connections between adjacent joints (for example shoulder-elbow or elbow-wrist), a hypergraph can represent functional groups of joints that work in a coordinated way. For example, a hyperedge can connect the shoulder, elbow and wrist simultaneously to represent the overall coordination of the arm, or group the hip, knee and ankle joints to model leg dynamics during a fall.

Hypergraphs have several distinctive fundamental properties. Unlike in classical graphs, hyperedges can have variable cardinalities, which allows the modeling of relationships involving different numbers of entities depending on the context. A hypergraph can be formally represented by an incidence matrix $H \in \mathbb{R}^{|V| \times |E|}$, where $H_{ij} = 1$ if vertex $v_i$ belongs to hyperedge $e_j$, and 0 otherwise. This matrix representation facilitates algorithmic implementation and mathematical operations on these structures.

\begin{center}
\includegraphics[width=0.5\textwidth]{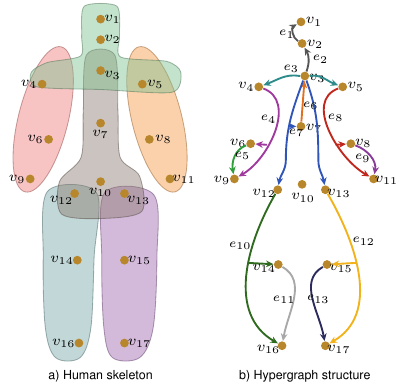}
\captionof{figure}{Hypergraph modeling of the human skeleton. a) Anatomical representation with colored hyperedges. b) Hypergraph structure in which each $e_j$ models a group of joints.}
\label{fig:hypergraph_skeleton}
\end{center}

\subsubsection{Application to skeletal data}
This hypergraph modeling is particularly relevant for analyzing human movement and detecting falls. During a fall, several groups of joints interact simultaneously in complex ways. For example, at impact, the trunk joints (shoulders, spine, hips) can form a hyperedge representing the coordinated reaction of the central body, while another hyperedge can group the lower-limb joints (hips, knees, ankles) involved in absorbing the impact. This representation captures multi-joint coordination patterns that cannot be modeled with standard graphs limited to pairwise relationships.

\subsubsection{Basic principles of HGCNs}
HGCNs extend GCN convolution operations to hypergraphs, which allows information to propagate through hyperedges that can connect several vertices \cite{gao2022hgnn+}. The fundamental principle remains the update of vertex representations by aggregating information from their neighbors, but with a broader definition of the neighborhood that includes all vertices belonging to the same hyperedges \cite{yadati2019hypergcn}.

Formally, a hypergraph convolution layer can be defined as
\begin{equation}
H^{(l+1)} = \sigma(D_v^{-1/2} \mathcal{H} W_e \mathcal{H}^T D_v^{-1/2} H^{(l)} W^{(l)})
\end{equation}
where $H^{(l)}$ represents the vertex features at layer $l$, $\mathcal{H}$ is the hypergraph incidence matrix, $D_v$ is the diagonal vertex degree matrix, $W_e$ is a hyperedge weight matrix, $W^{(l)}$ is a learned transformation matrix, and $\sigma$ is a non-linear activation function \cite{parui2024incidence,soltani2024hyperedge}.

\subsubsection{HGCN architectures and applications}
Various hypergraph convolution network architectures have been developed to improve performance and expressiveness in human motion analysis. \textit{Dynamic Hypergraph Neural Networks} (DHGNN) adapt the hypergraph structure dynamically during learning, which allows the discovery of implicit higher-order relationships between joints \cite{jiang2019dynamic}. \textit{Hypergraph Attention Networks} (HAT) use attention mechanisms to weight the contributions of vertices within the same hyperedge differently \cite{yang2025hierarchical}. \textit{Hypergraph Convolutional Networks} (HyperGCN) generalize convolution operations to hypergraphs while preserving the spectral properties of the Laplacian \cite{yadati2019hypergcn,fu2019hplapgcn}.
These models show significant advantages over standard GNNs in recognizing complex actions, analyzing postural configurations in detail and predicting coordinated movements \cite{qiu2025evolving}. The ability of HGCNs to represent higher-order anatomical and functional relationships allows a more precise characterization of body dynamics, which is particularly useful for detecting anomalies or instabilities that may precede a fall. However, the use of HGCNs for the specific detection of the impact during a fall remains largely unexplored and represents a significant opportunity to advance the state of the art.

\subsection{Transformers and attention mechanisms}
\textit{Transformer} architectures have transformed sequential data processing by introducing an alternative to recurrent and convolutional approaches. These models rely on attention mechanisms that directly model long-range relationships, both spatial and temporal, without the constraints inherent to sequential architectures \cite{alomar2024rnns}.
The core principle of \textit{Transformers} is the self-attention mechanism, which computes weighted relationships between all elements of a sequence simultaneously and allows efficient parallel processing. In fall detection, Transformers can capture complex relationships between body parts over time and identify subtle patterns that characterize the impact during a fall \cite{xin2024enhancing}.
However, their main drawback is their quadratic computational complexity with respect to sequence length, due to the attention mechanism that computes interactions between all pairs of elements in the sequence \cite{keles2023computational}. This limitation makes their computational cost prohibitive for long temporal sequences and can considerably limit their use in embedded systems or real-time applications \cite{mccall2024computer}.

\begin{center}
\includegraphics[width=0.9\textwidth]{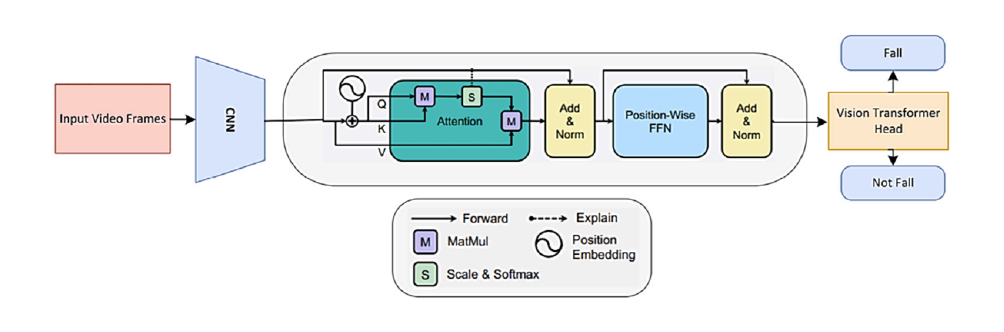}
\captionof{figure}{Transformer-based fall detection architecture, illustrating the processing flow, the attention mechanisms and the classification steps (source: \cite{raza2025human}).}
\label{transformer}
\end{center}

\section{State-Space Models and the Mamba architecture}
\label{sec:mambassm}

State-Space Models (SSMs) are a recent and promising class of architectures for efficient processing of temporal sequences. They offer an alternative to RNNs and Transformers that overcomes their respective computational limitations.

\begin{figure}[ht]
\centering
\adjustbox{max width=0.9\textwidth, max height=0.9\textheight, keepaspectratio}{
\includegraphics{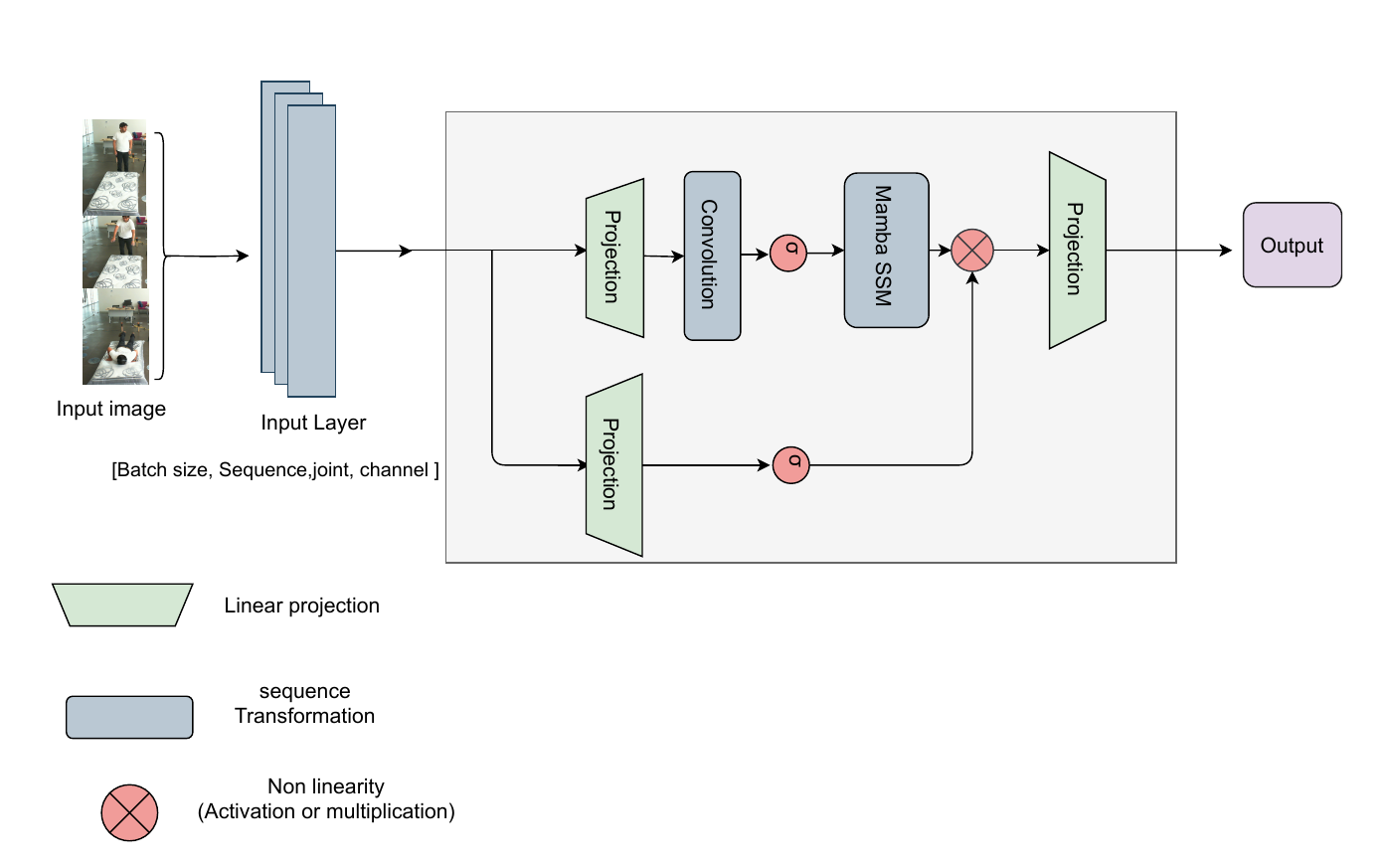}
}
\caption{Architecture of the Mamba block, a selective mechanism with linear projections, sequence transformations and non-linearities.}
\label{fig:mamba_architecture}
\end{figure}

\subsection{Fundamental principles of SSMs}
State-space models are inspired by linear dynamical systems and can be described by the following equations
\begin{align}
\frac{dx(t)}{dt} &= \mathbf{A}x(t) + \mathbf{B}u(t) \\
y(t) &= \mathbf{C}x(t) + \mathbf{D}u(t)
\end{align}
where $x(t) \in \mathbb{R}^N$ is the hidden state of the system at time $t$, $u(t) \in \mathbb{R}^M$ is the input, $y(t) \in \mathbb{R}^M$ is the output, and $\mathbf{A}$, $\mathbf{B}$, $\mathbf{C}$, $\mathbf{D}$ are parameter matrices \cite{gu2023mamba}.

For numerical implementation, this continuous system is discretized with a time step $\Delta$
\begin{align}
x_k &= \overline{\mathbf{A}} x_{k-1} + \overline{\mathbf{B}} u_k \\
y_k &= \mathbf{C} x_k + \mathbf{D} u_k
\end{align}
where $\overline{\mathbf{A}} = e^{\Delta \mathbf{A}}$ is the discretized version of the state transition matrix $\mathbf{A}$ (with $e$ denoting the base of the natural logarithm), and $\overline{\mathbf{B}} = (\Delta \mathbf{A})^{-1}(e^{\Delta \mathbf{A}} - \mathbf{I})(\Delta \mathbf{B})$ is the discretized version of the input projection matrix $\mathbf{B}$, with $\mathbf{I}$ the identity matrix.

In the context of human motion modeling, these equations allow the evolution of joints to be interpreted as a dynamical system. The state $x(t)$ encodes the global posture of the skeleton at a given time, the input $u(t)$ represents implicit control signals (such as motor intentions or external perturbations), and the output $y(t)$ corresponds to the observed joint positions. The matrix $\mathbf{A}$ thus models the intrinsic dynamics of the human body, while $\mathbf{B}$ captures the influence of external or internal forces. This representation makes it possible to simulate or predict the temporal evolution of the skeleton finely, and therefore to detect critical phases such as the impact during a fall.

\subsection{The Mamba architecture, selective SSMs and computational efficiency}

The Mamba architecture is a significant advance in SSMs because it introduces selective SSMs, in which the model parameters depend on the input
\begin{align}
\mathbf{A}_k = A(u_k) \quad \mathbf{B}_k = B(u_k)
\end{align}
where $A$ and $B$ are learned functions that transform the inputs into parameters, $\mathbf{A}_k \in \mathbb{R}^{N \times N}$ is the input-dependent state transition matrix at time step $k$, and $\mathbf{B}_k \in \mathbb{R}^{N \times M}$ is the input-dependent input projection matrix at time step $k$.

As illustrated in Figure~\ref{fig:mamba_architecture}, Mamba has several innovative technical characteristics that make it particularly promising for fall detection. Its linear complexity in time and memory, unlike Transformers whose complexity is quadratic in sequence length, makes it suitable for processing long movement sequences \cite{gu2023mamba}. Its selective mechanism adapts the model behavior dynamically to the inputs, offering flexibility similar to attention mechanisms with higher computational efficiency, which is crucial for real-time applications \cite{starnes2024mamba}. Finally, Mamba efficiently retains information over long temporal sequences without the forgetting limitations associated with RNNs \cite{patro2024mamba, li2024mamba}, which makes it possible to capture the entire dynamics of a fall, from the first signs of instability to the impact.

\subsection{Applications of Mamba to sequence processing}
Although relatively recent, the Mamba architecture has already shown promising results in various sequence processing tasks. In natural language processing, it has achieved performance comparable to Transformers while being more efficient on long sequences. For time series processing, its ability to capture long-term dependencies efficiently makes it particularly suitable for analyzing and forecasting complex time series \cite{wang2025mamba}, a valuable property for analyzing biomechanical signals during a fall. In computer vision, adaptations of Mamba to visual data have emerged and show potential for video sequence analysis and action recognition \cite{liu2024vision}, which suggests a possible transfer to 3D skeletal data.
The application of Mamba to skeletal data analysis and to impact detection during falls remains largely unexplored and offers significant opportunities for innovation. The ability of this architecture to process long temporal sequences efficiently while capturing the rapid transitions that characterize a fall makes it a promising candidate to improve the accuracy of impact detection while keeping a computational efficiency compatible with real-time applications.

\section{Knowledge distillation techniques}

Knowledge distillation is a promising approach to reduce the computational complexity of models while preserving their performance, a crucial aspect for deploying real-time impact detection systems on resource-constrained devices.

As illustrated in Figure~\ref{knowledgedistillation}, the distillation process relies on transferring knowledge from a high-performing but complex teacher model (a large neural network) to a compact student model (a small neural network). Both models are fed with the same dataset, and the training of the student is guided by a combined loss function that integrates both the classification error on the true labels and the divergence between the output distributions of the teacher and the student. This section presents the main types of distillation used in fall detection.
\begin{center}
\includegraphics[width=0.9\textwidth]{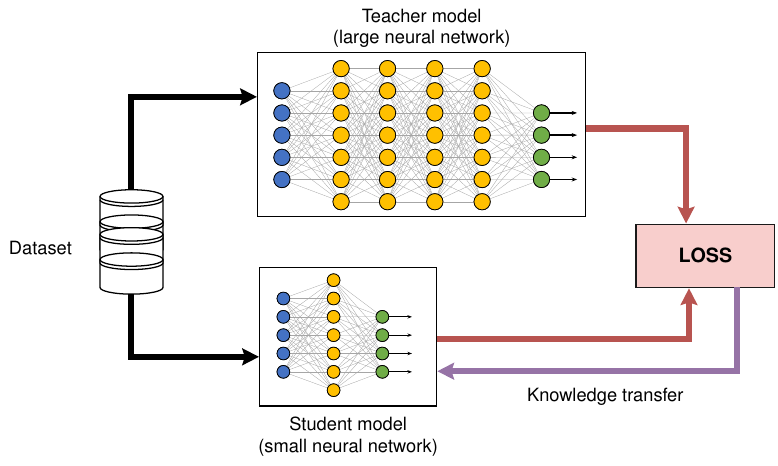}
\captionof{figure}{General principle of knowledge distillation, in which knowledge is transferred from a complex teacher model to a lightweight student model through a combined loss function that guides learning (source: \cite{almadan2021compact}).}
\label{knowledgedistillation}
\end{center}

\subsection{Principles of knowledge distillation}

Knowledge distillation is a technique that aims to transfer knowledge from a complex model (the \textit{teacher}) to a simpler model (the \textit{student}), which makes it possible to create lighter and more efficient models with comparable performance.

\subsubsection{Theoretical foundations}

The concept of knowledge distillation, first proposed by Hinton et al. \cite{hinton2015distilling}, is based on the idea that the outputs of a complex model contain richer information than the target labels alone. In particular, the probability distributions over classes, including the probabilities assigned to incorrect classes, reveal how the model generalizes.

Formally, for a classification model, classical distillation minimizes the Kullback-Leibler (KL) divergence between the output distributions of the teacher and the student
\begin{equation}
\mathcal{L}_{KD} = \text{KL}(p_{\text{teacher}} \| p_{\text{student}})
\end{equation}
where $p_{\text{teacher}}$ and $p_{\text{student}}$ are the probability distributions produced by the teacher and student models respectively. These distributions are generally ``softened'' by a temperature parameter $T > 1$ applied to the softmax function
\begin{equation}
p_i = \frac{\exp(z_i/T)}{\sum_j \exp(z_j/T)}
\end{equation}
where $z_i$ is the logit of class $i$. This temperature amplifies the informative signals contained in low probabilities and reveals the class similarities learned by the teacher.

\subsection{Types of knowledge distillation}

Knowledge distillation methods can be grouped into three main categories according to the type of information transferred from the teacher model to the student model.
\begin{figure}[ht]
\centering
\adjustbox{max width=0.85\textwidth, max height=0.6\textheight, keepaspectratio}{
\includegraphics{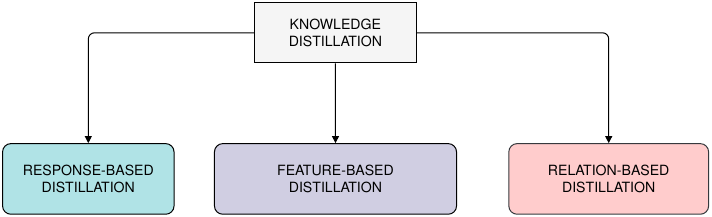}
}
\caption{Different types of knowledge distillation.}
\label{fig:kd_types}
\end{figure}

\subsubsection{Response-based distillation}
Response-based distillation, sometimes called output-level distillation, is the fundamental approach introduced by Hinton et al. \cite{hinton2015distilling}. In this method, the student model is trained to imitate the probability distributions produced by the teacher model, which are generally more nuanced and informative than raw labels.

The loss function for response-based distillation generally combines two terms
\begin{equation}
\mathcal{L}_{\text{total}} = \alpha \mathcal{L}_{\text{CE}}(y, \hat{y}_{\text{student}}) + (1-\alpha) \mathcal{L}_{\text{KD}}(\hat{y}_{\text{teacher}}^T, \hat{y}_{\text{student}}^T)
\end{equation}
where $\mathcal{L}_{\text{CE}}$ is the standard cross-entropy loss between the true labels $y$ and the student predictions $\hat{y}_{\text{student}}$, $\mathcal{L}_{\text{KD}}$ is the distillation loss between the softened predictions of the teacher $\hat{y}_{\text{teacher}}^T$ and of the student $\hat{y}_{\text{student}}^T$ at temperature $T$, and $\alpha$ is a hyperparameter that balances the two objectives. The softened predictions are computed as
\begin{equation}
\hat{y}^T = \text{softmax}\left(\frac{z}{T}\right)
\end{equation}
where $z$ represents the logits (outputs before the softmax) and $T$ is the temperature, generally greater than 1.

This approach allows the student to acquire part of the generalization ability of the teacher, by learning not only which classes are correct but also which classes are most similar to the correct class according to the teacher model.

\subsubsection{Feature-based distillation}
Feature-based distillation deepens the transfer process by targeting the intermediate representations (features) generated by the teacher rather than only its final outputs. This approach, developed notably by Jin et al. \cite{jin2023multi}, relies on the hypothesis that the internal representations of the teacher capture important structural information about the data.

Formally, the feature-based distillation loss can be expressed as
\begin{equation}
\mathcal{L}_{\text{FD}} = \sum_{l \in \mathcal{L}} \mathcal{D}(F_{\text{teacher}}^l, F_{\text{student}}^l)
\end{equation}
where $\mathcal{L}$ is the set of layers considered for distillation, $F_{\text{teacher}}^l$ and $F_{\text{student}}^l$ are the feature maps of the teacher and the student at layer $l$, and $\mathcal{D}$ is a dissimilarity measure such as the Euclidean distance, the Kullback-Leibler divergence or the cosine similarity. To account for potential differences in feature dimensions, a learned transformation $g_l$ is often applied
\begin{equation}
\mathcal{L}_{\text{FD}} = \sum_{l \in \mathcal{L}} \mathcal{D}(F_{\text{teacher}}^l, g_l(F_{\text{student}}^l))
\end{equation}
For attention-based architectures such as Transformers, a specific variant of this approach transfers the attention patterns of the teacher to the student, thereby preserving the selective attention ability that is crucial for many tasks.

\subsection{Relation-based distillation}

Relation-based distillation, or relational knowledge distillation (RKD), introduced by Park et al. \cite{park2019relational}, is an important advance that extends the concept of distillation. Rather than focusing on the absolute values of outputs or features, this approach aims to preserve the structural relationships between different instances or components of the model. The fundamental idea is that the relationships between the representations captured by the teacher are a form of knowledge that is crucial for generalization. These relationships can be of different types, such as relationships between instances (similarities and distances between samples), relationships between features (correlations and interactions between features), or spatial and temporal relationships in the case of sequential data. This relational knowledge often matters more than the specific values of the representations for the effective generalization of the student model. These relationships can be modeled in different ways, in particular through distance relationships and angular relationships. Relational knowledge distillation relies on several types of relationships to transfer knowledge efficiently from the teacher model to the student model.

\subsubsection{Distance relationships}
Distance relationships preserve the metric structure of the representation space by maintaining the Euclidean distances between instances. This ensures that if two samples are close in the teacher representation space, they also remain close in the student space. The corresponding loss function is
\begin{equation}
\mathcal{L}_{\text{RKD-D}} = \sum_{(i,j)} \left| \frac{\|t_i - t_j\|_2}{\tau_t} - \frac{\|s_i - s_j\|_2}{\tau_s} \right|
\end{equation}
where $t_i$ and $s_i$ are the features extracted from instance $i$ by the teacher and the student respectively, and $\tau_t$ and $\tau_s$ are normalization factors that adjust the scales of the two representation spaces.

\subsubsection{Angular relationships}
Angular relationships capture the local geometry of the representation space by preserving the angles formed by triplets of instances. This geometric information is particularly important because it encodes the relative proximity between samples. The angular loss is
\begin{equation}
\mathcal{L}_{\text{RKD-A}} = \sum_{(i,j,k)} \left| \cos \angle(t_i, t_j, t_k) - \cos \angle(s_i, s_j, s_k) \right|
\end{equation}
where $\cos \angle(a, b, c)$ is the cosine of the angle formed by the vectors $\overrightarrow{ba}$ and $\overrightarrow{bc}$, which quantifies the geometric similarity between the spatial configurations of the teacher and the student.

\subsubsection{Relationships between features}
Beyond relationships between instances, relational distillation can also preserve relationships between features. This approach aims to maintain the correlations and interactions between the different dimensions of the learned representations. A common method uses the Frobenius norm to quantify the overall differences between relation matrices
\begin{equation}
\mathcal{L}_{\text{Frob}} = \|R_{\text{teacher}} - R_{\text{student}}\|_F^2
\end{equation}
where $R_{\text{teacher}}$ and $R_{\text{student}}$ are matrices encoding relationships (similarities, correlations or distances) between representations, and $\|\cdot\|_F$ denotes the Frobenius norm, which measures the overall difference between these relational structures.

\subsubsection{Combining relationships}
The total loss function for relational distillation combines these components with appropriate weights to balance their respective contributions
\begin{equation}
\mathcal{L}_{\text{RKD}} = \lambda_D \mathcal{L}_{\text{RKD-D}} + \lambda_A \mathcal{L}_{\text{RKD-A}} + \lambda_F \mathcal{L}_{\text{Frob}}
\end{equation}
where $\lambda_D$, $\lambda_A$ and $\lambda_F$ are hyperparameters that control the relative importance of distance, angular and feature relationships respectively. This combination allows distillation to be adapted to the specificities of the task and of the application domain.

Several extensions and variants of RKD have emerged to improve the transfer of structural knowledge. Graph knowledge distillation explicitly models the relationships between instances as a graph and transfers this relational structure from the teacher to the student, preserving complex interaction patterns \cite{liu2023graph}. For sequential data such as those involved in fall detection, spatio-temporal knowledge distillation is a significant advance, preserving both the spatial relationships between joints and the temporal dependencies between movement phases \cite{izadi2025knowledge}. A complementary approach, hierarchical distillation, decomposes knowledge transfer into several levels, from low-level features to high-level abstract representations, ensuring a more complete and structured transfer of the capabilities of the teacher model \cite{moslemi2024survey}.

\subsection{Distillation for fall detection}

Several recent works have explored the application of knowledge distillation to fall detection. Duc et al. \cite{duc2021self} proposed a self-knowledge distillation approach for fall detection, in which the model learns from feature representations of two different views of the same data point. This work demonstrated the feasibility of deploying efficient fall detection models on resource-constrained devices. In a complementary approach, Hoa et al. \cite{hoa20233dkd} developed a 3DKD model integrating knowledge distillation with an attention mechanism to improve visual recognition, including fall detection, with significant gains in accuracy and reliability.
To strengthen the robustness of detection systems, Divya Priya and Bagyamani \cite{divya2023early} introduced a \textit{Knowledge Distillation Ensemble} (KDE) method for early fall detection in older adults, improving the reliability and accuracy of the predictions. Turning toward prevention, Chi et al. \cite{chi2023prefallkd} developed the PreFallKD model, which specifically targets pre-impact fall detection in resource-constrained environments using knowledge distillation, making it possible to anticipate falls before they occur.
Despite these promising advances, current approaches have several significant limitations. Most works rely on conventional distillation and focus mainly on transferring class probabilities or feature representations, without explicitly preserving the structural relationships that are crucial for the fine-grained analysis of movement during a fall. Moreover, although these methods have been applied successfully to general fall detection, their use for precise detection of the impact moment remains largely unexplored, which leaves an important gap in current research. Finally, the integration of knowledge distillation with advanced hypergraph-based representations or with architectures such as Mamba has not been sufficiently explored, which potentially limits the performance and efficiency of distilled models for precise detection of the critical phases of a fall.

\section{Conclusion}

This literature review shows that, despite significant advances in fall detection, several gaps remain for precise impact detection. Expert approaches based on inertial sensors and cameras, although effective for fall detection, lack the temporal precision needed to identify the exact impact instant. Classical machine learning methods require laborious manual feature engineering and struggle to capture the complex temporal dependencies that characterize fall sequences.
The emergence of deep learning has brought notable improvements, but existing architectures focus mainly on binary fall detection rather than on precise identification of the impact moment. Spatio-temporal graph networks are a promising advance because they model the human body as a graph, but their representations can only capture pairwise relationships between joints, which is insufficient to model the complex dynamics and multi-joint interactions that characterize falls.
Moreover, although knowledge distillation techniques have proven effective at reducing computational complexity, existing approaches are mostly limited to response-based or feature-based distillation, without exploiting relational distillation, which could preserve the structural relationships that are crucial for human motion analysis.
These limitations highlight the need for new approaches able to model the complex temporal and spatial dynamics of fall events precisely, while maintaining a computational efficiency compatible with practical applications. The main challenge lies in designing architectures able to capture higher-order relationships between joints and to process temporal sequences efficiently for precise impact detection, paving the way for more effective monitoring systems that can be deployed in real-world conditions.

\chapter{Machine learning and feature selection for impact detection during falls}
\label{chap:ml}
\minitoc
\newpage

This chapter presents our classical machine learning approach for precise impact detection during falls. We detail our contribution, which combines machine learning techniques with a rigorous method for selecting the most discriminative inertial variables. This approach establishes a solid baseline for impact detection and is the first step in our progression toward the more advanced models presented in the following chapters.

\section{Methodology and implementation}

\begin{figure}[htbp]
\centering
\includegraphics[width=0.93\textwidth]{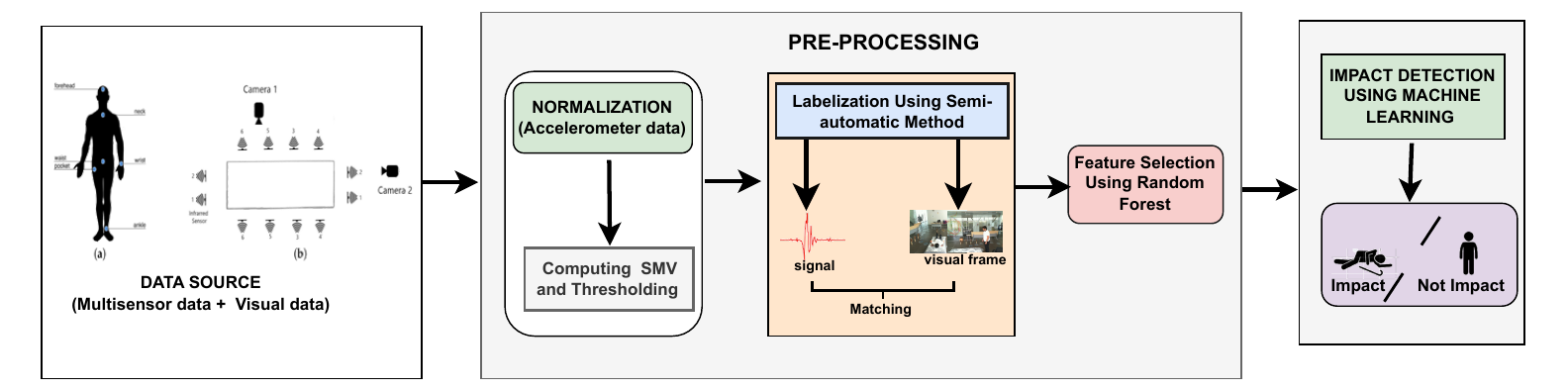}
\caption{Overall architecture of the machine learning approach for impact detection, covering multimodal data acquisition, preprocessing with normalization and semi-automatic labeling by signal-image matching, variable selection with random forest, and machine learning classification.}
\label{fig:methodologie_ml}
\end{figure}

Our approach to impact detection during falls relies on classical machine learning techniques combined with automatic variable selection based on an importance measure (Gini impurity), in order to establish a robust baseline and to identify the most discriminative inertial variables. This section details this contribution, which uses the inertial data of the original UP-Fall dataset \cite{martinez2019up}, enriched by the semi-automatic labeling described in Chapter~\ref{chap:data}. Figure~\ref{fig:methodologie_ml} presents the overall architecture of our approach, from multimodal data acquisition to the final impact versus non-impact classification.

\subsection{Characterization and preprocessing of impact data}
The data used come exclusively from the 37 inertial variables of the UP-Fall accelerometers, presented in Chapter~\ref{chap:data}. Impact moments were labeled with a semi-automatic method based on the Signal Magnitude Vector (SMV) with an optimized threshold, which identified these instants precisely by cross-checking the inertial signals against the corresponding images.

This semi-automatic method combines automatic detection based on the SMV, computed as $SMV = \sqrt{a_x^2 + a_y^2 + a_z^2}$, with an optimized threshold of 2g, followed by manual validation against the synchronized image sequences. This approach corrected the labeling inconsistencies of the original dataset.

Before applying the machine learning algorithms, the inertial data were carefully preprocessed to make them usable and to ensure their quality.

\subsubsection{Normalization by standardization (z-score)}
To standardize the scales of the 37 inertial variables, whose value ranges differ across sensors, a z-score normalization was applied to each signal. This transformation, defined by the following equation, brings each feature to a mean of 0 and a standard deviation of 1
\begin{equation}
z = \frac{x - \mu}{\sigma}
\label{eq:z-score}
\end{equation}
where $x$ is the raw signal value, $\mu$ is the mean computed on the training set, and $\sigma$ is the corresponding standard deviation. This normalization facilitates the convergence of learning algorithms and prevents variables with large magnitudes from dominating, which ensures a fair analysis of all inertial variables.

\subsection{Feature selection with random forest}
In our context, a feature is a specific measurement acquired by the inertial sensors of the UP-Fall dataset. More precisely, each variable is either an acceleration component along a given axis (x, y or z) from an accelerometer placed on a specific body part (neck, wrist, hip, ankle, pocket), or a temporal derivative of these measurements (velocity, vector magnitude). In total, 37 inertial variables are available, capturing movement dynamics from different angles and body locations.
Variable selection is a key step to improve the performance of classification models, by reducing dimensionality and identifying the most relevant feature among these 37 inertial measurements. In this work, we adopted an integrated approach based on the random forest algorithm, known for its ability to assess feature importance through Gini impurity \cite{yuan2021gini, iranzad2024review}.

Gini impurity is defined by the following equation
\begin{equation}
\text{Gini impurity} = 1 - \sum_{i} (p_i)^2
\label{eq:gini}
\end{equation}
where \(p_i\) is the proportion of samples belonging to class \(i\) in a given node. A variable is considered important if removing it leads to a notable increase in impurity, which means that it contributes significantly to separating the classes (impact versus non-impact). By aggregating these scores over all trees, the random forest provides a robust ranking of the 37 variables, as illustrated in Figure~\ref{fig:feature_ranking}.

\begin{center}
\adjustbox{max width=0.9\textwidth, max height=1\textheight, keepaspectratio}{
\includegraphics{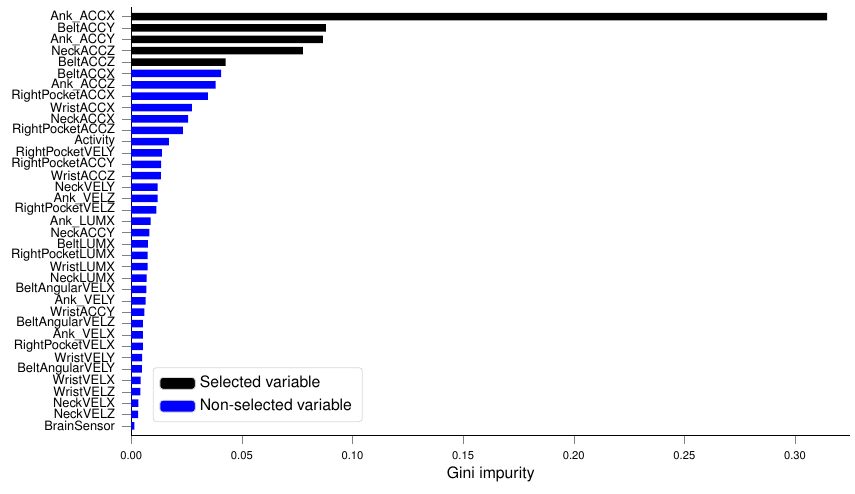}
}
\captionof{figure}{Ranking of the variables by importance based on Gini impurity.}
\label{fig:feature_ranking}
\end{center}

The anatomical distribution of the selected variables reveals meaningful patterns for impact detection. The belt sensors (BeltACCY, BeltACCZ, BeltACCX) dominate the ranking, which confirms the central role of the trunk as a stability reference during falls. The presence of the ankle variable (AnkACCX) underlines the importance of the lower limbs in absorbing impacts. This distribution suggests complex coordination between the body's center of gravity (trunk) and the points of contact with the ground (ankles), revealing simultaneous interactions between anatomically distant joints. These multi-joint patterns, which expert approaches based on pairwise relationships struggle to capture, later motivate the development of our hypergraph approach, which can model these simultaneous coordinations during impact events.
To determine the optimal number of variables to keep, we compared model performance as a function of the number of selected variables (3, 5, 10, 20 and 37), analyzing the \textit{Out-of-Bag} (OOB) error rate and the training time, as reported in Table~\ref{tab:feature_comparison}.
The results show that using the 5 most important variables offers an optimal trade-off, with an OOB error rate of 0.008 and a training time of 6.11 seconds on the full dataset. Reducing to 3 variables slightly speeds up training (4.69 s) but degrades performance (OOB error of 0.011), while increasing to 10 or more variables only marginally reduces the error (0.007) and increases the training cost (up to 15.83 s for all 37 variables) without a significant gain in accuracy.
Selecting the top 5 variables therefore optimizes the robustness and generalization of the model while making it easier to interpret. These variables, which correspond to the acceleration components of strategically placed sensors, are the basis for training the models presented in the following sections.

\begin{center}
\captionof{table}{Comparison of training time and OOB error rate according to the number of selected variables.
Top 5 in bold is the optimal trade-off between performance (low error rate) and computational efficiency (reasonable training time).
Bold values highlighted in blue indicate the best performance for each metric.}
\label{tab:feature_comparison}
\scalebox{1.2}{
\begin{tabular}{lcr}
\hline
Selected Features & OOB error rate & Training time (s) \\
\hline
Top 3 & 0.011 & \bestperf{4.69} \\
\textbf{Top 5} & \bestperf{0.008} & 6.11 \\
Top 10 & 0.007 & 8.82 \\
Top 20 & \bestperf{0.006} & 10.92 \\
All Features & 0.007 & 15.83 \\
\hline
\end{tabular}}
\end{center}

\subsubsection{Handling the class distribution}
The dataset has a distribution of about 60\% impact moments and 40\% non-impact moments in the analyzed sequences. Although this distribution is not severely imbalanced, stratified sampling was used when splitting the data into training, validation and test sets to ensure a consistent representation of each class. This method preserves the proportion of each class in each subset, according to
\begin{equation}
\frac{n_{i,s}}{n_s} = \frac{n_i}{n}
\label{eq:stratified_sampling}
\end{equation}
where $n_{i,s}$ is the number of samples of class $i$ in subset $s$, $n_s$ is the total number of samples in subset $s$, $n_i$ is the total number of samples of class $i$, and $n$ is the total number of samples in the dataset.

This stratification ensures a fair representation of both classes in each subset and allows a representative evaluation of detection performance.

\subsection{Comparative evaluation of machine learning algorithms}

To assess the ability of machine learning algorithms to detect the impact instant precisely during falls, we compared eight classical models applied to the preprocessed inertial data of the improved UP-Fall dataset, reduced to the 5 most discriminative variables selected with the random forest (see the previous section).
These 5 variables are the inertial measurements with the highest importance scores according to Gini impurity, namely AnkACCX (X-axis acceleration of the ankle sensor), BeltACCY (Y-axis acceleration of the belt sensor), AnkACCY (Y-axis acceleration of the ankle sensor), NeckACCZ (Z-axis acceleration of the neck sensor) and BeltACCZ (Z-axis acceleration of the belt sensor). These variables capture the critical acceleration dynamics during impacts. They come mainly from the lower limbs (ankle) and the trunk (belt, neck), the anatomical areas directly involved in fall and impact absorption mechanisms.
The models cover diverse classification approaches, namely SVM with an RBF kernel, KNN, decision trees (DT), ensemble methods (RF, GBOOST), probabilistic approaches (Naive Bayes) and gradient-based methods (logistic regression, SGD). The hyperparameters, tuned on the validation set, are given in Table~\ref{tab:hyperparameters}. To demonstrate the effectiveness of our preprocessing method, each algorithm was also evaluated on the 37 raw inertial variables of the original dataset. This section details the models, their configurations, the experimental protocol and the comparison of performance on raw versus preprocessed data.

\subsubsection{Support Vector Machine (SVM)}
SVM \cite{noble2006support} is widely used for fall detection. With an RBF kernel, it allows non-linear class separation, which is useful to distinguish impacts in complex inertial data. Applied to the preprocessed variables, it maximizes the margin between classes, which strengthens its robustness to variations in acceleration.

\subsubsection{Decision Tree (DT)}
The decision tree \cite{Ying2015decision} segments the data according to hierarchical rules based on Gini impurity. It identifies discriminative thresholds but can be sensitive to noise in raw data, which underlines the value of preprocessing.

\subsubsection{Random Forest (RF)}
RF \cite{paul2018improved} combines several decision trees trained on random subsets to strengthen robustness and capture complex interactions between variables, which makes it well suited to impact detection in noisy environments.

\subsubsection{Gradient Boosting (GB)}
GBOOST \cite{ke2017lightgbm} relies on a sequential learning strategy in which each new tree corrects the errors of the previous ones. This iterative method progressively refines impact detection and can outperform simpler approaches, particularly after preprocessing.

\subsubsection{SGD Classifier}
The SGD classifier \cite{gunale2018indoor} uses stochastic gradient descent to fit its parameters. It is suited to large data volumes and can perform well once noisy variables are removed.

\subsubsection{Naive Bayes}
Naive Bayes \cite{altay2019use}, although based on a strong assumption of conditional independence between variables, remains effective for high-dimensional data. Its simplicity and speed make it a useful point of comparison.

\subsubsection{K-Nearest Neighbors (KNN)}
KNN \cite{guo2003knn} classifies instances according to the majority among the k nearest neighbors in the feature space. This non-parametric approach can capture complex local patterns in inertial data, particularly after preprocessing to reduce noise.

\subsubsection{Logistic Regression (LR)}
LR \cite{putra2017event} provides a robust probabilistic linear baseline for binary classification. It makes it possible to interpret the contribution of each variable to the impact probability, and it generalizes well when the data are properly preprocessed.

\subsection{Evaluation protocol}
The experimental protocol split the inertial data into three subsets with an 80\% training, 10\% validation and 10\% test ratio, using stratified sampling to preserve class proportions in each subset.
The models were trained on the training set, their hyperparameters were tuned on the validation set (as detailed in Table~\ref{tab:hyperparameters}), and their final performance was evaluated on the test set.
To assess the effectiveness of preprocessing, we compared the preprocessed and raw inertial data with the same evaluation protocol.
The algorithms were implemented in Python 3.6 on a machine with an Intel Core i7 processor, 32 GB of RAM and a GeForce RTX 3080 Ti Laptop GPU with 16 GB of VRAM.
\begin{table}[ht]
\centering
\caption{Training hyperparameters of the algorithms.}
\label{tab:hyperparameters}
\begin{tabular}{lp{7cm}}
\hline
\textbf{Algorithm} & \textbf{Hyperparameters} \\
\hline
SVM & \{'C': 1.0, 'kernel': 'rbf', 'gamma': 'scale'\} \\
Logistic Regression & \{'C': 1.0, 'solver': 'lbfgs'\} \\
Decision Tree & \{'criterion': 'gini', 'max\_depth': None\} \\
K-Nearest Neighbors & \{'n\_neighbors': 5, 'weights': 'uniform'\} \\
Gaussian Naive Bayes & - \\
Random Forest & \{'n\_estimators': 100, 'criterion': 'gini'\} \\
SGD Classifier & \{'alpha': 0.0001, 'max\_iter': 1000\} \\
Gradient Boosting & \{'n\_estimators': 100, 'learning\_rate': 0.1\} \\
\hline
\end{tabular}
\end{table}

\subsection{Analysis of the experimental results}

Table~\ref{tab3} compares model performance on raw and preprocessed data. The improvement brought by preprocessing is remarkable, with a general increase in F1-score for all algorithms.
\begin{table}[H]
\centering
\caption{Comparison of machine learning model performance between the raw UP-Fall data and our preprocessed version. Bold values highlighted in blue indicate the best performance.}
\label{tab3}
\begin{tabular}{l|l|c|c|c|c}
\toprule
\textbf{Model} & \textbf{Dataset} & \textbf{Accuracy (\%)} &
\textbf{Precision (\%)} & \textbf{Recall (\%)} & \textbf{F1-score (\%)} \\
\midrule
\multirow{2}{*}{SVM} & Raw data & 94.50 & 94.50 & 94.50 & 94.50 \\
                     & Preprocessed data & \bestperf{99.50} & \bestperf{99.50} &
                     \bestperf{99.50} & \bestperf{99.50} \\
\midrule
\multirow{2}{*}{RF} & Raw data & 94.50 & 95.28 & 94.47 & 94.47 \\
                    & Preprocessed data & 99.28 & 99.18 & 98.47 & 98.47 \\
\midrule
\multirow{2}{*}{SGD} & Raw data & 91.47 & 92.71 & 91.85 & 92.27 \\
                     & Preprocessed data & 94.47 & 95.85 & 97.71 & 96.77 \\
\midrule
\multirow{2}{*}{NB} & Raw data & 93.85 & 94.57 & 93.94 & 94.26 \\
                    & Preprocessed data & 98.85 & 97.94 & 97.57 & 97.76 \\
\midrule
\multirow{2}{*}{DT} & Raw data & 92.73 & 93.25 & 92.68 & 92.96 \\
                    & Preprocessed data & 98.85 & 97.94 & 97.57 & 97.76 \\
\midrule
\multirow{2}{*}{KNN} & Raw data & 93.50 & 93.35 & 94.03 & 93.74 \\
                     & Preprocessed data & 98.35 & 99.03 & 98.45 & 98.74 \\
\midrule
\multirow{2}{*}{LR} & Raw data & 93.10 & 93.45 & 93.07 & 93.26 \\
                    & Preprocessed data & 95.75 & 91.20 & 87.71 & 94.64 \\
\midrule
\multirow{2}{*}{GBOOST} & Raw data & 94.20 & 94.47 & 93.83 & 94.15 \\
                        & Preprocessed data & 99.35 & 98.84 & 98.65 & 98.74 \\
\bottomrule
\end{tabular}
\end{table}
Among the evaluated models, four stand out with optimal performance on the preprocessed data, namely SVM, GBOOST, KNN and RF, which all reach an F1-score greater than or equal to 98.47\%. These results show that, although they are based on different principles (kernels, boosting, neighbors, tree ensembles), these models effectively capture the discriminative patterns associated with impacts. SVM in particular achieves the best performance, with 99.5\% on all metrics (accuracy, precision, recall and F1-score), which makes it the best model in this evaluation. GBOOST (99.35\% accuracy), random forest and KNN are also robust alternatives, particularly for scenarios that require better resilience to noise or finer interpretability.
These results confirm the relevance of our preprocessing based on z-score normalization and variable selection, which significantly improves impact detection across different machine learning models.

\section{Conclusion}

This first contribution established a solid baseline for impact detection, with promising performance on the preprocessed inertial data. The effectiveness of our preprocessing and random forest variable selection methodology was demonstrated by the systematic performance improvement of all evaluated models.
Despite these promising results, several limitations call for more advanced approaches. First, the approach relies exclusively on accelerometer data, which requires users to wear sensors permanently. This constraint can be intrusive and impractical for daily use, particularly for older adults, for whom comfort and ease of use are essential criteria. A solution that depends less on continuously worn devices would therefore be preferable for large-scale adoption.
Moreover, the machine learning algorithms used process each sample independently, without explicitly modeling the temporal dependencies between successive observations. They also ignore the spatial relationships between body parts, although this information is crucial to distinguish a true impact from similar movements such as stumbling or rapid descents. This double limitation (temporal and spatial) is critical for precise and reliable impact detection. Finally, the integration of multimodal data remains a challenge. Although our study exploited inertial data effectively, incorporating heterogeneous sources (such as visual or skeletal data) remains difficult with classical methods, which are not designed to fuse this type of information. This limits the ability to exploit the complementarity of modalities to strengthen the robustness and accuracy of detection.

These limitations motivate the exploration of advanced architectures able to learn representations automatically from raw data, to model spatial and temporal relationships jointly, and to integrate multimodal data effectively.


\chapter{Data presentation and contributions to data improvement}
\label{chap:data}
\minitoc
\newpage

One of the main challenges in fall detection, and in precise impact detection in particular, lies in the availability and quality of training data. This chapter presents the datasets used in our research, together with our contribution to enriching the existing UP-Fall dataset \cite{martinez2019up}.

We first describe the original UP-Fall dataset, highlighting its main variables and its limitations. We then present our contribution, which improves this dataset through the extraction of 3D skeletal data and the precise annotation of impact instants. Finally, we present the UMAFall dataset, used to validate our approaches through cross-dataset validation.

\section{Comparative analysis of fall datasets}

This section presents a comparative analysis of the main public fall detection datasets in order to justify the choice of resources used in our research. The specific goal of detecting the impact instant precisely imposes particular selection criteria that differ from those of conventional global fall detection approaches.

\subsection{Selection criteria for impact detection}

The selection of datasets for our research relies on several essential criteria dictated by the specificity of our impact detection problem.

The available data modalities are a first fundamental criterion. Datasets must offer modalities compatible with the extraction of precise spatial and temporal information. Visual data (RGB or depth) allow the extraction of 3D skeletal data, while inertial data provide temporal references for impact annotation.

The quality of temporal annotations is a second crucial aspect. Unlike binary fall detection, identifying the impact instant requires fine temporal granularity. Datasets must provide either existing impact annotations or the possibility of generating them reliably from the available multimodal data.

The diversity of fall scenarios is also essential to ensure model robustness. Datasets must cover different fall types (forward, backward, lateral) as well as various daily activities that can generate false positives.

Multimodal synchronization is an indispensable technical prerequisite. Precise annotation of impact instants requires rigorous temporal synchronization between sensor modalities, which allows the detected events to be cross-validated.

Accessibility and reproducibility form the last selection criterion. Datasets must be publicly available to ensure the reproducibility of research and to allow comparisons with the state of the art.

\subsection{Comparison of the main datasets}

Table~\ref{tab:datasets_comparison} presents a systematic evaluation of the main fall datasets according to our specific selection criteria.

\begin{table}[htbp]
\centering
\caption{Comparison of fall datasets according to the impact detection criteria.}
\label{tab:datasets_comparison}
\begin{tabular}{l c c c c c}
\toprule
\textbf{Characteristic} & \textbf{UP-Fall \cite{martinez2019up}} & \textbf{UMAFall\cite{casilari2017umafall}} & \textbf{SisFall\cite{sucerquia2017sisfall}} & \textbf{FallAllD\cite{saleh10fallalld}} & \textbf{MobiAct \cite{vavoulas2016mobiact}} \\
\midrule
Number of subjects & 17 & 17 & 23 & 15 & 57 \\
Fall types & 5 & 3 & 15 & 34 & 4 \\
Daily activities & 6 & 12 & 19 & 15 & 9 \\
Sensor modalities & 5 & 2 & 1 & 4 & 1 \\
3D skeletal data & No & No & No & Partial & No \\
Impact annotations & No & No & No & No & No \\
Multimodal synchronization & Yes & Yes & N/A & Partial & N/A \\
Public access & Yes & Yes & Yes & Yes & Yes \\
\bottomrule
\end{tabular}
\end{table}

UP-Fall \cite{martinez2019up} best meets all our criteria. It offers synchronized multimodal data (inertial, RGB and depth) that allow the extraction of 3D skeletal data and precise impact annotation, a diversity of falls covering the main scenarios, and public availability that guarantees reproducibility.
UMAFall \cite{casilari2017umafall} is structurally compatible with UP-Fall (3 fall types corresponding to the main categories), which makes it ideal for cross-dataset validation in a different acquisition environment. The other datasets have limitations that are incompatible with our problem. SisFall \cite{sucerquia2017sisfall} is limited to inertial data, which excludes skeleton extraction. FallAllD \cite{saleh10fallalld} suffers from synchronization problems that compromise impact annotation. MobiAct \cite{vavoulas2016mobiact} is restricted to smartphone sensors without visual data.

\subsection{Justification for selecting UP-Fall \cite{martinez2019up} and UMAFall \cite{casilari2017umafall}}

Our choice of UP-Fall as the main dataset and of UMAFall for cross-dataset validation relies on a multi-criteria analysis that shows their suitability for our problem.
UP-Fall fully meets our requirements. Its combination of synchronized inertial, RGB and depth data allows the reliable extraction of the 3D skeletal data required by our hypergraph approach. Its 5 fall types cover the main scenarios while remaining manageable for precise impact annotation. The quality of its multimodal synchronization guarantees the reliability of the temporal annotations we develop. UMAFall is an ideal complement, with 3 fall types corresponding to the main UP-Fall categories (forward, backward, lateral), which allows a rigorous cross-dataset validation. Its different acquisition environment and population test the generalization ability of our models, and its compatible data structure makes it easy to adapt our preprocessing methods.
This strategic complementarity provides a robust evaluation protocol. Using UP-Fall for training and development and UMAFall for cross-dataset validation demonstrates that our approaches generalize beyond the original dataset.
This reasoned selection ensures the scientific quality of our research while respecting the specific constraints of precise impact detection, and it underpins the methodological developments presented in the following chapters.

\section{Presentation and improvement of the UP-Fall dataset \cite{martinez2019up}}

Precise impact detection during a fall requires high-quality data with multimodal information and precise temporal annotations. This section presents the original UP-Fall dataset and then details the improvements we made to create the improved UP-Fall 3D skeleton dataset, specifically enriched for impact detection.
\begin{figure}[ht]
\centering
\adjustbox{max width=1\textwidth, max height=0.8\textheight, keepaspectratio}{
\includegraphics{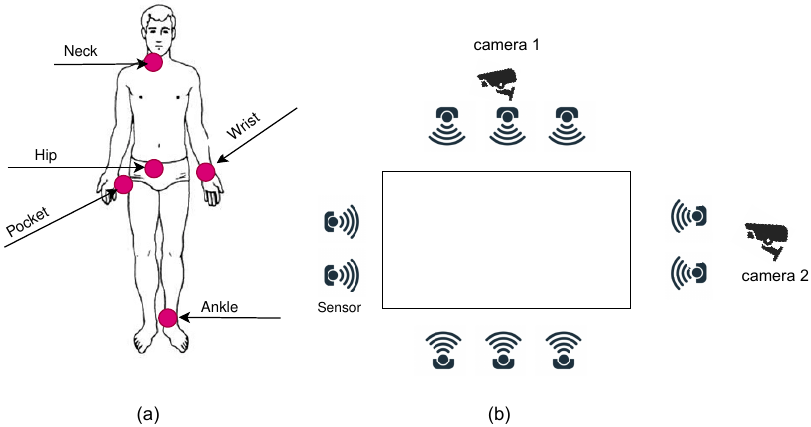}
}
\caption{\centering UP-Fall data acquisition. (a) Wearable sensors placed on the human body. (b) Layout of the sensors and camera positions.}
\label{fig:upfall_setup}
\end{figure}

\subsection{The original UP-Fall dataset}

The UP-Fall dataset was initially developed by Martínez-Villaseñor et al. \cite{martinez2019up} as a multimodal resource dedicated to research on automatic fall detection. It includes several types of sensors (accelerometers, gyroscopes, magnetometers and RGB cameras), which provide a varied and complementary perception of falls and activities of daily living \cite{martinez2019up}. It stands out for the richness of its sensor modalities and for the diversity of the fall scenarios it includes. Inertial sensors placed at strategic locations on the body are a main source of information. They record triaxial acceleration, angular velocity and spatial orientation, providing precise data on the kinematics of human movement. In parallel, visual data are captured with RGB and depth cameras, which further enrich the dataset. This combination of modalities makes UP-Fall particularly suitable for developing multimodal approaches, especially for fine-grained impact detection.

\subsubsection{Activities, scenarios and acquisition protocol}
The UP-Fall dataset includes 11 different activities, namely 5 fall scenarios and 6 activities of daily living (ADL) \cite{martinez2019up}, as detailed in Table~\ref{tab:activities}. These activities were performed by 17 healthy subjects (including 5 women) aged 18 to 24, who repeated each activity 3 times. This diversity of subjects and repetitions captures the interpersonal variability in the execution of falls and daily activities.
The acquisition protocol was carefully designed to ensure both participant safety and data quality. The experiments took place in a laboratory equipped with a protective mat to cushion falls and minimize the risk of injury. The inertial sensors were firmly attached to the participants' bodies with adjustable elastic straps, while the RGB and depth cameras were positioned at strategic angles to maximize visibility and minimize occlusions. The synchronization of the sensor modalities, a crucial aspect for fine temporal analysis, was ensured by a common trigger system that guaranteed the temporal alignment of the data from the different sources. Throughout the recording sessions, the sequences were supervised by experienced researchers who ensured participant safety and methodological rigor.

\begin{center}
\captionof{table}{Description of the activities in the original UP-Fall dataset.}
\begin{tabular}{cclcc}
\hline
\textbf{Activity ID} & \textbf{Category} & \textbf{Description} & \textbf{Duration (s)} & \textbf{Abbreviation} \\
\hline
1 & Fall & Falling forward using hands & 10 & FFH \\
2 & Fall & Falling forward using knees & 10 & FFK \\
3 & Fall & Falling backward & 10 & FB \\
4 & Fall & Falling sideways & 10 & FS \\
5 & Fall & Falling while sitting on an empty chair & 10 & FSC \\
\hline
6 & ADL & Walking & 60 & W \\
7 & ADL & Standing & 60 & ST \\
8 & ADL & Sitting & 60 & SI \\
9 & ADL & Picking up an object & 10 & PO \\
10 & ADL & Jumping & 30 & J \\
11 & ADL & Lying down & 60 & L \\
\hline
\end{tabular}
\label{tab:activities}
\end{center}

\subsubsection{Limitations of the original dataset}
Despite its multimodal richness, the original UP-Fall dataset has several significant limitations that directly affect the performance of systems for precise impact detection during falls.

\begin{figure}[ht]
\centering
\adjustbox{max width=0.90\textwidth, max height=0.6\textheight, keepaspectratio}{
\includegraphics{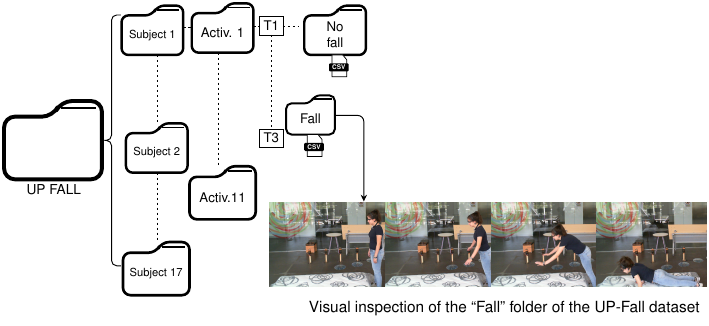}
}
\caption{Structure of the original UP-Fall dataset showing labeling errors, with non-fall sequences present in the ``Fall'' folder. These annotation inconsistencies compromise model training.}
\label{fig:upfall_structure_errors}
\end{figure}

As shown in Figure~\ref{fig:upfall_structure_errors}, the dataset has important structural defects. The labeling contains obvious errors. The folder intended for fall sequences (\textit{``fall''}) sometimes contains non-fall excerpts (\textit{``not fall''}), which introduces annotation noise that compromises model training. Visual inspection reveals that sequences in which the subject performs normal daily activities (Activ.1, Activ.11) are incorrectly placed in the ``Fall'' folder, while sequences of actual falls can end up in the ``No fall'' folder. Since the visual and inertial modalities are perfectly synchronized, an error in the video labels propagates directly to the associated inertial data and leads the models to learn erroneous patterns.

These labeling errors have a direct impact on detection performance. A preliminary evaluation with classical machine learning models (such as random forest and logistic regression) trained on the raw data shows a notable performance degradation, particularly in precision and recall for the ``impact'' class. Many classification errors are observed, with frequent confusion between fall phases and daily activities, or between fall types (for example forward versus lateral falls). This poor overall performance shows that the raw data are not suitable for fine-grained impact detection.

Beyond labeling problems, other limitations affect dataset quality. The simultaneous presence of several people in some images is a major obstacle to reliable automatic skeleton extraction, because it prevents pose estimation algorithms from focusing exclusively on the main subject involved in the fall. Algorithms such as MediaPipe BlazePose \cite{lugaresi2019mediapipe} can then confuse the joints of different people, assign body parts to the wrong person, or produce fragmented and inconsistent skeletons. This multi-person confusion directly compromises the quality of the postural representations that are essential for precise impact detection.

Moreover, the dataset provides no pre-extracted 3D skeletal information, which limits access to fine-grained modeling of body dynamics. Finally, and most importantly, it lacks precise temporal annotations of the exact moment of impact (the instant of ground contact), which makes a rigorous evaluation of the temporal precision of detection models impossible.

These limitations, visible both in the poor model performance and in the intrinsic data quality, motivated our effort to improve the UP-Fall dataset. We therefore corrected the erroneous labels, filtered multiple detections, extracted reliable 3D skeletons and generated precise temporal annotations of impact instants, as described in the following sections.

\subsection{Improvement of the inertial data}

To overcome the limitations of the original dataset and optimize the detection of impact moments, we started by improving the processing of the inertial data. This first step was essential because it establishes a reliable temporal reference for impact annotation, which is then used to enrich the visual data.

\subsubsection{Multimodal data synchronization}

One of the crucial steps of our preprocessing was the synchronization of the inertial sensor data with the visual data. This synchronization was necessary because we handle data from multiple accelerometers collected at potentially different time instants. The synchronization process aligns the timestamps of the sensor readings with the corresponding images, which provides a consistent view of the events captured simultaneously by the sensors and the cameras.
This multimodal synchronization is the basis of our semi-automatic annotation and data correction approach. It makes it possible not only to validate the impact events detected by the inertial sensors against the corresponding visual data, but also to correct the accelerometer data efficiently, since the labels of the inertial data are also biased. By cross-checking visual information with sensor signals, we can identify and correct the labeling inconsistencies that affect the whole multimodal dataset.

\subsubsection{Method based on the Signal Magnitude Vector (SMV)}
To improve and correct the labels of the inertial data, we used a method based on the \textit{Signal Magnitude Vector} (SMV). The SMV represents the overall magnitude of the accelerometer data and is a reliable indicator for identifying impact moments during falls. This method computes the Euclidean norm of the vector formed by the three accelerometer axes according to
\begin{equation}
\text{SMV} = \sqrt{a_x^2 + a_y^2 + a_z^2}
\label{eq:SMV_inertial}
\end{equation}
where $a_x$, $a_y$ and $a_z$ are the accelerations along the x, y and z axes respectively. This SMV value is the basis of the manual and semi-automatic annotation approaches described in the following sections.

\subsubsection{Manual annotation of impacts}
Since some inertial data labeled as ``impact'' in our dataset did not correspond to actual impact events when the acceleration signals were analyzed, we set up a rigorous manual validation process. To verify each event in the synchronized inertial data, we examine the computed SMV signals against the corresponding visual data using the established multimodal synchronization.

This process involves manually labeling the inertial data as impact or non-impact, confirming their categorization. Impact data are labeled 1 and non-impact data are labeled 0. This manual inspection serves a double purpose. It validates the accuracy of the inertial labels against the synchronized visual data, and it helps maintain consistency between the inertial and visual modalities of the dataset.

However, although manual labeling allows a precise validation of the acceleration signals to determine the presence of an impact, it is a time-consuming and laborious process, which calls for more efficient automated methods to process the synchronized inertial data.

\subsubsection{Semi-automatic annotation with optimized thresholding}
To reduce the manual workload while keeping the annotation of the inertial data accurate, we developed a semi-automatic approach that combines automatic SMV-based detection with an optimized threshold and validation against the synchronized visual data. This method exploits the multimodal synchronization established earlier to identify impact instants automatically from the acceleration signals.
Our approach uses a thresholding method that defines a value acting as a cut-off point for detecting impact events in the inertial data. The decision rule is
\begin{equation}
\begin{cases}
\text{if SMV} > \beta, \text{ an impact is detected} \\
\text{if SMV} \leq \beta, \text{ no impact is detected}
\end{cases}
\label{eq:decision_rule}
\end{equation}
where $\beta$ is the threshold value.

An impact is considered detected in the inertial data if the SMV value exceeds the specified threshold of 2g, where $g$ is the gravitational acceleration unit. To validate each automatically detected event in the acceleration signals, it is checked against the corresponding visual data using the temporal synchronization.

\textbf{Justification of the threshold choice.} The choice of a 2g threshold for the inertial data is based on several considerations. Although many studies used thresholds of 1 to 1.6g to detect falls in acceleration signals \cite{bourke2007evaluation, putra2017event}, our verification against the synchronized visual data showed that these values did not accurately reflect impact events in the inertial data. A 2g threshold was therefore selected to ensure that the acceleration signal actually corresponds to contact with the ground.

The robustness of this semi-automatic approach lies in its ability to capture the timing of impact events in the inertial data precisely while significantly reducing the number of signals that require manual inspection. It also handles the labeling of the inertial data efficiently by automating the pre-selection of impact events, which ensures consistency and reliability in the labels of the acceleration data.

\subsubsection{Validation of the optimized thresholding approach}

To validate the effectiveness of our optimized thresholding approach, we compared its impact detection performance with expert fixed-threshold methods on representative samples of the dataset.
As illustrated in Figure~\ref{fig:smv_comparison}, we compare two configurations. Figure~\ref{fig:smv_comparison}a shows detection with the fixed 1.5g threshold commonly used in the state of the art, while Figure~\ref{fig:smv_comparison}b shows our approach with an optimized 2g threshold.
The results reveal significant limitations of the traditional fixed threshold. With the 1.5g threshold, visual analysis shows either false detections or, when a detection occurs, a late detection at T=600ms that does not match the actual impact moment observed visually. This temporal imprecision can delay the dispatch of emergency services, delaying critical medical intervention and potentially worsening the consequences of the fall for the victim.
In contrast, our optimized 2g threshold yields a precise detection at T=560ms, which matches the actual instant of ground contact observed in the synchronized video sequences. This 40ms gain in temporal precision is crucial for the exact identification of impact moments and for optimal emergency intervention.
This validation confirms that our optimized thresholding method, calibrated against synchronized visual data, eliminates false detections and significantly improves the temporal precision of impact detection. More important than the 40ms gain, this approach considerably reduces the false positives that can overload emergency systems, while preserving reliable detection of true impacts. Optimizing the threshold at 2g yields a precise decision on the impact moment, a fundamental improvement for the reliability of automatic fall detection systems.
\begin{center}
\includegraphics[width=0.9\textwidth, height=1\textheight, keepaspectratio]{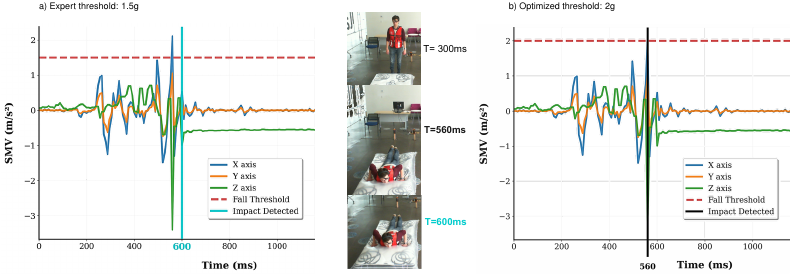}
\captionof{figure}{Comparative validation of impact detection approaches with two different thresholds.
a) Fixed expert threshold of 1.5g, showing false detections and a late detection (T=600ms).
b) Optimized threshold of 2g, allowing precise detection (T=560ms) of the actual impact instant.}
\label{fig:smv_comparison}
\end{center}

\subsubsection{Validation with confusion matrices}
To validate the effectiveness of our preprocessing and label correction method, we applied a random forest model to two versions of the data, namely the raw data of the original UP-Fall and the data preprocessed with our method. This comparison assesses the effect of our preprocessing on classification performance.
The evaluation covers 3 representative subjects with different fall types (forward fall using hands, backward fall and lateral fall). The same random forest model with identical hyperparameters is applied to both versions of the data to ensure a fair comparison.
Figure~\ref{fig:confusion_matrix_falls} shows a significant improvement in classification performance with our preprocessed data. On the raw data of the original dataset, the random forest makes many classification errors, with particularly strong confusion for Subject 1 (forward fall) and Subject 4 (lateral fall), where many impact events are misclassified. In contrast, the same model applied to our preprocessed data classifies all tested fall types perfectly.
The results confirm the effectiveness of our preprocessing. On the raw data, the random forest makes substantial errors with many false negatives (224 for Subject 1 and 130 for Subject 4), which compromises reliable impact detection. After applying our preprocessing method, the same model reaches 100\% accuracy for all tested subjects, a complete elimination of the classification errors.
This validation confirms that our preprocessing method based on the \textit{SMV} with an optimized 2g threshold effectively corrects the labeling inconsistencies of the original dataset, which significantly improves data quality for impact detection during falls.

\begin{center}
\includegraphics[width=0.8\textwidth, height=0.8\textheight, keepaspectratio]{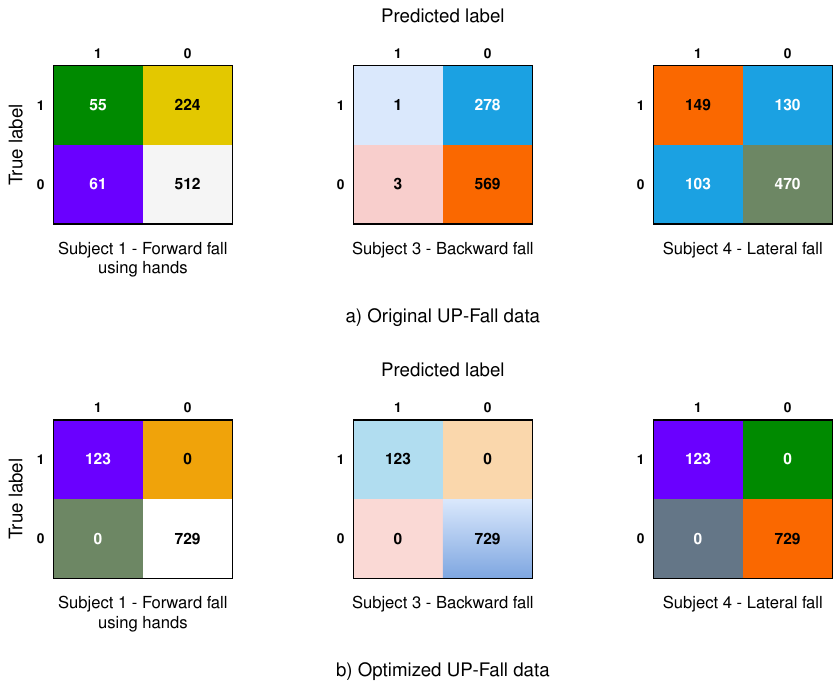}
\captionof{figure}{Confusion matrices of random forest predictions for three fall scenarios. (a) Model trained on the original UP-Fall data. (b) Model trained on the UP-Fall data optimized with our preprocessing method.}
\label{fig:confusion_matrix_falls}
\end{center}

\subsection{Dataset improvement through the acquisition of 3D skeletal data}
Starting from the original UP-Fall dataset, we substantially improved it by extracting and integrating 3D skeletal data. This work led to the creation of the 3D skeleton dataset, an enriched version that combines the existing modalities (inertial and visual sensors) with new 3D postural data and precise annotations of impact moments \cite{koffi2025improved}. This section details the automatic extraction of the 3D skeletal data, the techniques used to filter multiple detections, and the methodology used to annotate impact instants.

\subsubsection{Image preprocessing}
The first step of our improvement process was to preprocess the video sequences to optimize 3D skeleton extraction. This preprocessing proved essential to maximize the quality and reliability of the skeletal data extracted afterwards.

\paragraph{Image cropping}
This step carefully extracts the main subject from the images by removing irrelevant background information and creating cropped images centered on the subject, as illustrated in Figure~\ref{fig:image-cropping}. The cropping process specifically targets the regions of interest of the images and creates standardized images of $500 \times 700$ pixels. Extracting the main subject in this way ensures that pose extraction algorithms are applied consistently to a precisely defined area centered on the person of interest. This standardization is a fundamental step to ensure a reliable and reproducible analysis of the dataset.

\begin{center}
\adjustbox{max width=0.8\textwidth, max height=0.8\textheight, keepaspectratio}{
  \includegraphics{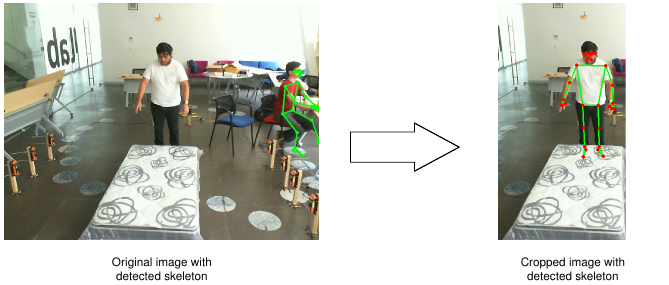}
}
\captionof{figure}{Image cropping process to isolate the main subject and detect the skeleton.}
\label{fig:image-cropping}
\end{center}

\begin{figure}[ht]
\centering
\adjustbox{max width=0.6\textwidth, max height=0.6\textheight, keepaspectratio}{
\includegraphics{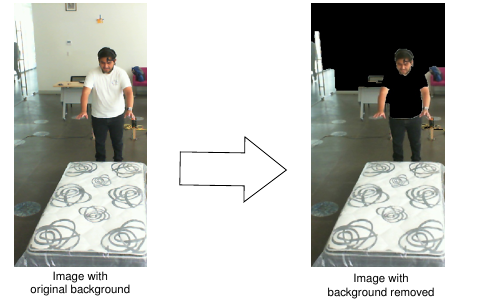}
}
\caption{Background removal to isolate the subject.}
\label{fig:background_removal}
\end{figure}

\paragraph{Background removal}
Background removal is essential to maximize the number of images usable for pose estimation. In some cases, pose estimation algorithms can be disturbed by background elements, which reduces the number of images in which the 3D joint positions can be detected accurately. This step is therefore dedicated to eliminating all residual background elements, ensuring a complete extraction of the main subject, as shown in Figure~\ref{fig:background_removal}. The dataset contains sequences with a variable number of images per activity performed by each subject, with a maximum of 195 images per sequence. As shown in Table~\ref{tab:background-removal}, without background removal the pose estimation algorithm detects skeletons in only 78 to 85 images depending on the subject. With background removal using the GrabCut algorithm \cite{wang2023review}, the algorithm performs significantly better and detects the skeleton accurately in 100 to 110 images depending on the case.

\begin{table}[h]
\centering
\caption{Effect of background removal on skeleton detection.}
\label{tab:background-removal}
\begin{tabular}{|c|c|c|c|}
\hline
\textbf{Subject} & \textbf{Total images} & \textbf{Images with skeleton} & \textbf{Images with skeleton} \\
 &  & \textbf{(without processing)} & \textbf{(with processing)} \\
\hline
Subject 1 & 195 & 81 & 100 \\
\hline
Subject 2 & 176 & 85 & 110 \\
\hline
Subject 3 & 148 & 78 & 105 \\
\hline
\end{tabular}
\end{table}

This improvement substantially increases the number of usable images and of the corresponding 3D joint data points available for analysis. It ensures that the pose estimation algorithm can focus on the subject only, which improves its efficiency and accuracy in detecting images and extracting 3D joint data.

\subsubsection{3D skeleton extraction}

The extraction of 3D skeletal information plays a critical role in our methodology for detecting impacts during falls. Understanding the precise positioning and movement of body joints is essential to identify and analyze potential impact instances accurately. For this task, we evaluated two popular algorithms, OpenPose \cite{martinez2019openpose} and MediaPipe BlazePose \cite{bazarevsky2020blazepose,lugaresi2019mediapipe}, both known for their ability to extract accurate joint information from human subjects.

\paragraph{MediaPipe BlazePose}
MediaPipe BlazePose is a pose estimation model developed by Google's MediaPipe team \cite{lugaresi2019mediapipe}. It is designed to detect and track human body poses accurately in real time from images or video streams. The main characteristic of BlazePose is its efficiency and processing speed \cite{bazarevsky2020blazepose}. The algorithm uses a deep neural network architecture trained on large-scale datasets to predict the locations of keypoints corresponding to various body joints, such as the shoulders, elbows, wrists, hips, knees and ankles, for a total of 33 joints. These keypoints provide valuable information on the spatial configuration and movements of the human body, as shown in Figure~\ref{mediapipe}.
\begin{center}
\adjustbox{max width=0.8\textwidth, max height=0.8\textheight, keepaspectratio}{
\includegraphics{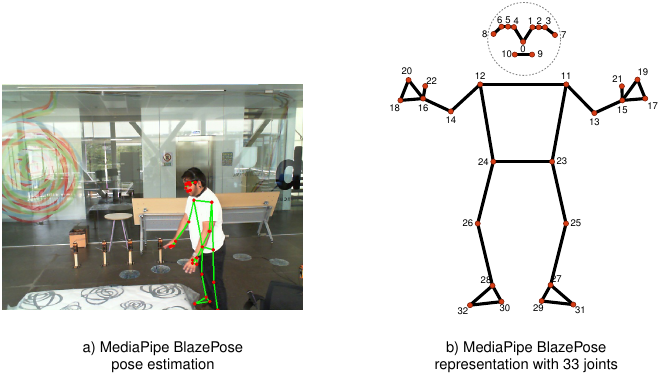}
}
\captionof{figure}{3D skeletal data extraction with MediaPipe BlazePose.}
\label{mediapipe}
\end{center}

\paragraph{OpenPose}
OpenPose is a robust alternative for real-time pose estimation \cite{martinez2019openpose}. This algorithm detects the positions of the main body joints, such as the shoulders, elbows, wrists, hips, knees and ankles, for a total of 25 keypoints, as illustrated in Figure~\ref{openpose}. Although it offers satisfactory performance, OpenPose has some limitations in terms of the number of detected joints and of robustness under varied conditions.
\begin{center}
\adjustbox{max width=0.8\textwidth, max height=0.8\textheight, keepaspectratio}{
\includegraphics{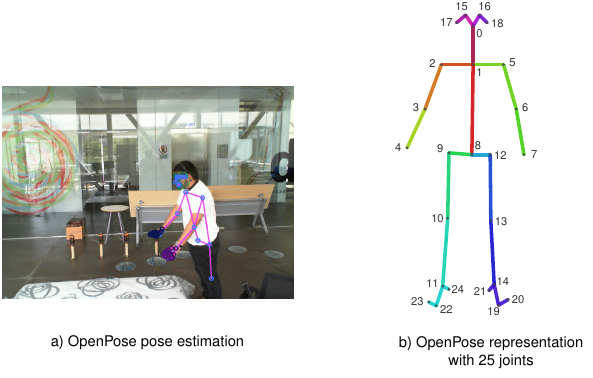}
}
\captionof{figure}{3D skeletal data extraction with OpenPose.}
\label{openpose}
\end{center}

\paragraph{Justification for choosing MediaPipe BlazePose}
Since our study focuses on detecting impacts during falls, accurate detection of multiple body joints is crucial. To ensure a complete analysis, we chose MediaPipe BlazePose because of its demonstrated consistency and reliability in capturing joint skeletal data across our dataset. This choice is justified by several factors.

First, BlazePose minimizes potential data gaps thanks to its superior algorithmic robustness \cite{kim2023human}. Second, its ability to identify key anatomical points allows detailed skeletal frames to be reconstructed for each image. This structured format presents joint positions image by image in three-dimensional space (X, Y, Z), providing in-depth insight into spatial relationships and supporting a multidimensional understanding of the human body movements that lead to impact events.

In addition, our choice also relies on the superior ability of MediaPipe BlazePose to estimate the pose in a larger number of images across our dataset compared with OpenPose, as shown in Table~\ref{tab:pose-comparison}.

\begin{table}[h]
\centering
\caption{Performance comparison of OpenPose and MediaPipe BlazePose on a single subject.}
\label{tab:pose-comparison}
\begin{tabular}{|c|c|c|}
\hline
\textbf{Algorithm} & \textbf{Detected images} & \textbf{Number of joints} \\
\hline
OpenPose & 61 & 25 \\
\hline
MediaPipe BlazePose & 100 & 33 \\
\hline
\end{tabular}
\end{table}

\paragraph{Annotation of 3D skeletal data based on inertial data}

\begin{figure}[h]
\centering
\adjustbox{max width=0.94\textwidth, max height=0.8\textheight, keepaspectratio}{
\includegraphics{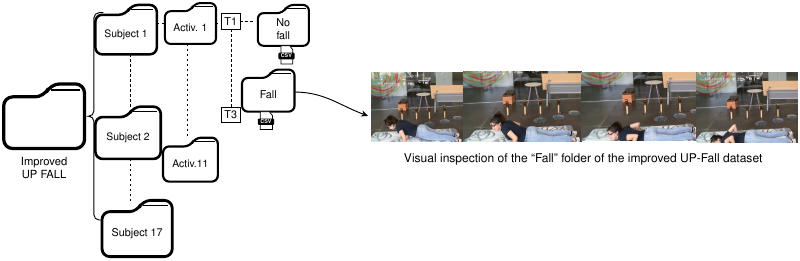}
}
\caption{Improved UP-Fall dataset for impact detection during falls.}
\label{fig:dataset-improved}
\end{figure}

Building on the established multimodal synchronization, we used the validated impact annotations of the inertial data as a temporal reference to automatically label the extracted 3D skeletal data. This approach exploits the reliability of the impact detections obtained with the SMV method and optimized thresholding on the acceleration signals.
The process works as follows. Each validated impact instant in the inertial data ($t_{impact}$) is used to identify and label the corresponding 3D skeleton image at the same time instant. The 3D poses extracted at the impact instants detected by the inertial sensors are thus automatically labeled as ``impact'' (label 1), while the other skeleton images are labeled as ``non-impact'' (label 0).
This methodology yields temporally precise annotations for the 3D skeletal data by relying on the robustness of inertial detection, which avoids a tedious manual annotation of the video sequences. The result is a 3D skeletal dataset with reliable impact labels, synchronized with the validated inertial detections, as illustrated in Figure~\ref{fig:dataset-improved}.

\subsubsection{Data normalization and standardization}
We applied standard normalization, as defined in \cite{jeong2022fall}, to the skeletal joint data extracted from each image of the fall dataset. Since the X, Y and Z coordinates of the joint positions have different value ranges and units, a normalization technique is essential to ensure that each dimension contributes fairly. The standardization formula is
\begin{equation}
X_{\text{normalized}} = \frac{X - \mu}{\sigma}
\label{eq:normalization}
\end{equation}
where $X$ is the original value of the data point, $\mu$ is the mean of the data, and $\sigma$ is the standard deviation of the data.
This process brings each movement dimension to a common scale with a mean of 0 and a standard deviation of 1, giving equal weight to all dimensions in subsequent analyses. Standard normalization contributes to data consistency and reliability, and it lays the foundations for accurate and unbiased results in the later stages of the impact detection system.

\subsection{Comparison with other fall datasets}
To place our contribution in the broader context of fall detection research, we compare our improved UP-Fall 3D skeleton dataset \cite{koffi2025improved} with other public datasets widely used in the field, namely the original UP-Fall \cite{martinez2019up}, UMAFall \cite{casilari2017umafall}, SisFall \cite{sucerquia2017sisfall}, FallAllD \cite{saleh10fallalld} and MobiAct.
Table~\ref{tab:dataset-comparison} presents a systematic comparison that reveals the distinctive advantages of our improved dataset over existing resources.
Our UP-Fall 3D skeleton dataset stands out through several major innovations. First, to our knowledge it is the first resource to provide precise temporal annotations of impact moments during falls, which fills a critical gap in the tools available for research. This temporal granularity is essential for developing precise impact detection systems.
Second, the unique combination of inertial, visual and 3D skeletal data with complete multimodal synchronization offers an unmatched informational richness. Unlike the original UP-Fall, which only offered partial synchronization, our improved version guarantees a perfect temporal alignment of all modalities, which is essential for the reliable annotation of impact instants.
Third, the native integration of pre-extracted and validated 3D skeletal data removes the uncertainties related to automatic pose extraction and provides postural representations that can be used directly for the fine-grained analysis of body dynamics.
Finally, unlike other datasets that focus on binary fall detection, our resource is specifically designed and optimized for studying and precisely detecting the impact instant, a problem that had not been addressed in the literature.

This comparison positions our contribution as a unique resource that complements existing datasets and opens new methodological perspectives for research on the fine-grained detection of fall events.

\begin{table}[h]
\centering
\caption{Comparison of the improved dataset with other fall datasets. The \textbf{UP-Fall 3D Skeleton} column highlighted in blue shows the new contributions compared with the original \textit{UP-Fall} dataset (see Table~\ref{tab:datasets_comparison}).}
\label{tab:dataset-comparison}
\begin{tabular}{l c c c c c c}
\toprule
\textbf{Characteristic} & \bestperf{\textbf{UP-Fall 3D}} & \textbf{UP-Fall} & \textbf{UMAFall} & \textbf{SisFall} & \textbf{FallAllD} & \textbf{MobiAct} \\
& \bestperf{\textbf{Skeleton}} & \textbf{Original} & & & & \\
\midrule
Number of subjects & \bestperf{17} & 17 & 17 & 23 & 15 & 57 \\
Fall types & \bestperf{5} & 5 & 3 & 15 & 15 & 4 \\
Daily activities & \bestperf{6} & 6 & 12 & 19 & 15 & 9 \\
Sensor modalities & \bestperf{5} & 5 & 1 & 1 & 4 & 1 \\
3D skeletal data & \bestperf{Yes} & No & No & No & Partial & No \\
Impact annotations & \bestperf{Yes} & No & No & No & No & No \\
Multimodal synchronization & \bestperf{Complete} & Partial & N/A & N/A & Partial & N/A \\
\bottomrule
\end{tabular}
\end{table}

\subsection{Publication and accessibility of the improved dataset}
To allow the scientific community to validate and reproduce our results, we published the 3D skeleton dataset on an open platform \cite{koffi2025improved}. The dataset is hosted on Zenodo, which guarantees its long-term availability and accessibility through a permanent DOI. The data are organized hierarchically and documented, which facilitates their exploration and use by the scientific community. This structured organization includes the extracted 3D skeletal data with normalized coordinates, precise impact annotations synchronized with the modalities, detailed documentation of the data format and extraction procedures, example scripts to load and use the data in different environments, and complete metadata on the subjects and acquisition conditions. This release contributes to research on precise impact detection during falls by offering the scientific community a high-quality resource for developing and evaluating new methodological approaches.

\section{The UMAFall dataset for cross-dataset validation}
To assess the robustness and generalization of our impact detection approaches, we also used the UMAFall dataset as a complementary resource for cross-dataset validation. This section presents this dataset and details its use in our experimental framework.
The UMAFall (University of Malaga Fall) dataset is a multimodal dataset published by Casilari et al. \cite{casilari2017umafall}, designed for fall detection research based on inertial sensor data.

\begin{table}[h]
\centering
\caption{Activities performed by the subjects in the UMAFall dataset \cite{casilari2017umafall}.}
\label{tab:umafall-activities}
\footnotesize
\begin{tabular}{ccc}
\hline
\textbf{Activity ID} & \textbf{Category} & \textbf{Description} \\
\hline
1 & FALL & Forward fall  \\
2 & FALL & Backward fall \\
3 & FALL & Lateral fall \\ \hline
4 & ADL & Climbing stairs \\
5 & ADL & Raising hands \\
6 & ADL & Walking \\
7 & ADL & Standing \\
8 & ADL & Sitting down \\
9 & ADL & Running/jogging \\
10 & ADL & Bending \\
11 & ADL & Lying down on and getting up from a bed \\
12 & ADL & Clapping hands \\
13 & ADL & Making a phone call \\
14 & ADL & Opening a door \\
15 & ADL & Jumping \\
16 & ADL & Lying down \\
\hline
\end{tabular}
\end{table}

\subsection{Main characteristics}
UMAFall has several distinctive characteristics. It involves 17 volunteer subjects (10 men and 7 women) aged 18 to 55, which provides some demographic diversity. It includes 3 fall types (forward, backward and lateral) that correspond directly to the three main fall categories of our improved UP-Fall dataset, as well as varied activities of daily living (ADL). This similarity in activity types facilitates cross-dataset validation and the comparison of algorithm performance between the two datasets.
For data acquisition, each participant wore 5 inertial devices, namely 3 smartphones and 2 inertial sensors attached to the wrist and ankle. In addition to the inertial data, the dataset includes video recordings of each activity, which allow a visual analysis of movements similar to our skeleton extraction approach.

\subsection{Acquisition protocol}
Data acquisition took place in a controlled and safe environment equipped with mattresses to cushion impacts during falls, which ensured participant safety while simulating realistic conditions. Each subject received detailed instructions on how to perform the activities but had some freedom of interpretation to preserve natural movements, which captures a variability representative of real behaviors.
Unlike the UP-Fall protocol, in which each activity was repeated three times to enrich the data, in UMAFall each activity was performed only once per participant, which reduces the amount of data per subject but limits redundancy. Finally, the sequences were annotated by activity type, fall or daily activity, without precise annotations of the impact moments for falls, unlike our improved version of UP-Fall. This limitation required additional preprocessing to align these data with our goal of precise impact detection.

\section{Conclusion}

This chapter presented our preprocessing method to address the limitations of the UP-Fall dataset, leading to the creation of the UP-Fall 3D skeleton dataset, a resource optimized for precise impact detection during falls. Our preprocessing has two complementary parts. On the one hand, the improvement of the inertial data relied on a rigorous synchronization with the visual data and on the combined use of the \textit{Signal Magnitude Vector} (SMV) and an optimized 2g threshold to identify impact instants. This process allowed annotation at three levels (manual, semi-automatic, then cross-checked), which ensured a reliable correction of the erroneous labels. On the other hand, we enriched the dataset with 3D skeletal data extracted with MediaPipe BlazePose, after cropping and background removal, followed by standard normalization to ensure the consistency of the detected postures. The resulting dataset, published on Zenodo, includes precise impact annotations and synchronized 3D skeletal data. The corrected inertial labels feed the supervised learning approach of Chapter~\ref{chap:ml}, and the 3D skeletal data are the input of the deep learning approaches presented in the following chapters.


\chapter{Impact detection in falls with a hybrid STGCN-GRU-BiLSTM approach}
\label{chap:stgcn}
\minitoc
\newpage

\section{Introduction and motivation}
In Chapter~\ref{chap:ml}, we established a first approach based on classical machine learning methods that exploits inertial data for impact detection during falls. This initial contribution laid the methodological foundations of impact detection and demonstrated the feasibility of the task. Although this method performed well, several major limitations remain. In particular, the exclusive reliance on inertial sensors limits the richness of the available information, and the classical models process each instant independently, without modeling the complex temporal and spatial relationships inherent to body movements.

To overcome these limitations, this new contribution relies on the 3D skeletal data extracted and preprocessed from the improved UP-Fall dataset (Chapter~\ref{chap:data}). These data offer a global and rich representation of body posture while avoiding the constraint of continuously wearing physical sensors. The human body is modeled as a graph in which each joint is a node connected to the others by edges representing anatomical connections, which explicitly captures the complex spatial relationships between body parts.
Moreover, movements related to falls and impacts have complex temporal dynamics. To model these sequences, the proposed approach combines spatio-temporal graph convolutional networks (STGCN) with recurrent modules (GRU and BiLSTM) able to capture long-term temporal dependencies and the dynamic transitions that characterize fall events. This hybrid architecture aims to make the best use of the spatial and temporal richness of skeletal data to improve precise impact detection.

This chapter details this new approach, starting with the theoretical foundations of the methods used, then describing the proposed architecture and its experimental implementation. The results are analyzed and compared with classical approaches before the limitations and future perspectives are discussed.

\subsection{Graph Convolutional Networks (GCN)}

\textit{Graph Convolutional Networks} \cite{zhang2019graph} generalize the concept of convolution, defined on regular grids such as images, to graph-structured data. This representation is particularly suited to skeletal data, where the relationships between joints do not follow a regular Euclidean structure but respect the natural anatomical topology of the human body. The human skeleton is thus naturally represented by an undirected graph $G = (V, E)$, where $V = \{v_1, v_2, ..., v_N\}$ is the set of nodes corresponding to the $N$ joints, and $E = \{(v_i, v_j) \mid v_i, v_j \in V\}$ is the set of edges representing the anatomical connections between adjacent joints. This graph representation preserves the natural structural relationships of the human body and allows algorithms to exploit the anatomical organization when analyzing movement.
Each node $v_i$ is associated with a feature vector $\mathbf{x}_i \in \mathbb{R}^D$ representing attributes such as the 3D position of the joint, its velocities and accelerations. Graph convolution is then defined by the following local aggregation operation
\begin{equation}
\mathbf{y}_i = \sum_{j \in \mathcal{N}(i) \cup \{i\}} \frac{1}{c_{ij}} \mathbf{x}_j \mathbf{W}
\label{eq:gcn_operation}
\end{equation}
where $\mathbf{y}_i \in \mathbb{R}^{D'}$ is the output representation of node $i$, $\mathcal{N}(i)$ denotes the set of neighbors of node $i$ in the graph, $c_{ij}$ is a normalization factor, often chosen as $c_{ij} = \sqrt{d_i d_j}$ with $d_i$ the degree of node $i$, and $\mathbf{W} \in \mathbb{R}^{D \times D'}$ is the shared weight matrix learned during training.

This operation allows each node to aggregate information from its anatomical neighbors while keeping its own information, thanks to the inclusion of $i$ in the sum. The extracted representations thus effectively capture the local spatial relationships between joints.
GCNs offer several crucial advantages for skeletal analysis, namely invariance to node permutation, generalization through parameter sharing, and the ability to model complex relationships between joints while keeping some interpretability of the anatomical coordination patterns.

\subsubsection{Spatial-Temporal Graph Convolutional Networks (ST-GCN)}
\textit{Spatial-Temporal Graph Convolutional Networks} (ST-GCN) \cite{yan2018spatial} extend GCNs by explicitly integrating the temporal dimension, which makes it possible to model both the spatial relationships between joints and their dynamic evolution over time. This extension is crucial for human motion analysis, where understanding spatio-temporal patterns is essential to distinguish different types of actions and to detect critical events such as falls.

A skeleton sequence is represented by a spatio-temporal graph \( G = (V, E_S, E_T) \), where \( V = \{v_{i,t} \mid i=1, \dots, N; \, t=1, \dots, T\} \) is the set of nodes corresponding to the \( N \) joints observed over \( T \) time frames in three-dimensional space, each joint \( v_{i,t} \) being characterized by its spatial coordinates \( (x_{i,t}, y_{i,t}, z_{i,t}) \). The set \( E_S \) contains the spatial edges representing the anatomical connections between joints at each instant \( t \), namely \( E_S = \{(v_{i,t}, v_{j,t}) \mid (i,j) \in \mathcal{A}, t=1, \dots, T\} \), where \( \mathcal{A} \) defines the natural anatomical connections of the skeleton. The set \( E_T \) contains the temporal edges that connect each joint \( i \) between two consecutive frames \( t \) and \( t+1 \), formally defined as \( E_T = \{(v_{i,t}, v_{i,t+1}) \mid i=1, \dots, N; \, t=1, \dots, T-1\} \). These edges capture the temporal continuity of movement and allow the evolution of joint trajectories to be modeled.

ST-GCNs perform joint convolution operations in the spatial and temporal domains. Spatially, the convolution follows the principles of classical GCNs by aggregating information from neighboring joints according to the anatomical structure. Temporally, convolutions capture the evolution of joint features across successive frames. This double convolution can be formalized as
\begin{equation}
\mathbf{Y} = \sum_{k=1}^{K_s} \sum_{\tau=1}^{K_t} \mathbf{X}_{:,\tau} \star \mathbf{W}_k^s \star \mathbf{W}_{\tau}^t
\end{equation}
where \( K_s \) and \( K_t \) are the sizes of the spatial and temporal convolution kernels, \( \mathbf{X}_{:,\tau} \) denotes the state of the graph at instant \( \tau \), \( \mathbf{W}_k^s \) is the spatial convolution kernel, and \( \mathbf{W}_{\tau}^t \) is the temporal convolution kernel.

To enrich the expressiveness of the model, ST-GCNs generally apply a partitioning of spatial neighborhoods that differentiates the types of anatomical relationships. This partitioning divides the neighbors of each joint into subsets according to their relative position, distinguishing centripetal, centrifugal and self-connection relationships. Formally
\begin{equation}
\mathbf{Y}_i = \sum_{p=1}^{P} \sum_{j \in \mathcal{B}_p(i)} \frac{1}{Z_{i,p}} \mathbf{X}_j \mathbf{W}_p
\end{equation}
where \( P \) is the number of spatial partitions, \( \mathcal{B}_p(i) \) the set of neighbors of node \( i \) in partition \( p \), \( Z_{i,p} \) a normalization factor, and \( \mathbf{W}_p \) a weight matrix specific to each type of relationship.

This strategy allows ST-GCNs to capture important nuances in inter-joint relationships, such as the distinction between movements propagating from the center toward the extremities and those propagating in the opposite direction. For fall detection, this granularity is particularly relevant because it models how imbalances propagate through the body. ST-GCNs thus offer an effective modeling of instantaneous spatial joint configurations and of their temporal evolution. Figure~\ref{fig:stgcn_general} illustrates the general architecture of this approach for fall detection.

\begin{center}
\includegraphics[width= 0.96\textwidth]{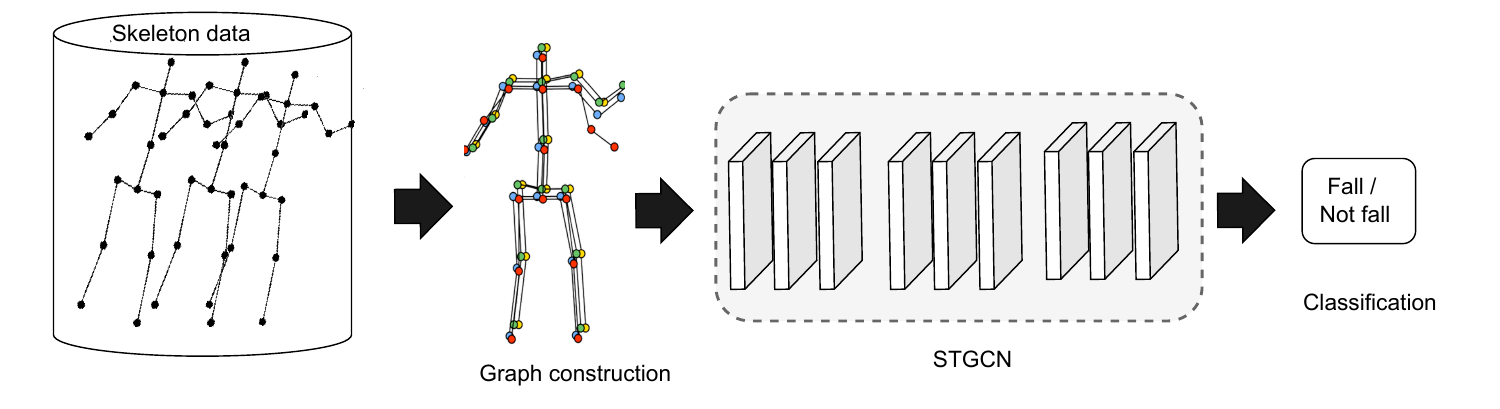}
\captionof{figure}{General architecture of fall detection with STGCN.}
\label{fig:stgcn_general}
\end{center}

\subsubsection{ST-GCN variants and their performance in fall detection}

The original ST-GCN architecture has given rise to many variants that aim to improve fall detection and classification. These developments have demonstrated the effectiveness of spatio-temporal graph approaches while revealing some limitations for specific applications, notably precise detection of the impact instant.
Keskes and Noumeir \cite{keskes2021vision} proposed an extension of ST-GCN integrating Convolutional LSTMs (ConvLSTM) to strengthen temporal modeling in fall detection. This approach combines spatial graph convolutions with ConvLSTMs to capture the complex temporal dependencies of fall sequences. Wang et al. \cite{wang2022skeleton} introduced adaptive attention mechanisms that improve the selection of relevant joints when analyzing fall movements, achieving better performance than standard ST-GCNs.
Other works explored multi-scale temporal convolutions to capture different temporal dynamics in fall sequences \cite{cheng2023multi,farha2019ms}, applying convolution kernels of various sizes to capture both rapid changes and slow transitions. Integrating temporal attention mechanisms into ST-GCNs \cite{qiu2025evolving} also made it possible to focus the model on the critical phases of falls by automatically identifying the most informative images.

Despite these promising results, with accuracies generally above 90\%, these variants share common limitations for precise detection of the impact instant. Integrating ConvLSTMs induces a high computational cost, which limits real-time use. Moreover, temporal convolutions, even multi-scale ones, have a limited receptive field, which reduces their ability to model the very long-term temporal dependencies that are essential to place the impact within the global dynamics of the fall.
Finally, these approaches are mainly optimized for classifying complete sequences rather than for the precise temporal localization of specific events such as the impact.

These limitations justify the development of our hybrid architecture, which aims to combine the spatial efficiency of ST-GCNs with more advanced temporal modules able to capture long-term dependencies while remaining compatible with reasonable computational constraints, for more precise impact detection during falls.

\subsection{Gated Recurrent Units (GRU)}

\textit{Gated Recurrent Units} (GRU) are a simplified recurrent architecture compared with \textit{Long Short-Term Memory} (LSTM), designed to capture long-term temporal dependencies efficiently while mitigating the vanishing gradient problem \cite{nosouhian2021review}. GRUs regulate information with only two types of gates, the update gate and the reset gate, unlike the three gates of LSTMs \cite{chung2014empirical}.
The GRU architecture stands out for its computational efficiency, as it requires fewer parameters than LSTMs for often equivalent performance in temporal sequence modeling. This reduced complexity favors faster convergence during training and better robustness to variable-length sequences, properties that are particularly relevant for human motion analysis, where sequence duration can vary significantly across individuals or fall types.

The update gate ($\mathbf{z}_t$) controls how much information from the previous state is kept in the hidden state
\begin{equation}
\mathbf{z}_t = \sigma(\mathbf{W}_z \mathbf{x}_t + \mathbf{U}_z \mathbf{h}_{t-1} + \mathbf{b}_z)
\label{eq:gru_update}
\end{equation}

The reset gate ($\mathbf{r}_t$) modulates the influence of the past state on the generation of the candidate state, allowing the model to forget selectively the information that has become irrelevant
\begin{equation}
\mathbf{r}_t = \sigma(\mathbf{W}_r \mathbf{x}_t + \mathbf{U}_r \mathbf{h}_{t-1} + \mathbf{b}_r)
\label{eq:gru_reset}
\end{equation}

The candidate state $\tilde{\mathbf{h}}_t$ and the final hidden state $\mathbf{h}_t$ are then computed as
\begin{align}
\tilde{\mathbf{h}}_t &= \tanh(\mathbf{W}_h \mathbf{x}_t + \mathbf{U}_h (\mathbf{r}_t \odot \mathbf{h}_{t-1}) + \mathbf{b}_h) \label{eq:gru_candidate} \\
\mathbf{h}_t &= (1 - \mathbf{z}_t) \odot \mathbf{h}_{t-1} + \mathbf{z}_t \odot \tilde{\mathbf{h}}_t \label{eq:gru_hidden}
\end{align}
where $\odot$ denotes the Hadamard (element-wise) product, $\sigma$ is the sigmoid function, and $\mathbf{W}$, $\mathbf{U}$, $\mathbf{b}$ are the weight matrices and bias vectors learned during training.

This formulation allows GRUs to keep a selective memory of past events while remaining flexible enough to adapt to new incoming information. For impact detection during falls, this temporal filtering ability is valuable to separate the preparatory phases of imbalance (often long and progressive) from the transient or noisy signals associated with similar daily activities.

\subsection{Bidirectional Long Short-Term Memory (BiLSTM)}

\textit{Bidirectional Long Short-Term Memory networks} (BiLSTM), introduced by Schuster and Paliwal \cite{schuster1997bidirectional} and popularized in \textit{deep learning} by Graves and Schmidhuber \cite{graves2005framewise}, are a major extension of LSTMs \cite{hochreiter1997long} designed to exploit past and future temporal information simultaneously when analyzing sequences. This bidirectional ability is particularly relevant for precise impact detection during falls, where the characterization of a given instant benefits greatly from the global temporal context of the sequence.

The BiLSTM architecture processes the input sequence in parallel in both temporal directions. Two independent LSTM networks analyze the same sequence. One works in natural chronological order (\textit{forward}) and captures causal dependencies and the progressive evolution of the features. The other works in reverse order (\textit{backward}) and integrates future information that can be decisive for interpreting a given instant. This structure places each image within the global dynamics of the movement, which is essential to distinguish the impact instant precisely from the pre-impact and post-impact phases.

Each LSTM unit consists of three gates that regulate the information flow and of a cell state that stores long-term memory. The input gate determines which new information is added to the cell state
\begin{equation}
\mathbf{i}_t = \sigma(\mathbf{W}_{xi} \mathbf{x}_t + \mathbf{W}_{hi} \mathbf{h}_{t-1} + \mathbf{b}_i)
\end{equation}

The forget gate decides which stored information should be discarded
\begin{equation}
\mathbf{f}_t = \sigma(\mathbf{W}_{xf} \mathbf{x}_t + \mathbf{W}_{hf} \mathbf{h}_{t-1} + \mathbf{b}_f)
\end{equation}

The output gate regulates which information from the cell state is passed to the hidden state
\begin{equation}
\mathbf{o}_t = \sigma(\mathbf{W}_{xo} \mathbf{x}_t + \mathbf{W}_{ho} \mathbf{h}_{t-1} + \mathbf{b}_o)
\end{equation}

The candidate cell state $\tilde{\mathbf{c}}_t$ and the final cell state $\mathbf{c}_t$ are computed as
\begin{align}
\tilde{\mathbf{c}}_t &= \tanh(\mathbf{W}_{xc} \mathbf{x}_t + \mathbf{W}_{hc} \mathbf{h}_{t-1} + \mathbf{b}_c) \\
\mathbf{c}_t &= \mathbf{f}_t \odot \mathbf{c}_{t-1} + \mathbf{i}_t \odot \tilde{\mathbf{c}}_t
\end{align}

The resulting hidden state is then
\begin{equation}
\mathbf{h}_t = \mathbf{o}_t \odot \tanh(\mathbf{c}_t)
\end{equation}

In the BiLSTM, the hidden states produced by the two directions are combined by concatenation
\begin{align}
\overrightarrow{\mathbf{h}}_t &= \text{LSTM}_{\text{forward}}(\mathbf{x}_t, \overrightarrow{\mathbf{h}}_{t-1}) \\
\overleftarrow{\mathbf{h}}_t &= \text{LSTM}_{\text{backward}}(\mathbf{x}_t, \overleftarrow{\mathbf{h}}_{t+1}) \\
\mathbf{h}_t &= \text{Concatenate}(\overrightarrow{\mathbf{h}}_t, \overleftarrow{\mathbf{h}}_t)
\end{align}

With this construction, BiLSTMs can model complex temporal dependencies, both local and very long-term. For impact detection, this ability can notably exploit the distinctive signs of the post-impact phase to improve the temporal precision of detection.

\begin{center}
\includegraphics[scale=1.2]{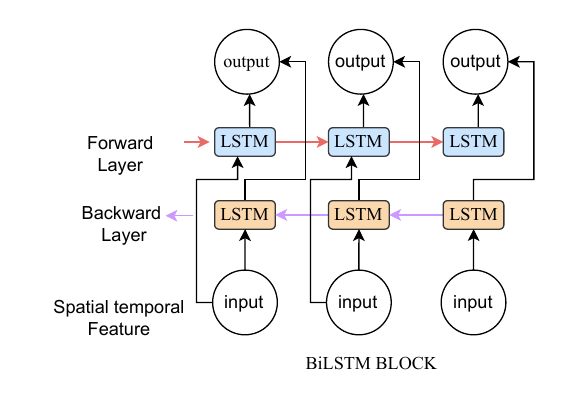}
\captionof{figure}{General architecture of the BiLSTM.}
\label{fig:bilstm}
\end{center}

\section{Proposed architecture: STGCN-GRU-BiLSTM}

Given the limitations of existing ST-GCN variants and the advantages of GRUs and BiLSTMs presented above, we propose a hybrid architecture that exploits the strengths of each component synergistically to optimize precise detection of the impact instant during falls.
The main motivation lies in the complementarity of the modeling capabilities. ST-GCNs effectively capture the spatial relationships between joints and their local evolution over time, but adding ConvLSTMs for temporal modeling leads to a high computational cost. GRUs, which are lighter and faster to train, advantageously replace these ConvLSTMs while keeping effective temporal modeling.
Integrating BiLSTMs brings a bidirectional dimension that is essential for impact detection. Unlike unidirectional models that only exploit the past context, BiLSTMs take the complete temporal context into account, past and future, which better characterizes and localizes the precise impact instant within the fall sequence. Our hybrid architecture combining ST-GCN, GRU and BiLSTM first extracts the spatial relationships, then processes the temporal dependencies efficiently, and finally refines detection with a fine bidirectional analysis.

This design ensures an effective trade-off between accuracy and computational complexity, suited to the real-time constraints of fall monitoring systems.

\subsection{Overall architecture}
The proposed architecture, illustrated in Figure~\ref{pipeline}, consists of three main modules organized sequentially for precise impact detection.

The first module is an improved ST-GCN that integrates GRU units for temporal modeling. Although previous works showed that ST-GCN variants with ConvLSTM obtain good results, these variants have a high computational complexity. Our improvement therefore replaces ConvLSTMs with more efficient GRU units, which reduces the computational load while preserving the spatio-temporal modeling capabilities. This module extracts the spatial relationships between joints and their local temporal dynamics, producing rich and structured representations of movement.
The second module is a sequence of BiLSTM blocks that processes the extracted features bidirectionally, exploiting both past and future information to place the impact instant precisely within the fall sequence. Beyond this bidirectional ability, BiLSTMs also handle variable-length sequences efficiently, an essential property to ensure the robustness of the model against the diversity of real fall scenarios, where the duration and dynamics of sequences can vary significantly.
Finally, a dense classification layer produces the final impact predictions for each time instant of the sequence, which allows a fine and continuous localization of the fall event.

This modular design optimizes the trade-off between detection accuracy and computational efficiency. The following sections detail each module, starting with the structure and operations of the improved ST-GCN module, then presenting the architecture of the BiLSTM module, and finally the design of the final classification layer.
\begin{center}
\includegraphics[scale=0.42]{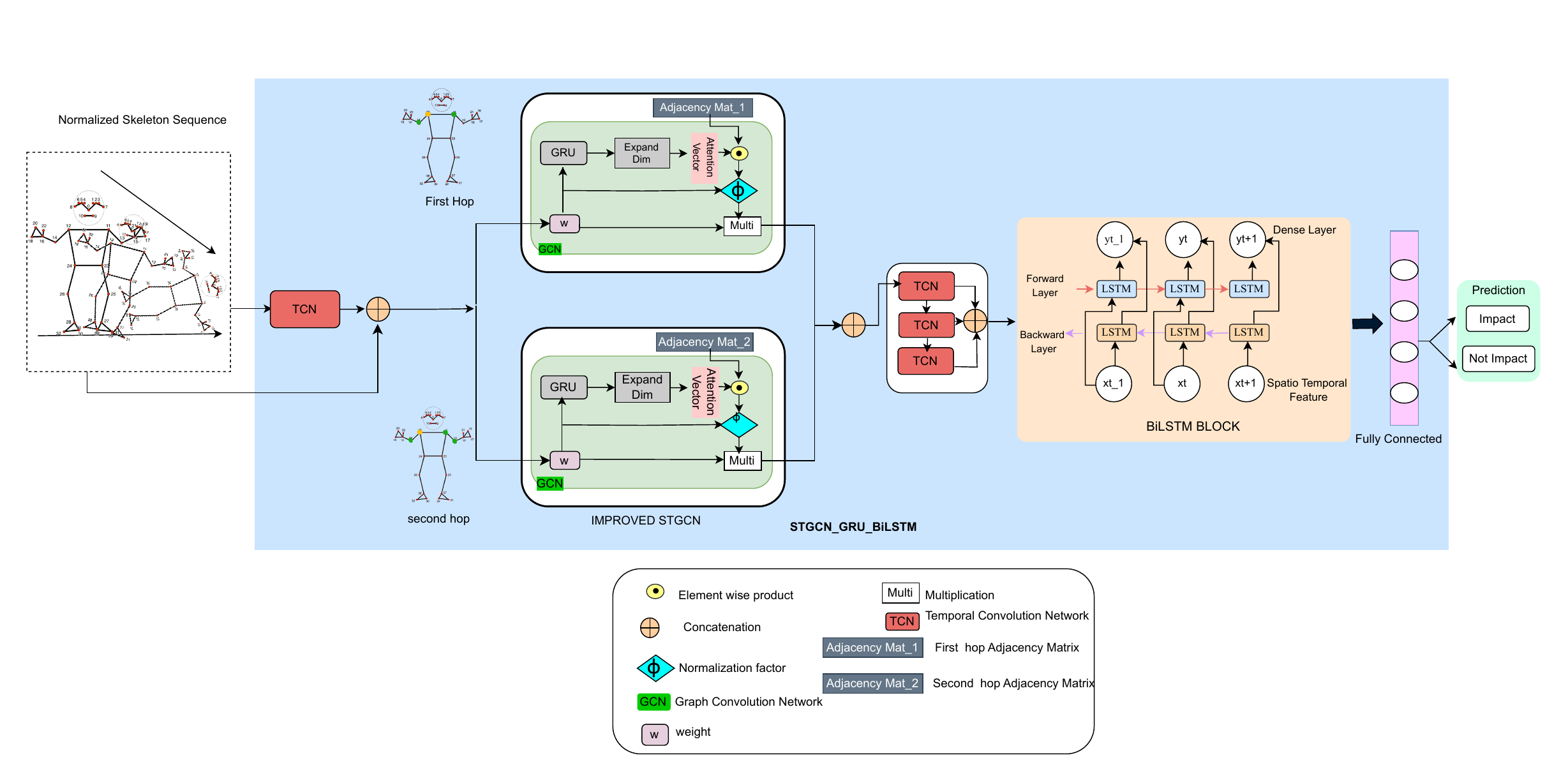}
\captionof{figure}{Architecture of the proposed approach.}
\label{pipeline}
\end{center}

\subsection{Improved ST-GCN module}
The improved ST-GCN module is the base component of our architecture for modeling the spatio-temporal relationships of skeletal data. This section details the skeletal graph structure used and the spatial and temporal convolution mechanisms that capture the joint dynamics characteristic of impact events.

\subsubsection{Skeletal graph structure}
The human skeleton is modeled by a graph $G = (V, E)$ where each node $v_i \in V$ represents a joint and each edge $e_{ij} \in E$ an anatomical connection between joints. We use the 3D skeletal data of our improved UP-Fall dataset, obtained with MediaPipe BlazePose, with 33 joints of the human body.
Two adjacency matrices are defined to capture local connectivity. The First Hop matrix directly connects physically adjacent joints, while the Second Hop matrix connects joints that are two hops apart, which models wider spatial relationships.

These adjacency matrices, denoted $\mathbf{A}^{(1)}$ and $\mathbf{A}^{(2)}$, are used to perform the spatial graph convolutions.

\subsubsection{Spatio-temporal convolution operations with GRU}
The ST-GCN applies convolutions on temporal graphs. For an input sequence $\mathbf{X} \in \mathbb{R}^{T \times N \times C}$, where $T$ is the temporal length, $N=33$ the number of nodes and $C$ the number of feature channels per joint, the spatial convolution is
\begin{equation}
\mathbf{Z}_t = \sum_{k=1}^K \mathbf{A}^{(k)} \mathbf{X}_t \mathbf{W}_k
\label{eq:stgcn_spatial_conv}
\end{equation}
where $K=2$ is the number of adjacency hops considered, $\mathbf{W}_k$ are the learned weight matrices, and $\mathbf{A}^{(k)}$ are the normalized adjacency matrices of the $k$-th hop.

\subsubsection{Integration of GRU units}
The main improvement of our architecture lies in replacing ConvLSTMs with GRU units for temporal processing. The outputs of the spatial convolution are processed sequentially by the GRU, which updates its hidden state $\mathbf{h}_t$ according to
\begin{align}
\mathbf{z}_t &= \sigma(\mathbf{W}_z \mathbf{x}_t + \mathbf{U}_z \mathbf{h}_{t-1} + \mathbf{b}_z) \\
\mathbf{r}_t &= \sigma(\mathbf{W}_r \mathbf{x}_t + \mathbf{U}_r \mathbf{h}_{t-1} + \mathbf{b}_r) \\
\tilde{\mathbf{h}}_t &= \tanh(\mathbf{W}_h \mathbf{x}_t + \mathbf{U}_h (\mathbf{r}_t \odot \mathbf{h}_{t-1}) + \mathbf{b}_h) \\
\mathbf{h}_t &= (1 - \mathbf{z}_t) \odot \mathbf{h}_{t-1} + \mathbf{z}_t \odot \tilde{\mathbf{h}}_t
\end{align}
where $\mathbf{z}_t$ is the update gate, $\mathbf{r}_t$ the reset gate, and $\odot$ the element-wise product.

\subsubsection{Feature fusion and extraction}
The outputs of the two parallel paths (\textit{First Hop} and \textit{Second Hop}) are concatenated to form an enriched representation that combines short-range and medium-range spatial relationships. This fusion captures both the fine coordination between adjacent joints and the global movement patterns. At the output of the improved ST-GCN module, we obtain a compact sequence of spatio-temporal representations cleaned of local redundancies.

\subsection{BiLSTM module}
The BiLSTM module is the final component of our hybrid architecture, specifically designed to model the complex temporal dependencies in fall sequences. This section details the bidirectional processing mechanism and its crucial role in precise detection of the impact instant.

\subsubsection{Bidirectional sequence processing}
The BiLSTM module is the third component of our architecture and plays a crucial role in the fine temporal contextualization of fall events. Unlike classical unidirectional approaches that only capture past dependencies, the BiLSTM processes sequences bidirectionally, exploiting both past and future information. This property is essential to improve the detection of the exact impact instant.

This bidirectional ability is crucial for impact detection because identifying this instant precisely requires understanding both the events that precede it (imbalance and fall phases) and those that follow it (immobilization, change in dynamics).

\subsubsection{Architecture and operation}
From the spatio-temporal representations extracted by the improved ST-GCN module and temporally filtered by the GRU units, the BiLSTM encodes long temporal dependencies in both directions using two symmetric LSTM networks, one forward and one backward.

For an input $\mathbf{x}_t$ at time $t$, the hidden states are computed as
\begin{align}
\overrightarrow{\mathbf{h}}_t &= \text{LSTM}_{\text{forward}}(\mathbf{x}_t, \overrightarrow{\mathbf{h}}_{t-1}) \\
\overleftarrow{\mathbf{h}}_t &= \text{LSTM}_{\text{backward}}(\mathbf{x}_t, \overleftarrow{\mathbf{h}}_{t+1})
\end{align}

The two directions are then merged by concatenation
\begin{equation}
\mathbf{h}_t = \text{Concatenate}(\overrightarrow{\mathbf{h}}_t, \overleftarrow{\mathbf{h}}_t)
\label{eq:bilstm_fusion}
\end{equation}

\subsubsection{Bidirectional processing and capture of temporal dependencies}
One of the key advantages of the BiLSTM lies in its ability to process variable-length sequences efficiently, which ensures robust performance in diverse real scenarios where fall duration varies significantly across individuals, fall types and environmental conditions. Thanks to their internal state management mechanism, BiLSTMs can learn to adapt dynamically to the duration and information content of each sequence without performance loss.
Integrating the BiLSTM into our architecture significantly improves the temporal localization of the impact. By capturing temporal dynamics in both directions, the model places each image in the context of the events that precede and follow it, which avoids premature or late detections. By exploiting the complete context of the sequence, the BiLSTM can identify the subtle temporal patterns that characterize the transition toward the impact, such as changes in velocity, acceleration and body configuration before and after ground contact.

This module completes the ST-GCN $\rightarrow$ GRU $\rightarrow$ BiLSTM sequence and provides a final layer of temporal refinement before classification, with enriched bidirectional representations ready for impact prediction at each time instant.

\subsection{Classification layer}

The classification layer is the final module of our hybrid architecture. It turns the enriched bidirectional representations of the BiLSTM into impact predictions for each time instant. It consists of a fully connected neural network that processes the final spatio-temporal features. The classification architecture adopts a simple but effective design, with a dense layer followed by an appropriate activation function. For an input sequence of length $T$, the layer produces a prediction $\hat{y}_t \in [0,1]$ for each instant $t$, where $\hat{y}_t$ is the probability of impact at that instant.

The final transformation is
\begin{equation}
\hat{y}_t = \sigma(\mathbf{W}_{fc} \mathbf{h}_t + \mathbf{b}_{fc})
\label{eq:classification_layer}
\end{equation}
where $\mathbf{W}_{fc}$ and $\mathbf{b}_{fc}$ are the weight matrix and bias vector of the dense layer, $\mathbf{h}_t$ is the bidirectional representation at instant $t$, and $\sigma$ is the sigmoid function for binary classification.

\subsubsection{Loss function and optimization}
To train the model, we use the binary cross-entropy loss, which is well suited to our binary impact versus non-impact classification problem
\begin{equation}
\mathcal{L} = -\frac{1}{T} \sum_{t=1}^{T} [y_t \log(\hat{y}_t) + (1-y_t) \log(1-\hat{y}_t)]
\label{eq:binary_crossentropy}
\end{equation}
where $y_t \in \{0,1\}$ is the true label at instant $t$ and $\hat{y}_t$ is the model prediction.

Optimization is performed with the Adam algorithm, chosen for its stable convergence and its automatic adaptation of the learning rate.

This classification architecture enables a precise and temporally aligned prediction of impact instants and completes the spatio-temporal processing pipeline of our hybrid approach.

\section{Experiments and results}
\label{sec:resultats_experimentaux}

This section presents the experimental evaluation of our hybrid STGCN-GRU-BiLSTM architecture for precise impact detection during falls. We first describe the experimental setup, then analyze performance through an ablation study, comparisons with the state of the art, and in-depth analyses of impact dynamics.

\subsection{Experimental setup}
This section presents the experimental methodology used to evaluate the performance of our STGCN-GRU-BiLSTM architecture. We detail the datasets, the evaluation protocols and the training parameters used to ensure the reproducibility of the results.

\subsubsection{Datasets}

Our evaluation relies on two complementary datasets. The main dataset is our improved version of UP-Fall, presented in Chapter~\ref{chap:data}, which integrates 3D skeletal data extracted with \textit{MediaPipe BlazePose} (33 joints) and precise annotations of impact instants.
The UMAFall dataset is used for cross-dataset validation and generalization assessment. It includes 17 subjects performing 3 fall types (forward, backward, lateral) corresponding to similar types in the UP-Fall dataset, which allows a robust evaluation of the generalization ability of the model.

\subsubsection{Training and test protocol}
The 3D skeletal data of the improved UP-Fall dataset are split into three sets, namely training (80\%), validation (10\%) and test (10\%). To ensure a representative evaluation, two fall sequences of each subject are selected for the test set, which allows the generalization ability to be assessed across different individuals and fall scenarios.

\subsubsection{Model parameters}
\begin{center}
\small
\captionof{table}{Model training parameters.}
\label{tab6}
\begin{tabular}{l l}
\hline
\textbf{Network parameters} & \textbf{Values} \\
\hline
Epochs & 300 \\
Batch size & 8 \\
Dropout & 0.25 \\
Learning rate & 0.0001 \\
Activation function & Sigmoid \\
Optimization algorithm & Adam \\
Adam epsilon & 1e-08 \\
Loss function & Binary Cross Entropy \\
k-hops & 2 \\
Hidden size  & 80, 40, 40, 80 \\
GRU units & 33, 33 \\
Input joints & 33 \\
Input channels & 3 \\
Sequence length & 100 \\
\hline
\end{tabular}
\end{center}
The detailed hyperparameter configuration is given in Table~\ref{tab6}. The architecture uses a two-hop adjacency matrix (k=2) to capture the interactions between immediate and secondary neighboring joints. Training is performed with the Adam optimizer over 300 epochs.

\subsubsection{Evaluation metrics}

To evaluate the performance of our impact detection model, we use seven complementary metrics that allow a thorough analysis of its classification ability. These metrics are computed from the true positives (TP), true negatives (TN), false positives (FP) and false negatives (FN).

Accuracy measures the overall proportion of correct predictions
\begin{equation}
\text{Accuracy} = \frac{\text{TP} + \text{TN}}{\text{TP} + \text{TN} + \text{FP} + \text{FN}}
\label{eq:accuracy}
\end{equation}

Precision evaluates the reliability of positive impact predictions
\begin{equation}
\text{Precision} = \frac{\text{TP}}{\text{TP} + \text{FP}}
\label{eq:precision}
\end{equation}

Recall (sensitivity) quantifies the ability to identify all true impacts
\begin{equation}
\text{Recall} = \frac{\text{TP}}{\text{TP} + \text{FN}}
\label{eq:recall}
\end{equation}

Specificity measures the ability to identify non-impacts correctly
\begin{equation}
\text{Specificity} = \frac{\text{TN}}{\text{TN} + \text{FP}}
\label{eq:specificity}
\end{equation}

The F1-score combines precision and recall into a balanced metric
\begin{equation}
\text{F1-score} = \frac{2 \cdot \text{Precision} \cdot \text{Recall}}{\text{Precision} + \text{Recall}}
\label{eq:f1_score}
\end{equation}

The AUC-ROC (Area Under the ROC Curve) evaluates the ability to discriminate between the classes
\begin{equation}
\text{AUC-ROC} = \text{Area under the ROC curve}
\label{eq:auc_roc}
\end{equation}

The Matthews correlation coefficient (MCC) provides a balanced measure for imbalanced classes
\begin{equation}
\text{MCC} = \frac{\text{TP} \cdot \text{TN} - \text{FP} \cdot \text{FN}}{\sqrt{(\text{TP} + \text{FP})(\text{TP} + \text{FN})(\text{TN} + \text{FP})(\text{TN} + \text{FN})}}
\label{eq:mcc}
\end{equation}

These metrics allow a complete evaluation of impact detection performance, considering both the temporal precision and the reliability of the predictions under varied conditions.

\subsection{Ablation study}
To assess the contribution of each component of our architecture, we conducted a systematic ablation study comparing four variants of our model. This analysis quantifies the specific contribution of each module to the improvement of impact detection. The results in Table~\ref{tab:etude_ablation} show a clear performance progression as each component is added.
\begin{center}
\captionof{table}{Effect of each component on the impact detection system, with performance metrics on the test set. Bold values highlighted in blue indicate the best performance, obtained by the final proposed variant (\textbf{Our approach}).}
\label{tab:etude_ablation}
\begin{tabular}{llccc}
\toprule
\textbf{Model variant} & \textbf{Description} & \textbf{Accuracy} & \textbf{Precision} & \textbf{F1-score} \\
 &  & (\%) & (\%) & (\%) \\
\midrule
STGCN & Simple STGCN structure & 92.16 & 94.16 & 91.31 \\
STGCN-ConvLSTM & Uses ConvLSTM layers & 93.00 & 95.00 & 92.14 \\
STGCN-GRU & Uses GRU layers for & 93.50 & 93.36 & 92.68 \\
 & faster analysis & & & \\
\textbf{Our approach} & Combines GRU and BiLSTM layers & \bestperf{97.50} & \bestperf{98.11} & \bestperf{97.26} \\
 & for a complete analysis & & & \\
\bottomrule
\end{tabular}
\end{center}
The baseline STGCN model reaches an accuracy of 92.16\%, a solid reference performance that shows the effectiveness of graph convolutions for capturing the spatial relationships between joints. Adding ConvLSTM layers slightly improves performance to 93.00\% accuracy, which confirms the importance of temporal modeling for impact detection.

Replacing ConvLSTMs with GRU units brings a modest improvement to 93.50\% accuracy. More significantly, this change considerably reduces the computational complexity, as detailed in Table~\ref{tab:analyse_computationnelle}. It reduces the training time by 82.4\% (from 3h40 to 39 min), the number of trainable parameters by 31.8\% (from 858,705 to 585,999) and the VRAM usage by 35.4\% (from 193.53 to 124.92 MB), while keeping an effective temporal modeling (93.50\% accuracy versus 93.00\% for ConvLSTM, a gain of 0.5 points despite the reduced complexity). This transition validates our hypothesis on the efficiency of GRUs for this specific task.
The complete STGCN-GRU-BiLSTM architecture achieves the best performance, with 97.50\% accuracy, 98.11\% precision and a 97.26\% F1-score. This substantial gain of 4 points over STGCN-GRU demonstrates the value of bidirectional modeling for the precise localization of the impact instant.
The ablation study shows that each component contributes synergistically to the performance improvement. STGCNs effectively capture spatial relationships, GRUs provide efficient temporal modeling at a reduced computational cost, and BiLSTMs provide the bidirectional contextualization needed for precise and robust impact detection.

\subsection{Effect of preprocessing on performance}
To assess the direct effect of our 3D skeletal data preprocessing methodology, we compared the performance of all algorithms on two versions of the UP-Fall dataset, namely the raw 3D skeletal data extracted directly and our improved, preprocessed version.
Raw skeletal data, although they offer a 3D representation of movement, often contain artifacts such as people in the background, partial occlusions or inconsistencies in joint detection. Our preprocessing methodology applies several improvement techniques, including the extraction of the main subject, the correction of detection errors and the normalization of the sequences, to obtain higher-quality 3D skeletal data.
\begin{center}
\captionof{table}{Effect of data preprocessing on the performance of state-of-the-art algorithms, comparing the original and improved UP-Fall datasets. Bold values highlighted in blue indicate the best performance.}
\label{tab:effet_pretraitement}
\begin{tabular}{l|l|c|c|c|c}
\hline
\textbf{Model} & \textbf{Dataset} & \textbf{Accuracy} & \textbf{Precision} & \textbf{Recall} & \textbf{Specificity} \\
&  & (\%) & (\%) & (\%) & (\%) \\
\hline
CNN \cite{ha2024fall}& Original data & 92.00 & 87.71 & 94.24 & 84.21\\
& Improved data & \bestperf{96.00} & \bestperf{97.18} & \bestperf{100} & \bestperf{87.88} \\
\hline
LSTM \cite{castro2023fall}& Original data & 80.00 & 71.66 & 77.71 & \bestperf{90.91} \\
& Improved data & \bestperf{85.00} & \bestperf{81.00} & \bestperf{85.27} & 88.33\\
\hline
BiLSTM \cite{csengul2022deep}& Original data & 88.10 & 83.77 & 87.83 & 80.30 \\
& Improved data & \bestperf{93.50} & \bestperf{95.58} & \bestperf{100} & \bestperf{89.25}\\
\hline
STGCN \cite{abdo2023human}& Original data & 72.00 & 69.95 & 73.85 & 68.57\\
& Improved data & \bestperf{87.43} & \bestperf{84.74} & \bestperf{90.86} & \bestperf{91.18}\\
\hline
\textbf{Our approach} & Original data & 95.00 & 96.43 & 100 & 85.71\\
& Improved data & \bestperf{97.00} & \bestperf{97.86} & \bestperf{100} & \bestperf{91.71}\\
\hline
\end{tabular}
\end{center}
As shown in Table~\ref{tab:effet_pretraitement}, the comparison reveals substantial improvements for all tested algorithms. STGCN shows the largest improvement, from 72\% to 87.43\% accuracy, while our method maintains a consistently superior performance, rising from 95\% to 97\%. These results validate the effectiveness of our skeletal data preprocessing approach and demonstrate its general applicability. The performance gains observed for all state-of-the-art algorithms confirm the value of our preprocessing methodology for impact detection systems during falls.

\subsection{Comparison with the state of the art}

This section evaluates the effectiveness of our STGCN-GRU-BiLSTM model against state-of-the-art algorithms on individual fall scenarios. All models were trained and tested on our improved UP-Fall dataset, preprocessed with our semi-automatic annotation technique. The evaluation covers five distinct fall types tested separately, namely backward fall from standing (\textit{FB+Standing}), forward fall using the knees (\textit{FKnee+Standing}), forward fall using the hands (\textit{FH+Standing}), fall while sitting (F+Sitting) and lateral fall (\textit{Fside+Standing}).
As shown in Table~\ref{tab:comparaison_scenarios}, our proposed method performs best across the fall scenarios, with the highest accuracies for backward falls from standing (96.50\%) and falls while sitting (97.50\%). These results are explained by the distinctive body movement patterns associated with these fall types, which our multi-component architecture captures effectively.
For backward falls from standing, the spatial configurations are handled effectively by the STGCN component, while the GRU layers capture the temporal dynamics of the joint movements. For falls while sitting, where movements are more subtle, the BiLSTM layer provides a critical bidirectional analysis that captures the past and future temporal context. This ability allows the model to distinguish normal sitting movements from actual impact events.
The consistently high performance across fall types validates the robustness of our hybrid architecture and its ability to adapt to the diverse fall dynamics encountered in real scenarios.
\begin{center}
\captionof{table}{Performance analysis per individual fall scenario using state-of-the-art algorithms on the improved UP-Fall dataset (abbreviations FB, backward fall; FH, forward fall using hands; FKnee, forward fall using knees; FSide, lateral fall; FSitting, fall while trying to sit down). Bold values highlighted in blue indicate the best performance.}
\label{tab:comparaison_scenarios}
\small
\setlength{\tabcolsep}{3pt}
\begin{tabular}{llccccccc}
\toprule
\textbf{Activity} & \textbf{Algorithms} & \textbf{Accuracy} & \textbf{Precision} & \textbf{F1-score} & \textbf{Specificity} & \textbf{Recall} & \textbf{AUC ROC} & \textbf{MCC} \\
 & & (\%) & (\%) & (\%) & (\%) & (\%) & (\%) & (\%) \\
\midrule
\multirow{5}{*}{\textbf{FB+Standing}}
& CNN \cite{ha2024fall} & 94.50 & \bestperf{96.07} & 93.76 & 84.51 & \bestperf{100} & 96.17 & 88.24 \\
& LSTM \cite{castro2023fall}& 92.50 & 87.50 & 90.31 & \bestperf{100} & 90.32 & 95.16 & 82.31 \\
& BiLSTM \cite{csengul2022deep} & 94.00 & 93.93 & 93.22 & 88.24 & 94.97 & 92.60 & 86.53 \\
& STGCN \cite{abdo2023human}& 90.00 & 88.90 & 89.58 & 95.69 & 86.61 & 91.25 & 80.12 \\
& \textbf{Our approach} & \bestperf{96.50} & 96.05 & \bestperf{96.17} & 95.77 & 95.77 & \bestperf{99.09} & \bestperf{92.39} \\
\midrule
\multirow{5}{*}{\textbf{FKnee+Standing}}
& CNN \cite{ha2024fall} & 84.50 & 75.78 & 78.91 & 84.50 & 83.23 & 90.72 & 64.80 \\
& LSTM \cite{castro2023fall}& 85.50 & 75.78 & 78.91 & \bestperf{100} & 81.44 & 90.72 & 64.80 \\
& BiLSTM \cite{csengul2022deep}& 82.50 & 74.26 & 76.82 & \bestperf{100} & 79.04 & 89.52 & 61.93 \\
& STGCN \cite{abdo2023human}& 80.00 & 72.60 & 74.33 & \bestperf{100} & 88.02 & 97.64 & 66.59 \\
& \textbf{Our approach} & \bestperf{86.00} & \bestperf{77.05} & \bestperf{80.53} & \bestperf{100} & \bestperf{89.76} & \bestperf{97.66} & \bestperf{67.10} \\
\midrule
\multirow{5}{*}{\textbf{FH+Standing}}
& CNN \cite{ha2024fall} & 87.00 & 90.71 & 85.78 & 69.77 & \bestperf{100} & 95.41 & 75.37 \\
& LSTM \cite{castro2023fall} & 89.50 & 92.22 & 88.83 & 75.58 & \bestperf{100} & 87.79 & 79.89 \\
& BiLSTM \cite{csengul2022deep}& 90.00 & 92.86 & 89.01 & 75.00 & 88.37 & 88.50 & 80.18 \\
& STGCN \cite{abdo2023human} & 87.00 & 90.71 & 85.98 & 69.77 & 98.15 & 84.88 & 75.37 \\
& \textbf{Our approach} & \bestperf{90.00} & \bestperf{93.65} & \bestperf{89.49} & \bestperf{79.07} & 98.25 & \bestperf{88.66} & \bestperf{80.25} \\
\midrule
\multirow{5}{*}{\textbf{F+Sitting}}
& CNN \cite{ha2024fall}& 94.00 & 95.68 & 93.27 & 83.27 & \bestperf{100} & \bestperf{99.96} & 87.38 \\
& LSTM \cite{castro2023fall}& 76.50 & 74.88 & 75.25 & 73.97 & 77.95 & 75.96 & 50.83 \\
& BiLSTM \cite{csengul2022deep}& 84.50 & 75.78 & 78.91 & 84.50 & 89.76 & 90.72 & 64.80 \\
& STGCN \cite{abdo2023human}& 92.16 & 94.16 & 91.31 & 81.08 & 95.16 & 90.54 & 82.48 \\
& \textbf{Our approach} & \bestperf{97.50} & \bestperf{98.11} & \bestperf{97.26} & \bestperf{93.15} & \bestperf{100} & 96.58 & \bestperf{94.67} \\
\midrule
\multirow{5}{*}{\textbf{Fside+Standing}}
& CNN \cite{ha2024fall}& 88.00 & 79.31 & 83.06 & \bestperf{100} & 85.54 & 92.77 & 70.81 \\
& LSTM \cite{castro2023fall}& 82.00 & 74.60 & 76.90 & 92.11 & 79.63 & 85.87 & 59.41 \\
& BiLSTM \cite{csengul2022deep}& 89.50 & 82.20 & 85.71 & \bestperf{100} & 87.04 & \bestperf{93.83} & 74.87 \\
& STGCN \cite{abdo2023human}& 87.50 & 78.33 & 81.92 & \bestperf{100} & 84.34 & 92.17 & 69.13 \\
& \textbf{Our approach} & \bestperf{90.00} & \bestperf{82.76} & \bestperf{86.29} & \bestperf{100} & \bestperf{87.65} & \bestperf{93.83} & \bestperf{75.78} \\
\bottomrule
\end{tabular}
\end{center}
\subsection{Cross-dataset generalization}

To evaluate the generalization ability of our approach, we tested its performance on the UMAFall dataset, which is completely distinct from the UP-Fall dataset used for training. This cross-dataset evaluation explores the ability of the algorithms to handle unseen fall scenarios from a different acquisition environment, including lateral, forward and backward falls that correspond to similar types in UP-Fall.

As shown in Table~\ref{tab:generalisation_umafall}, when our method is trained on the improved UP-Fall data and tested on UMAFall, it reaches 95 to 97\% accuracy on all fall types, significantly outperforming the LSTM approaches (72.5 to 93.5\%) and demonstrating a robust generalization. These results confirm that our hybrid architecture captures fall patterns that generalize beyond the specific training dataset.

The consistently high performance on an external dataset validates the robustness of our approach and its ability to adapt to different acquisition conditions and populations, a crucial aspect for the practical deployment of impact detection systems.

\begin{center}
\captionof{table}{Generalization performance, with training on improved UP-Fall and testing on individual UMAFall scenarios. Bold values highlighted in blue indicate the best performance.}
\label{tab:generalisation_umafall}
\small
\setlength{\tabcolsep}{3pt}
\begin{tabular}{llccccccc}
\toprule
\textbf{Activity} & \textbf{Algorithms} & \textbf{Accuracy} & \textbf{Precision} & \textbf{F1-score} & \textbf{Specificity} & \textbf{Recall} & \textbf{AUC ROC} & \textbf{MCC} \\
& & (\%) & (\%) & (\%) & (\%) & (\%) & (\%) & (\%) \\
\midrule
\multirow{5}{*}{\textbf{FB+Standing}}
& CNN \cite{ha2024fall}& 90.00 & 92.86 & 89.01 & 75.00 & \bestperf{100} & 87.50 & 80.18 \\
& LSTM \cite{castro2023fall}& 72.50 & 71.42 & 71.53 & 67.50 & 75.83 & 71.67 & 43.08 \\
& BiLSTM \cite{csengul2022deep}& 92.50 & 94.44 & 91.89 & 81.25 & \bestperf{100} & 90.62 & 84.98 \\
& STGCN \cite{abdo2023human}& 90.00 & 92.54 & 89.39 & 76.74 & 88.37 & 88.37 & 79.81 \\
& \textbf{Our approach} & \bestperf{97.00} & \bestperf{97.86} & \bestperf{96.52} & \bestperf{90.91} & \bestperf{100} & \bestperf{95.45} & \bestperf{93.28} \\
\midrule
\multirow{5}{*}{\textbf{FH+Standing}}
& CNN \cite{ha2024fall}& 90.00 & 92.86 & 89.01 & 75.00 & \bestperf{100} & 87.50 & 80.18 \\
& LSTM \cite{castro2023fall}& 89.50 & 88.21 & 87.67 & 80.95 & 93.43 & 87.19 & 75.40 \\
& BiLSTM \cite{csengul2022deep}& 91.00 & 91.46 & 89.07 & 77.78 & 97.08 & 87.43 & 78.79 \\
& STGCN \cite{abdo2023human}& 94.00 & 95.77 & 93.11 & 82.86 & \bestperf{100} & 91.43 & 87.09 \\
& \textbf{Our approach} & \bestperf{95.00} & \bestperf{96.43} & \bestperf{94.30} & \bestperf{85.71} & \bestperf{100} & \bestperf{92.86} & \bestperf{89.21} \\
\midrule
\multirow{5}{*}{\textbf{Fside+Standing}}
& CNN \cite{ha2024fall}& 90.00 & 88.67 & 88.31 & 82.54 & 93.43 & 87.99 & 76.65 \\
& LSTM \cite{castro2023fall}& 93.50 & 95.36 & 92.68 & 82.19 & \bestperf{100} & 91.10 & 86.35 \\
& BiLSTM \cite{csengul2022deep}& 93.50 & \bestperf{95.58} & 92.22 & 80.30 & \bestperf{100} & 90.15 & 85.56 \\
& STGCN \cite{abdo2023human}& 89.50 & 88.21 & 87.67 & 80.95 & 93.44 & 87.19 & 75.40 \\
& \textbf{Our approach} & \bestperf{96.00} & 97.18 & \bestperf{95.32} & \bestperf{87.88} & \bestperf{100} & \bestperf{100} & \bestperf{91.06} \\
\bottomrule
\end{tabular}
\end{center}

\subsection{Role of joints in impact detection}

To investigate the role of body joints in impact detection during falls, we conducted an analysis focused on the joint activation patterns associated with the impact across various subjects performing similar fall scenarios.
We used an attention vector mechanism in our STGCN-GRU-BiLSTM framework to prioritize joints dynamically according to their relevance. The attention vector $V_a$ exploits the adjacency matrix to guide the graph convolution process, which allows a dynamic weighting of the joint connections according to the impact forces experienced.
As illustrated in Figure~\ref{fig:articulations_attention}, our results identify several critical joints with consistently high attention scores, namely the head, the right shoulder, the left elbow, the right wrist, the left hip and the right knee. These joints are the most likely initial contact points or the areas subjected to significant forces during impact events.
This identification of critical joints by our attention mechanism shows remarkable correspondences with the variable selection results obtained on inertial data in Chapter~\ref{chap:ml}. The random forest analysis had identified as most discriminative the acceleration signals from the sensors placed at the neck (NeckACCZ), the ankle (AnkACCX) and the belt (BeltACCY). These locations correspond closely to the anatomical regions highlighted by our attention analysis, the neck being close to the head, the ankle being directly linked to the dynamics of the lower limbs (hip and knee), and the belt reflecting the movements of the central trunk.
However, our skeleton-based approach reveals important nuances compared with the inertial analysis. While inertial sensors favor the areas of strong acceleration during impact (trunk, extremities), the analysis of visual data puts more emphasis on the joints involved in protective and postural stabilization mechanisms. The identification of the left elbow and the right wrist as critical joints, for example, suggests the importance of the protective reflexes of the upper limbs during the fall, information that is hard to obtain from inertial sensors placed on the trunk alone.
This complementarity between modalities highlights several fundamental aspects of impact detection. On the one hand, inertial data excel at detecting the abrupt dynamic changes characteristic of ground contact, focusing on areas of strong deceleration. On the other hand, skeletal data reveal global body coordination patterns and the adaptive strategies implemented before, during and after the impact. This duality explains why some joints (such as the upper limbs) appear critical in the visual analysis although they are not among the most discriminative inertial variables.
The consistent activation of these specific joints across various subjects and fall scenarios confirms their crucial role in impact detection. This analysis identifies the critical body areas, which paves the way for targeted protection systems for the most vulnerable body parts during falls, and for an optimized multimodal approach that exploits the complementary strengths of each sensor modality.

\begin{center}
\includegraphics[width=0.95\textwidth]{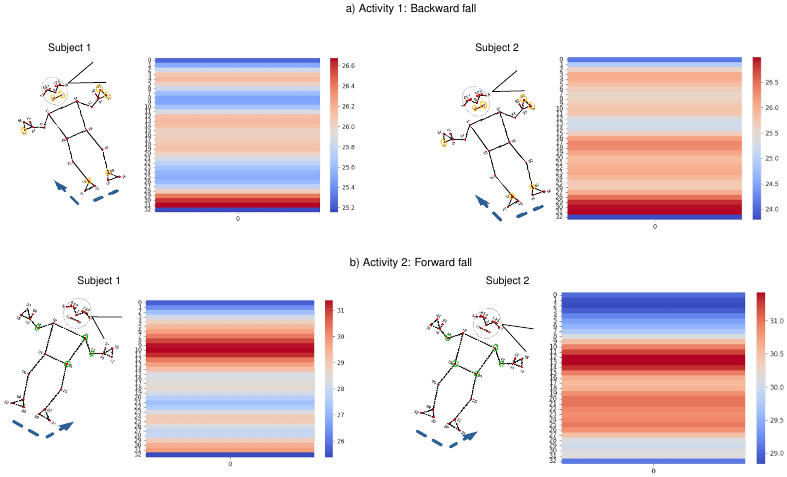}
\captionof{figure}{Visualization of the attention vector and of the role of body joints for two different fall types performed by two different subjects.
a) Activity 1, backward fall.
b) Activity 2, forward fall.
The dashed blue arrow indicates the direction of the fall. The heatmaps represent the attention intensity on each joint over time (horizontal axis) for the different body joints (vertical axis).}
\label{fig:articulations_attention}
\end{center}

\subsection{Analysis of impact dynamics through the BiLSTM}
To investigate the ability of the BiLSTM layers of our model to characterize human movement dynamics, particularly for impact detection during falls, we conducted a complete analysis of the learned feature representations.

After training our model, we ran tests with fixed-length inputs (60, 90 and 180 images) taken from the same test data, representing falls at different speeds. We then extracted the latent feature representations of the BiLSTM layer for each fixed-length sequence. To visualize these high-dimensional features, we used autoencoders to project the multidimensional impact data into a lower-dimensional space, which reveals how fall speed influences the feature representations.
The resulting plot, shown in Figure~\ref{fig:dynamiques_impact}, reveals distinct patterns for each fall type. Figure~\ref{fig:dynamiques_impact}a illustrates the dynamics of forward falls, where the data points form three distinct clusters corresponding to the different sequence durations. Fast falls (60 images, in green) form a compact cluster in the lower left part, medium-speed falls (90 images, in purple) occupy an intermediate position, and slow falls (180 images, in blue) spread across the upper right part. This spatial separation shows that our model effectively captures the temporal nuances of forward falls.
Figure~\ref{fig:dynamiques_impact}b presents a similar but distinct organization for backward falls. The three speed clusters follow a different geometric pattern, with a distribution more spread out horizontally. This difference in topology between the two fall types confirms that the BiLSTM learns representations specific to the fall type, capturing the distinct biomechanical dynamics of forward and backward falls.
The clear separation between the speed clusters within each fall type validates the ability of the model to distinguish fine temporal dynamics. This granularity is crucial for precise impact detection because it allows the system to adapt to variations in fall speed while remaining specific to the type of movement.
These results confirm that the model generalizes effectively to different fall scenarios and successfully characterizes impact events based on both speed and type. This ability is crucial to assess the robustness of the model in real scenarios with variable fall speeds.

\begin{center}
\includegraphics[width=0.9\textwidth]{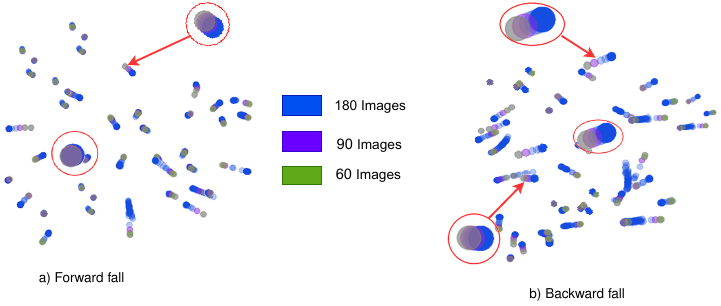}
\captionof{figure}{Autoencoder visualization of impact dynamics for two fall types (forward and backward) from the improved UP-Fall dataset. Our model identifies consistent features from temporal sequences of different fixed lengths of the same fall.}
\label{fig:dynamiques_impact}
\end{center}

\subsection{Visual comparison with state-of-the-art algorithms}

To illustrate concretely the improvements brought by our method, we present a visual comparison of impact detection between the classical STGCN algorithm and our STGCN-GRU-BiLSTM approach.
An example is given in Figure~\ref{fig:comparaison_visuelle}. The classical STGCN algorithm, despite a satisfactory overall performance, does not consistently match the impact with the visually observed events. In contrast, our proposed STGCN-GRU-BiLSTM algorithm correctly detects the impact at image F5, which corresponds precisely to the moment of ground contact observed visually.
This comparison underlines the effectiveness of our method for detecting impact events precisely during falls, and it contributes to the development of a more reliable and temporally precise fall detection system.

\begin{center}
\includegraphics[width=0.95\textwidth]{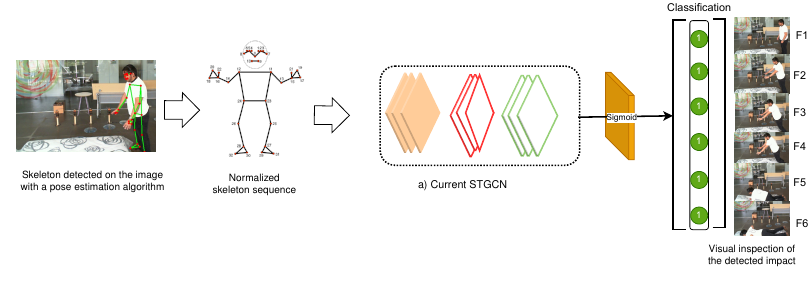}
\includegraphics[width=0.95\textwidth]{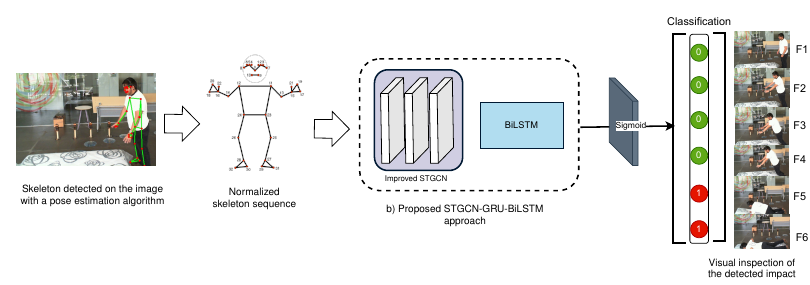}
\captionof{figure}{Visual comparison of the detected impact. (a) The current STGCN \cite{duan2022dg} trained on the initial UP-Fall dataset fails to detect the impact precisely. (b) Our STGCN-GRU-BiLSTM approach trained on the improved UP-Fall dataset detects the exact moment of impact (F5). F1 to F6 refer to the images of the sequence.}
\label{fig:comparaison_visuelle}
\end{center}

\subsection{Impact detection under partial occlusion}

Real-world deployment of impact detection systems often faces scenarios in which subjects are partially occluded by objects in the environment during fall events. To evaluate the robustness of our model under such conditions, we analyzed impact detection performance under different partial occlusion scenarios. Full visibility is the experimental reference reported throughout this chapter.

\begin{table}[h]
\centering
\caption{Impact detection performance under partial occlusion scenarios.}
\label{tab:occlusion_performance}
\begin{tabular}{lcc}
\hline
\textbf{Visibility condition} & \textbf{Active joints} & \textbf{Accuracy (\%)} \\
\hline
Full visibility (reference) & 33/33 (100\%) & 97.50 \\
Only the upper body visible & 23/33 (70\%) & 95.20 \\
Only the lower body visible & 10/33 (30\%) & 76.60 \\
\hline
\end{tabular}
\end{table}

Our STGCN-GRU-BiLSTM architecture shows robust impact detection performance under partial occlusion thanks to several adaptive mechanisms, namely the graph convolution operations that exploit the anatomical relationships between joints, the bidirectional BiLSTM processing that maintains the temporal context across occlusion events, and the attention mechanisms that focus dynamically on the visible joints.
As shown in Table~\ref{tab:occlusion_performance}, when the upper body remains visible (common scenarios in which subjects fall behind desks, tables or low barriers, with 23 of the 33 joints remaining active), the model keeps an impact detection accuracy of 95.2\%. When only the lower body is visible (high barriers or obstacles hiding the upper torso, with only 10 of the 33 joints active), performance drops to 76.6\% because of the reduced joint information and the absence of critical upper-body cues for impact identification.
These results show that our method effectively identifies impact moments in fall events when upper-body visibility is maintained, while revealing limitations under severe occlusion. This analysis underlines the importance of upper-body joints in our impact detection approach and confirms the relative robustness of our architecture to realistic environmental constraints. These observations open perspectives for future improvements, notably the integration of missing-data completion techniques or the adaptation of attention mechanisms to make better use of the partial information available.

\subsection{Computational and memory analysis}
The computational efficiency of our proposed method was evaluated on the improved UP-Fall dataset with 3D skeletal data using a GeForce RTX 3080 Ti with 16 GB of memory. Although computational efficiency is not our main objective, our focus being the development of an accurate impact detection algorithm for falls, we report these metrics in Table~\ref{tab:analyse_computationnelle} to show the trade-offs between computational demand and memory consumption across model architectures. All models were evaluated under strictly identical conditions, with the same hardware configuration and a maximum of 300 epochs with early stopping (patience of 20 epochs on the validation loss), which guarantees the comparability of the timing metrics.

\begin{table}[ht]
\centering
\caption{Performance and resource analysis of the models with 3D skeletal data and standardized training conditions (300 epochs). The most favorable values for each metric are shown in bold and highlighted in blue.}
\label{tab:analyse_computationnelle}
\small
\setlength{\tabcolsep}{5pt}
\begin{tabular}{lccccc}
\toprule
\textbf{Models} & \textbf{Training} & \textbf{Test} & \textbf{Parameters} & \textbf{FLOPs} & \textbf{VRAM} \\
 & \textbf{time} & \textbf{time} & & & \\
\midrule
STGCN & 56 min & \bestperf{17 s} & \bestperf{344,809} & \bestperf{$2.1 \times 10^9$} & \bestperf{86.38 MB} \\
STGCN-ConvLSTM & 3h 40 min & 35 s & 858,705 & $8.3 \times 10^9$ & 193.53 MB \\
STGCN-GRU & \bestperf{39 min} & 20 s & 585,999 & $4.2 \times 10^9$ & 124.92 MB \\
Our approach & 41 min & 28 s & 1,417,524 & $1.27 \times 10^{10}$ & 212.65 MB \\
\bottomrule
\end{tabular}
\end{table}

The baseline STGCN reaches a training time of 56 minutes and a test time of 17 seconds. It requires $2.1 \times 10^9$ FLOPs per inference, with 344,809 parameters and 86.38 MB of VRAM. This configuration offers a reference computational efficiency but limited temporal modeling capabilities.
The STGCN-ConvLSTM variant, which incorporates a more complex temporal processing, requires $8.3 \times 10^9$ FLOPs per inference, 4 times more than the baseline. This translates into substantially higher computational resources, with a training time of 3 hours 40 minutes, a test time of 35 seconds, 858,705 parameters and 193.53 MB of VRAM. Significant efficiency gains are obtained with the STGCN-GRU architecture, which requires $4.2 \times 10^9$ FLOPs per inference and reduces the training time to 39 minutes and the test time to 20 seconds, with 585,999 parameters and 124.92 MB of VRAM. This demonstrates the computational advantages of GRU units over ConvLSTM approaches for temporal sequence modeling, with a 43\% reduction in test time.
Our final STGCN-GRU-BiLSTM model requires $1.27 \times 10^{10}$ FLOPs per inference, a factor of 6 relative to the baseline, and reaches a training time of 41 minutes and a test time of 28 seconds, with 1,417,524 parameters and 212.65 MB of VRAM. The relative efficiency of our architecture (a factor of 6 in FLOPs for a factor of 1.6 in test time) is explained by the optimization of matrix operations and the efficient parallelization of the BiLSTM components on GPU. Although it has the highest computational complexity among the compared models, this architecture benefits from the bidirectional modeling of temporal dependencies by the BiLSTM, which significantly improves impact detection accuracy and model robustness.
The strategic integration of GRUs and BiLSTMs in our architecture optimizes the trade-off between computational efficiency and detection performance. While GRUs provide a more efficient temporal processing than ConvLSTMs (20 s versus 35 s), adding the BiLSTM introduces a moderate computational overhead (28 s) that remains acceptable given the accuracy gains. Notably, despite having fewer parameters than our final model, STGCN-ConvLSTM requires a significantly longer training time, which underlines the efficiency of our architectural design.
These results demonstrate that our approach achieves superior impact detection performance while remaining computationally feasible for practical applications that require timely and accurate detection of fall events.

\section{Conclusion}
The experimental evaluation of our hybrid STGCN-GRU-BiLSTM architecture shows significant improvements in precise impact detection during falls. The ablation study reveals a performance progression as the modules are added. The complete architecture reaches an accuracy of 97.50\%, an improvement of 4 points over the STGCN-GRU variant. This gain validates the importance of bidirectional modeling for the fine temporal localization of impact instants.
Compared with the state of the art, our approach consistently outperforms existing methods on different fall types, such as backward falls and falls while sitting. These results underline the robustness of the model to the diversity of scenarios. The evaluation on the UMAFall dataset, which is independent of the training dataset, confirms the generalization ability of our model, with accuracies between 95\% and 97\%. This stability across datasets supports the application of the approach in real contexts.
Moreover, the analysis of the effect of the skeletal preprocessing shows that it improves the performance of several competing architectures. This proves that our data preprocessing \textit{pipeline} benefits all models and not only our hybrid architecture. The in-depth analyses of impact dynamics, notably through the BiLSTM module, and the interpretation of joint contributions provide qualitative insight into the internal detection mechanisms. These observations improve the understanding of the model behavior and support its explainability.
Finally, the computational study shows that, despite its structural complexity, the STGCN-GRU-BiLSTM architecture remains efficient, with reasonable training and inference times and a moderate memory footprint. It therefore offers a good compromise between accuracy, generalization and operational efficiency.

Despite its advantages, our STGCN-GRU-BiLSTM approach has several important limitations that motivate the exploration of more advanced architectures. The fundamental limitation is that the standard ST-GCN architecture can only model pairwise relationships between joints, which limits its ability to capture complex interactions involving several joints simultaneously. This constraint becomes critical during falls, where groups of joints interact in a coordinated way to maintain balance or absorb the impact.
The hybrid architecture, particularly its BiLSTM component, requires $1.27 \times 10^{10}$ FLOPs per inference, 6 times more than the baseline STGCN architecture ($2.1 \times 10^9$ FLOPs), which can limit its deployment on resource-constrained devices. The complex architecture, with many layers and different types of components, is more sensitive to the choice of hyperparameters and requires careful tuning. Finally, recurrent networks such as BiLSTMs, although effective at capturing temporal dependencies, suffer from inherent limitations when processing very long sequences and raise training stability challenges.
These limitations, particularly regarding the modeling of higher-order relationships between joints and computational efficiency, motivated our exploration of even more advanced approaches based on hypergraphs and \textit{State-Space Models}, as presented in the next chapter.


\chapter{Hypergraph-Mamba with relational knowledge distillation for impact detection during falls}
\label{chap:hmamba}
\minitoc
\newpage

\section{Introduction and motivation}

The approaches presented in the previous chapters established solid foundations for impact detection during falls. The previous chapter in particular demonstrated the effectiveness of the STGCN-GRU-BiLSTM architecture, which reaches 97.50\% accuracy by combining spatial modeling and bidirectional temporal processing.
However, several fundamental limitations remain. The most critical one is that classical graphs can only model pairwise relationships between joints, whereas impact events involve complex interactions between multiple groups of joints. Moreover, the STGCN-GRU-BiLSTM architecture remains computationally demanding, with sequential dependencies that limit parallelization, which hinders deployment on resource-constrained devices.

To overcome these limitations, this chapter introduces the Hypergraph-Mamba architecture, which makes three major contributions. First, a dual hypergraph modeling captures both the direct anatomical relationships and the complex functional interactions between groups of joints. Second, the integration of the Mamba architecture provides temporal processing with linear complexity and high sensitivity to sudden changes. Third, a relational knowledge distillation framework creates a lightweight version, DistillH-Mamba, which preserves the critical relationships while drastically reducing the computational requirements.

This approach aims to establish a new paradigm for impact detection, combining higher accuracy with optimal computational efficiency for real-time fall monitoring applications.

\subsection{Analysis of the limitations of standard GNNs}

Following the results of our STGCN-GRU-BiLSTM approach, several critical limitations were identified, revealing the inadequacy of standard GNN architectures for precise impact detection during falls.

\subsubsection{Fundamental restriction to pairwise relationships}

The main limitation lies in the structural inability of standard GNNs to model interactions involving more than two joints simultaneously. Simple graphs $G = (V, E)$ constrain each edge $e \in E$ to connect only two nodes, which forces an artificial decomposition of complex coordinations.

This restriction becomes problematic because
\begin{equation}
\text{Relation}(v_i, v_j) \neq \text{Coordination}(v_i, v_j, v_k, \ldots)
\end{equation}

The multi-joint interactions characteristic of impacts cannot be represented faithfully, which leads to a loss of information that is crucial for precise detection of the moment of ground contact.

\subsubsection{Effect on the modeling of body synergies}

This limitation has direct consequences on the ability to model the body synergies that are essential during falls. The coordination patterns that emerge at impact simultaneously involve multiple kinematic chains that cannot be decomposed without loss of information.
Standard GNNs artificially fragment these synergies into independent pairwise relationships and lose the global coherence needed to distinguish true impacts from similar movements such as sitting down or slipping. This fragmentation prevents the capture of the synchronous temporal coordination between groups of joints, of the global biomechanical constraints that govern impact responses, and of the force redistribution patterns characteristic of ground contact.
The inability to model these higher-order interactions directly translates into a significant decrease in detection accuracy, particularly in distinguishing true impacts from false positives. This structural limitation justifies the need for a hypergraph approach able to model natively the higher-order relationships characteristic of impact phenomena.

To address these fundamental limitations, we turn to hypergraph theory, which makes it possible to model multi-joint coordinations directly without artificial decomposition. The following section establishes the theoretical foundations of this approach, adapted to our impact detection problem.

\section{Theoretical foundations of hypergraphs}

This section establishes the theoretical foundations of our hypergraph-based impact detection approach. We first present the mathematical formalization adapted to skeletal data, then detail the practical construction of two-level hypergraphs that capture the complex relationships between joints during fall events.

\subsection{Hypergraph modeling of the skeleton for impact analysis}

Although the state of the art (Section~\ref{sec:hgnn}) presents the general concepts of hypergraphs, their specific application to impact detection during falls requires a mathematical formalization adapted to the constraints of skeletal movement and to the temporal dynamics of impact events.

\subsubsection{Adaptation to 3D skeletal data}

For our specific problem, we define a skeletal hypergraph $\mathcal{H} = (V, E)$ where $V = \{v_1, v_2, ..., v_{33}\}$ represents the 33 joints extracted by MediaPipe, and $E = \{e_1, e_2, ..., e_E\}$ encodes the multi-joint coordinations characteristic of impact events.

The incidence matrix $\mathbf{H} \in \mathbb{R}^{33 \times E}$ encodes the biomechanical relationships as
\begin{equation}
H_{i,j} =
\begin{cases}
1 & \text{if joint } v_i \text{ participates in coordination } e_j \\
0 & \text{otherwise}
\end{cases}
\end{equation}

\subsubsection{Degree matrices and normalization for impact detection}

To optimize information propagation during impact events, we define adapted degree matrices. The joint degree matrix $\mathbf{D}_v \in \mathbb{R}^{33 \times 33}$, where $D_v(i,i) = \sum_{j=1}^{E} H_{i,j}$, quantifies the involvement of joint $i$ in impact coordinations. The coordination degree matrix $\mathbf{D}_e \in \mathbb{R}^{E \times E}$, where $D_e(j,j) = \sum_{i=1}^{33} H_{i,j}$, determines the complexity of coordination $j$.

\subsubsection{Hypergraph Laplacian for temporal modeling}

Modeling higher-order relationships in hypergraphs traditionally relies on Laplacian formulations designed for generic classification or clustering tasks \cite{gu2024hypergraph,yadati2019hypergcn}. These approaches do not account for the specificities of biomechanical dynamics during critical events such as falls, where joint coordinations evolve according to characteristic temporal patterns.

To address this limitation, we propose an adapted formulation of the normalized hypergraph Laplacian that integrates the temporal diffusion properties specific to skeletal movements
\begin{equation}
\mathbf{L} = \mathbf{I} - \mathbf{D}_v^{-1/2} \mathbf{H} \mathbf{D}_e^{-1} \mathbf{H}^T \mathbf{D}_v^{-1/2}
\end{equation}
where $\mathbf{I} \in \mathbb{R}^{n \times n}$ is the identity matrix, with $n = 33$ the number of vertices.

This formulation offers two innovations over standard hypergraph Laplacians. On the one hand, it respects the anatomical structure of the 33 MediaPipe joints by modeling the natural force transmission pathways along the kinematic chains of the human body. On the other hand, it captures the energy diffusion patterns that propagate through joint coordinations during impact, a phenomenon absent from generic formulations.
This adaptation makes it possible to distinguish effectively real impact events, characterized by a rapid and structured propagation of energy through the hyperedges, from similar movements such as sitting down or slipping, which show different temporal diffusion patterns. The resulting matrix thus encodes the inter-joint information flows weighted by connectivity degrees, guiding the subsequent layers toward the most discriminative relationships for impact detection.

\subsection{Hypergraph construction from 3D skeleton data}

The effective construction of hypergraphs from 3D skeletal data is the central innovation of our approach to impact detection during falls. This section presents our dual representation methodology, which simultaneously processes first-order and second-order relationships between joints, capturing both the explicit coordinations and the implicit functional associations characteristic of impact events.
As illustrated in Figure~\ref{fig:hypergraph_construction}, our dual approach exploits both the original incidence matrix $\mathbf{H}$ (first order) and its transformation $\mathbf{H}_2 = \mathbf{H}\mathbf{H}^T$ (second order) to capture different levels of joint relationships, whose biomechanical interpretations are detailed in the following sections. This distinction between first and second order is of key importance to understand the physiological mechanisms underlying fall events. First-order relationships correspond to directly observable anatomical coordinations (such as the synchronization of shoulder, elbow and wrist during protective reflexes), while second-order relationships reveal more subtle functional co-activation patterns (such as postural compensations involving distant but biomechanically linked joint chains during the redistribution of impact forces).
This dual approach thus models not only the explicit anatomical structure of the human body but also the complex neuromuscular synergies that emerge in motor emergencies such as falls, offering a comprehensive representation of the body dynamics that are critical for precise detection of the impact instant.

\begin{center}
\includegraphics[width=0.94\textwidth]{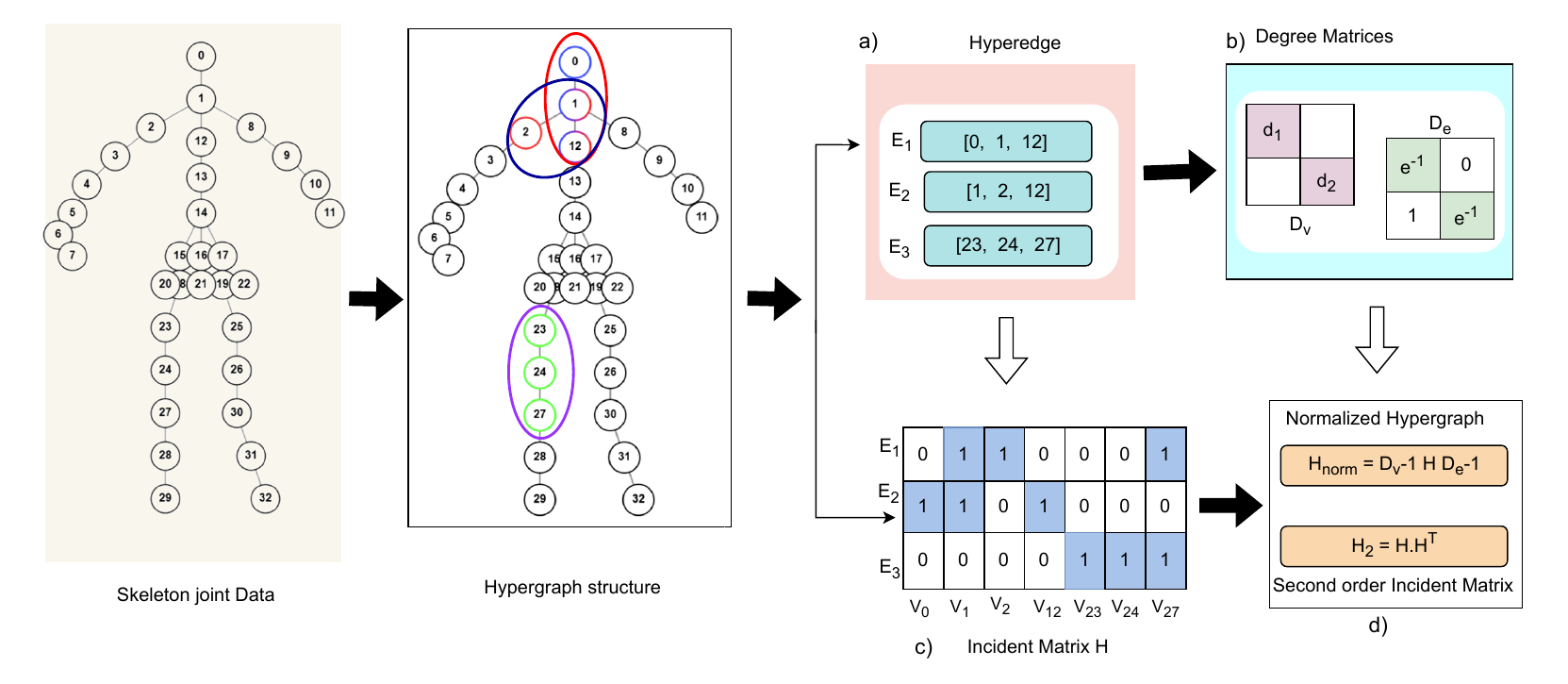}
\captionof{figure}{Construction process of dual-representation hypergraphs for skeletal joint data.
a) Hyperedges (E) based on anatomical relationships, representing the set of vertices (V) and their connections.
b) Degree matrices $\mathbf{D}_v$ (vertex degree) and $\mathbf{D}_e$ (hyperedge degree), capturing the connectivity of nodes and hyperedges.
c) Incidence matrix $\mathbf{H}$, where blue cells (value 1) indicate that a vertex belongs to a hyperedge and white cells (value 0) indicate no connection.
d) Normalized hypergraph Laplacian $\mathbf{H}_{norm} = \mathbf{D}_v^{-1} \mathbf{H} \mathbf{D}_e^{-1}$ and second-order incidence matrix $\mathbf{H}_2 = \mathbf{H}\mathbf{H}^T$.}
\label{fig:hypergraph_construction}
\end{center}

\subsubsection{First-order hypergraph representation}

The first-order representation directly uses the incidence matrix $\mathbf{H}$ to model the explicit anatomical relationships between groups of joints. It captures the structural constraints of the human body and the directly observable coordinations during movement, and it forms the basis of our analysis of impact patterns.

Our construction relies on the 33 joints extracted by MediaPipe Pose Estimation, organized according to anatomical and functional criteria specifically designed for impact detection. The hyperedges are defined to capture the multi-joint coordinations characteristic of fall events, based on biomechanical knowledge of the coordination patterns observed during impacts.
Hyperedge $E_1 = \{0, 1, 12\}$ connects the nose (joint 0), the left inner eye (joint 1) and the left shoulder (joint 12). It models the orientation of the head relative to the trunk, a crucial coordination for detecting frontal impacts, where head stabilization is an early indicator of loss of balance. The co-activation of these three joints reveals the anticipatory postural adjustments that precede the impact. Hyperedge $E_2 = \{1, 2, 12\}$ links the left inner eye (joint 1), the right inner eye (joint 2) and the left shoulder (joint 12). This configuration captures head stability during balance perturbations and is particularly sensitive to the abrupt changes in direction or acceleration characteristic of pre-impact phases. The coordination between visual landmarks and trunk orientation provides a distinctive signature of compensatory adjustments.
Hyperedge $E_3 = \{23, 24, 27\}$ connects the left hip (joint 23), the left knee (joint 24) and the left ankle (joint 27), representing the complete kinematic chain of the left lower limb. This hyperedge is essential to capture stabilization patterns during impact, notably the protective reflexes that involve the simultaneous coordination of the whole support chain.
The incidence matrix $\mathbf{H} \in \mathbb{R}^{J \times E}$ is built according to the process illustrated in Figure~\ref{fig:hypergraph_construction}. To ensure a balanced information propagation in our architecture, we apply a normalization based on the degree matrices, $H_{\text{norm}} = D_v^{-1/2} H D_e^{-1}$, where $D_v$ and $D_e$ are the vertex and hyperedge degree matrices respectively.

This first-order representation effectively captures the direct anatomical coordinations and the synergies explicitly defined by the structure of the human body, which constitutes the fundamental basis of our analysis of impact patterns.

\subsubsection{Second-order hypergraph representation}

The second-order representation is our major innovation. It is obtained by computing $\mathbf{H}_2 = \mathbf{H} \times \mathbf{H}^T$. This transformation creates a vertex-vertex matrix in which each entry $(i,j)$ indicates the number of hyperedges shared by joints $i$ and $j$, revealing the implicit functional associations between joints that are not directly connected in the original hypergraph.
This representation is particularly relevant for modeling impact events because ground contact generates complex force transmission patterns through the body, affecting joints well beyond the initial contact point. Joints that share several hyperedges develop stronger connections in $\mathbf{H}_2$, which indicates their tendency to show functional coordination during dynamic events. For example, if joints 1 and 12 appear together in hyperedges $E_1$ and $E_2$, they have a reinforced connection in $\mathbf{H}_2$, indicating a strong functional correlation during postural adjustments. This implicit information captures the co-activation patterns that emerge during adaptive responses to balance perturbations, which are particularly relevant to distinguish true impacts from similar movements.
The second-order representation also reveals the energy transmission pathways that propagate through the kinematic chains during impact. When an impact force is applied at a specific point of the body, it propagates according to predictable biomechanical patterns that involve coordinations between anatomically distant but functionally linked joints. This information is not directly accessible in the first-order representation but emerges naturally in $\mathbf{H}_2$.

\subsubsection{Complementarity of the representations}

Integrating the two representations in our dual-path architecture (Figure~\ref{fig:hypergraph_construction}) makes it possible to process the explicit and implicit information of joint coordinations simultaneously. This theoretical complementarity relies on the fact that direct relationships (first order) and emerging associations (second order) model distinct but synergistic aspects of body dynamics during falls.
The first-order representation focuses on capturing the anatomical constraints and the directly observable coordinations according to the natural structure of the skeleton. Conversely, the second-order representation reveals the implicit co-activation patterns and the potential energy transmission pathways that emerge from the interactions between shared hyperedges. This duality aims to provide a more complete modeling of the biomechanical mechanisms underlying impact events.

Our dual representation approach thus proposes a new paradigm for skeletal data analysis, in which the complex interactions characteristic of impact events are modeled through two complementary levels of higher-order relationships. This methodological innovation is the basis of the Hypergraph-Mamba architecture presented in the following sections, where these complementary representations are processed by parallel branches designed to detect the moment of impact during falls.

\section{Hypergraph-Mamba architecture}

This section presents our Hypergraph-Mamba architecture, which integrates dual hypergraph modeling with selective state-space models for precise impact detection during falls. Building on the theoretical foundations established in the state of the art (Sections~\ref{sec:hgnn} and \ref{sec:mambassm}), we detail our specific implementation, which overcomes the identified limitations of conventional approaches. Figure~\ref{fig:hypergraph_mamba_overall} gives an overview of the architecture.

\begin{center}
\includegraphics[width=0.9\textwidth]{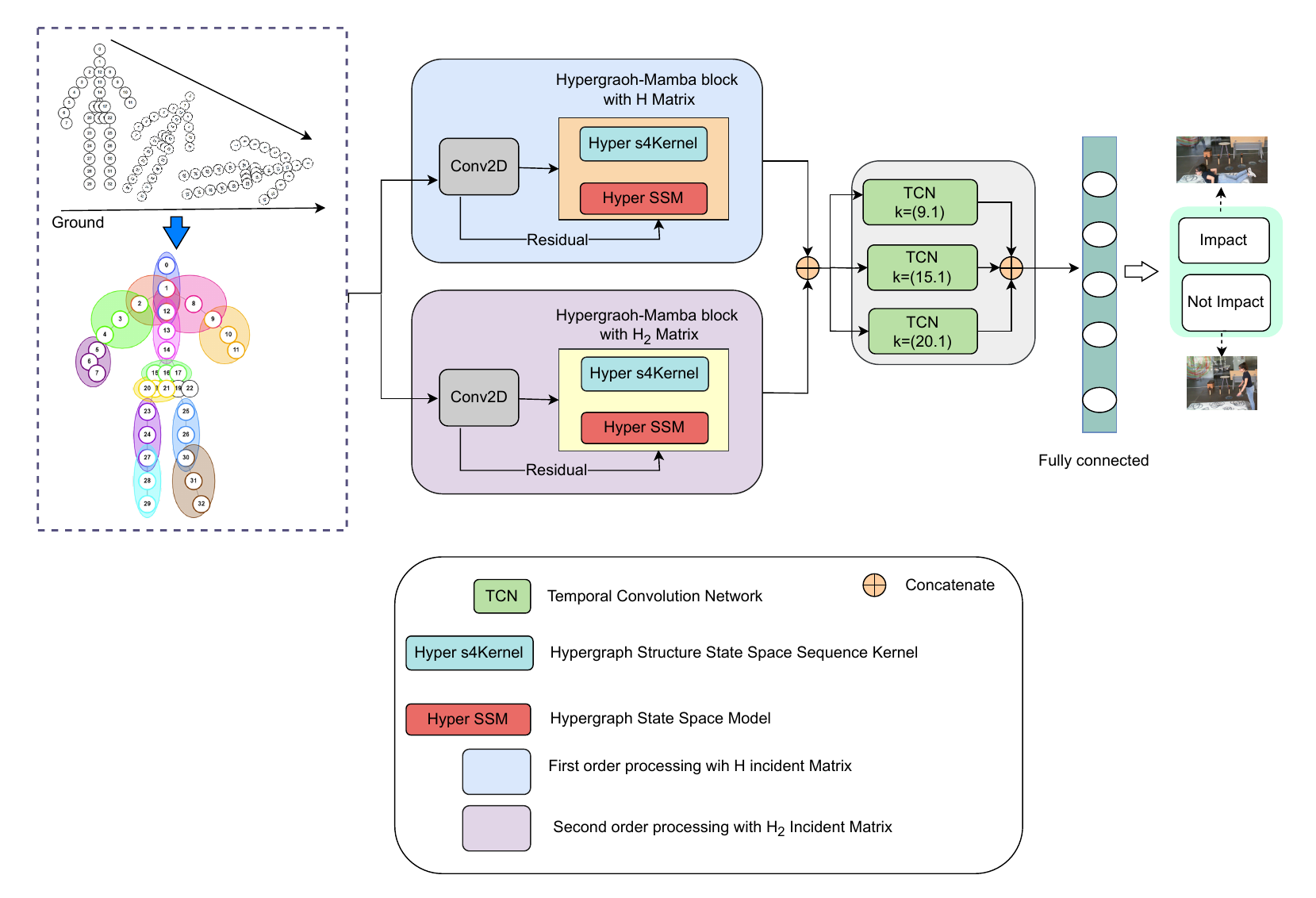}
\captionof{figure}{General Hypergraph-Mamba architecture.}
\label{fig:hypergraph_mamba_overall}
\end{center}

\subsection{Formulation of the impact detection problem}

Fall detection systems aim to identify whether a fall has occurred, but an effective medical intervention requires precise detection of the moment of impact, the critical point where the individual comes into contact with the ground and may be injured. Precisely identifying this moment can significantly reduce the response time and improve clinical outcomes, particularly for vulnerable populations.

Given a skeletal motion sequence $S = \{s_1, s_2, ..., s_n\}$ where each $s_i$ represents the 3D joint positions at time $i$, we define the impact detection problem as identifying the specific image $s_k$ where the impact occurs. For each image at time step $t$ (where $t \in \{1,2,...,n\}$), the skeleton is represented by a set of $J$ joints in 3D space. We denote the position of the $i$-th joint (where $i \in \{1,2,...,J\}$) at time $t$ as $j_i^t \in \mathbb{R}^3$, a 3D vector containing the coordinates $(x,y,z)$ of this joint. A complete skeleton image at time $t$ can therefore be represented as $s_t = \{j_1^t, j_2^t, ..., j_J^t\}$.

This formulation differs significantly from global fall detection, which typically provides a binary classification for the whole sequence. Our approach addresses the challenge of impact detection within confirmed fall events and focuses on identifying the precise moment when the body comes into contact with the ground, which is characterized by distinctive patterns in the skeletal configuration and in the movement dynamics. By precisely identifying this critical moment, our system enables a faster intervention and a better assessment of fall severity.

\subsection{Hypergraph-Mamba blocks}

The \textit{Hypergraph-Mamba} block is the central innovation of our architecture. It integrates the hypergraph representation with state-space models to identify the impact precisely within fall events. This block captures both the spatial relationships between joints and their temporal dynamics during the critical moment when the body comes into contact with the ground.

\begin{center}
\includegraphics[width=0.9\textwidth]{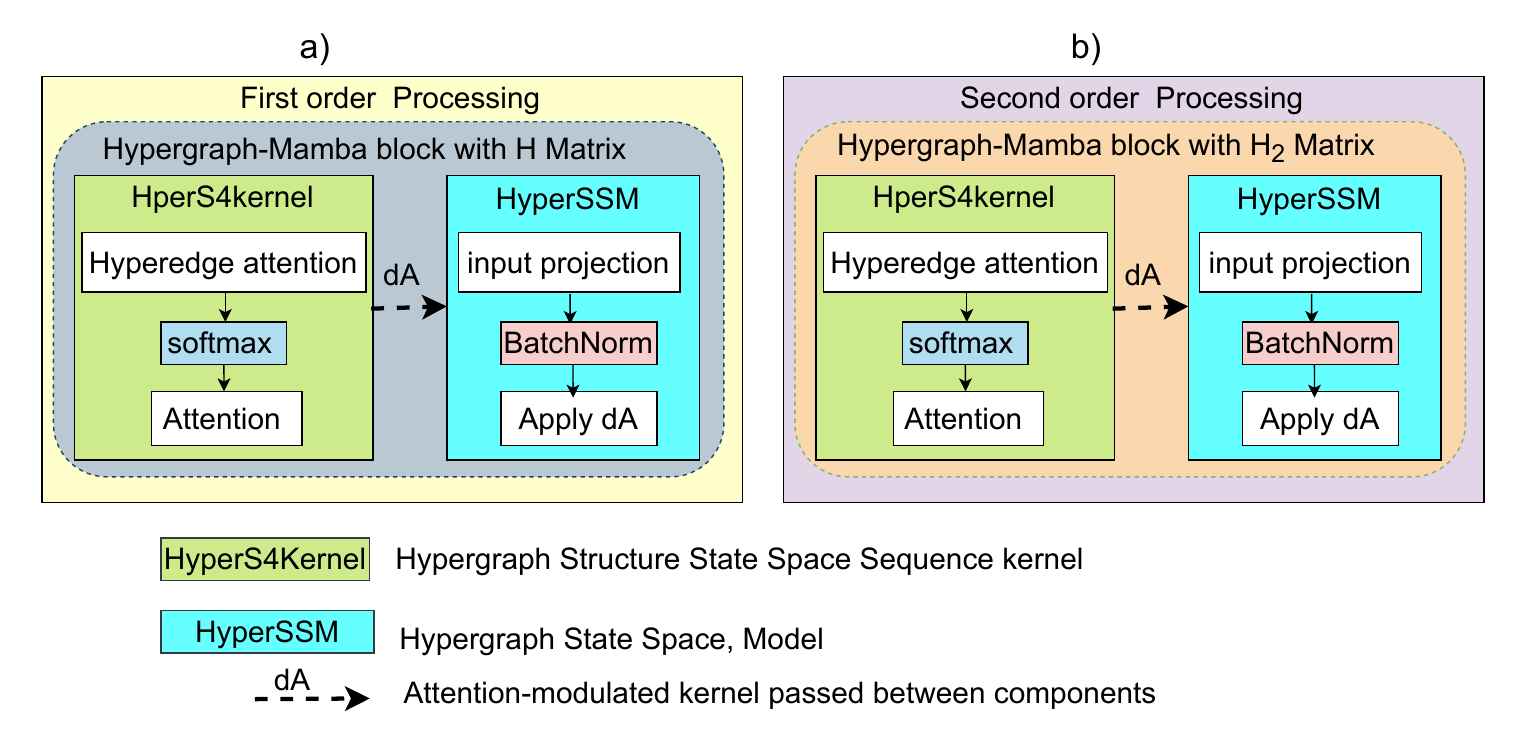}
\captionof{figure}{Hypergraph-Mamba block. a) First-order processing path using the hypergraph incidence matrix $\mathbf{H}$. b) Second-order processing path using the derived matrix $\mathbf{H}_2$.}
\label{fig:hypergraph_mamba_block}
\end{center}

\subsubsection{General block architecture}

As illustrated in Figure~\ref{fig:hypergraph_mamba_block}, the Hypergraph-Mamba block operates along two parallel paths, a first-order processing path using the original hypergraph incidence matrix $\mathbf{H}$ and a second-order path exploiting the derived matrix $\mathbf{H}_2$. Each path contains two key components, HyperS4Kernel and HyperSSM, which interact through an attention-modulated kernel passing mechanism.

This dual-path design allows the model to capture simultaneously the explicit anatomical relationships (first order) and the emerging coordination interactions (second order), providing a comprehensive understanding of the distinctive coordination patterns that occur at the precise moment of ground contact.

\subsubsection{HyperS4Kernel, the Hypergraph Structure State Space Sequence Kernel}

The \textit{Hypergraph Structure State Space Sequence Kernel} (HyperS4Kernel) serves as a spatial relationship encoder that turns the hypergraph structure into attention weights guiding temporal processing. It receives the skeletal joint features and computes a hypergraph-aware attention that respects anatomical relationships, producing an attention-modulated kernel that encodes which joint relationships are most relevant for the current temporal context. Given an input feature sequence $\mathbf{X} \in \mathbb{R}^{T \times J \times C}$, where $T$ is the sequence length, $J$ is the number of skeletal joints and $C$ is the feature dimension, the HyperS4Kernel computes state transitions that respect the underlying joint relationships through a hypergraph attention mechanism
\begin{equation}
\boldsymbol{\alpha} = \text{softmax}(\mathbf{W}_{\text{attn}})
\end{equation}
where $\mathbf{W}_{\text{attn}} \in \mathbb{R}^{J \times E}$ is a learnable parameter matrix representing the attention weights, $\boldsymbol{\alpha} \in \mathbb{R}^{J \times E}$ is the attention weight matrix, $J$ is the number of skeletal joints, and $E$ is the number of hyperedges.

These attention scores are modulated by the respective incidence matrix
\begin{equation}
\mathbf{A}_{\text{hyper}} = \boldsymbol{\alpha} \odot \mathbf{H}
\end{equation}
where $\mathbf{H} \in \mathbb{R}^{J \times E}$ is the hypergraph incidence matrix, $\mathbf{A}_{\text{hyper}} \in \mathbb{R}^{J \times E}$ is the hypergraph attention matrix, and $\odot$ denotes element-wise multiplication.

The hypergraph attention is aggregated along the hyperedge dimension
\begin{equation}
\mathbf{A}_{\text{node}} = \sum_{j=0}^{E-1} \mathbf{A}_{\text{hyper},j}
\end{equation}
where $\mathbf{A}_{\text{node}} \in \mathbb{R}^{J}$ is the aggregated node attention vector. The final attention-modulated kernel is computed as
\begin{equation}
\mathbf{dA} = \text{softmax}(\mathbf{K}) \odot \mathbf{A}_{\text{node}}
\end{equation}
where $\mathbf{K} \in \mathbb{R}^{J \times P \times P}$ is a learnable kernel matrix and $\mathbf{dA} \in \mathbb{R}^{J \times P \times P}$ is the final attention-modulated kernel.

\subsubsection{HyperSSM, the Hypergraph State Space Model}

The \textit{Hypergraph State Space Model} (HyperSSM) acts as the temporal dynamics processor and uses the attention-modulated kernel of the HyperS4Kernel to guide selective state updates. The selective gating mechanism allows the model to keep stable representations during normal movement while adapting quickly to the sudden changes characteristic of impact events.

HyperSSM receives the attention-modulated kernel $\mathbf{dA} \in \mathbb{R}^{J \times P \times P}$ from the HyperS4Kernel together with the input feature sequence $\mathbf{X} \in \mathbb{R}^{T \times J \times C}$. It processes the features through hypergraph-aware state transitions
\begin{equation}
\mathbf{h}_t = \phi(\mathbf{dA} \cdot \mathbf{h}_{t-1} + \mathbf{W}_{\text{in}}\mathbf{x}_t)
\end{equation}
where $\mathbf{h}_t \in \mathbb{R}^{J \times P}$ is the hidden state at time $t$, $\mathbf{x}_t \in \mathbb{R}^{J \times c_{\text{in}}}$ is the input feature, and $\mathbf{W}_{\text{in}} \in \mathbb{R}^{P \times c_{\text{in}}}$ is an input projection matrix.

The model implements a selective gating mechanism that effectively detects sudden changes in joint dynamics
\begin{equation}
\mathbf{g}_t = \sigma(\mathbf{W}_g \cdot \mathbf{x}_t + \mathbf{b}_g)
\end{equation}
\begin{equation}
\tilde{\mathbf{h}}_t = \mathbf{g}_t \odot \mathbf{h}_t + (1 - \mathbf{g}_t) \odot \mathbf{h}_{t-1}
\end{equation}
where $\mathbf{g}_t \in \mathbb{R}^{J \times P}$ is a gating function that controls the information flow.

The output features are then computed as
\begin{equation}
\mathbf{y}_t = \mathbf{W}_{\text{out}}\tilde{\mathbf{h}}_t
\end{equation}
where $\mathbf{W}_{\text{out}} \in \mathbb{R}^{c_{\text{out}} \times P}$ is an output projection matrix.

By incorporating hypergraph-aware attention, HyperSSM focuses selectively on the joint relationship patterns that show characteristic changes during ground contact. This allows a rapid detection of the impact onset while keeping the context of the preceding fall sequence that is needed for accurate classification.

\subsubsection{Two-branch processing}

The overall output of the Hypergraph-Mamba processing can be expressed as
\begin{equation}
\mathbf{Z}^t = \text{Reshape}(\mathbf{Y}^t) \mathbf{W}_o \in \mathbb{R}^{J \times G}
\end{equation}
where $\mathbf{Y}^t$ represents the spatio-temporal features at time step $t$, and $\mathbf{Z}^t$ is the final impact-sensitive joint representation.

This integration of dual-representation hypergraphs with selective state-space modeling effectively detects the abrupt changes in joint dynamics that occur at the moment of ground contact during falls. Two-branch processing allows the model to capture simultaneously the explicit anatomical structures (first order) and the emerging coordination patterns (second order) that are critical for reliable impact detection.

\subsection{Multi-scale temporal convolutions}

Impact events during falls show characteristic temporal patterns at different time scales, from rapid ground contact to the transmission of forces through the skeletal structure. To capture these multi-scale patterns, we use a parallel temporal convolution architecture, as illustrated in Figure~\ref{fig:multiscale_temporal}.
Our design processes the hypergraph features through three parallel temporal convolution branches. Each applies an independent 2D convolution to the same input, with a different kernel size along the temporal dimension
\begin{equation}
\mathbf{Z}_k = \sigma(\text{Conv2D}(\mathbf{F}, (k, 1), \text{padding='same'}))
\end{equation}

In this formulation, $k \in \{9, 15, 20\}$ is the temporal kernel size, $\mathbf{F}$ denotes the feature map produced by the hypergraph processing, and $\sigma$ is the ReLU activation function. The $(k, 1)$ kernel operates only along the temporal axis and keeps the spatial structure of the joints intact.

Each temporal scale highlights a particular aspect of the impact dynamics. The fine-scale branch ($k=9$) detects localized patterns around the exact moment of ground contact. The medium-scale branch ($k=15$) reveals the transitions and the force propagation during the impact. Finally, the large-scale branch ($k=20$) provides a more global temporal context that is essential to interpret the sequence correctly.
The outputs of the three scales are concatenated along the channel dimension, creating an enriched feature representation that preserves the temporal specialization of each scale while allowing the model to learn optimal combinations of multi-scale patterns.
\begin{center}
\includegraphics[width=0.6\textwidth]{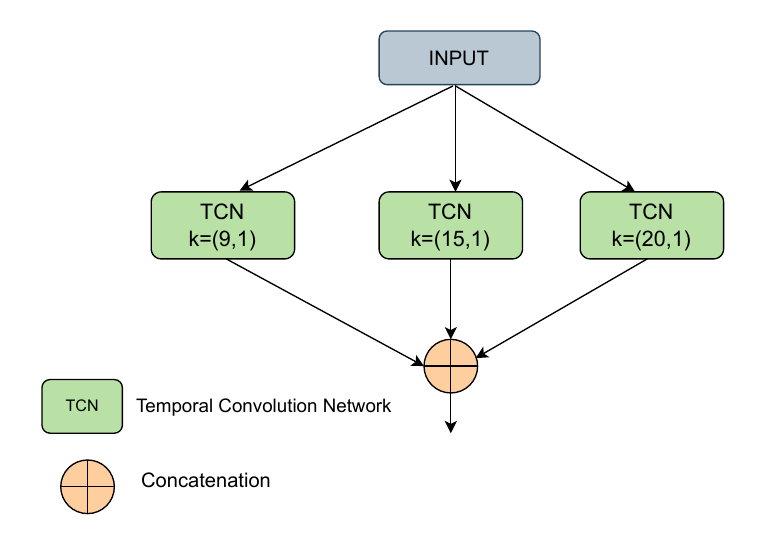}
\captionof{figure}{Multi-scale temporal convolution network with parallel processing. Independent temporal convolutions with different kernel sizes process the same input simultaneously to capture multi-scale temporal patterns for impact detection.}
\label{fig:multiscale_temporal}
\end{center}

\subsection{Architectural validations}

This section presents the experimental validations of the main components of the Hypergraph-Mamba architecture. Each innovation is evaluated in isolation to highlight its specific contribution to the overall performance.

\subsubsection{Effect of the hypergraph representations}

We first evaluated separately the two representation levels proposed in our model through distinct HGCN architectures, namely the first order, which models direct relationships between joints, and the second order, which captures interactions between coordinated groups of joints. These two isolated representations correspond to HGCN models trained independently.
Combining the two representations in the complete \textit{Hypergraph-Mamba} model allows a richer and more complete modeling of body dynamics during falls.
The results in Table~\ref{tab:hypergraph_validation} show that the combined model clearly outperforms the single-representation HGCN models, which confirms the value of dual modeling for improving accuracy while keeping a reasonable inference latency.

\begin{center}
\captionof{table}{Evaluation of HGCN models on single hypergraph representations and of the complete Hypergraph-Mamba model. Bold values highlighted in blue indicate the best performance.}
\label{tab:hypergraph_validation}
\begin{tabular}{lccc}
\hline
\textbf{Model} & \textbf{Accuracy} & \textbf{Precision} & \textbf{Inference time} \\
 & \textbf{(\%)} & \textbf{(\%)} & \textbf{(s)} \\
\hline
HGCN (first order $\mathbf{H}$ only) & 94.87 & 93.72 & \bestperf{$1.536 \times 10^{-1}$} \\
HGCN (second order $\mathbf{H}_2$ only) & 95.13 & 94.34 & $1.648 \times 10^{-1}$ \\
Hypergraph-Mamba (combined representation) & \bestperf{96.88} & \bestperf{96.08} & $1.823 \times 10^{-1}$ \\
\hline
\end{tabular}
\end{center}

\subsubsection{Contribution of multi-scale temporal convolutions}

We then compared several temporal processing strategies to highlight the effectiveness of our parallel multi-scale approach, which captures simultaneously the rapid variations and the slower trends characteristic of impacts.
As reported in Table~\ref{tab:multiscale_validation}, this parallel multi-scale configuration clearly outperforms the simpler variants in both accuracy and speed, which confirms its suitability for real-time applications.

\begin{center}
\captionof{table}{Comparison of temporal convolution strategies. Bold values highlighted in blue indicate the best performance.}
\label{tab:multiscale_validation}
\begin{tabular}{llccccc}
\hline
\textbf{Architecture} & \textbf{Temporal} & \textbf{Accuracy} & \textbf{Precision} & \textbf{Specificity} & \textbf{F1-score} & \textbf{Inference} \\
 & \textbf{strategy} & \textbf{(\%)} & \textbf{(\%)} & \textbf{(\%)} & \textbf{(\%)} & \textbf{(ms)} \\
\hline
Parallel (proposed) & \begin{tabular}[t]{@{}l@{}}Independent \\ multi-scale\end{tabular} & \bestperf{97.38} & \bestperf{96.38} & \bestperf{99.73} & \bestperf{97.51} & \bestperf{24.8} \\
Single scale & Fixed kernel $k=15$ & 90.12 & 92.31 & 91.33 & 90.67 & 28.5 \\
Sequential & $k=9 \rightarrow 15 \rightarrow 20$ & 90.00 & 93.98 & 93.50 & 90.36 & 47.8 \\
\hline
\end{tabular}
\end{center}

\subsubsection{Computational cost of the complete model}

Although the previous validations attest to the effectiveness of the complete Hypergraph-Mamba model, a detailed analysis of its computational cost reveals some constraints for deployment on resource-constrained devices. Table~\ref{tab:computational_analysis} presents the key computational metrics of our model.
These characteristics are well suited to laboratory environments or dedicated servers, but they are an obstacle for the embedded platforms typical of personal monitoring systems.
\begin{center}
\captionof{table}{Computational characteristics of the complete Hypergraph-Mamba model.}
\label{tab:computational_analysis}
\begin{tabular}{lc}
\toprule
\textbf{Computational metric} & \textbf{Hypergraph-Mamba} \\
\midrule
Parameters (M) & 70.12 \\
FLOPs & $2.266 \times 10^{7}$ \\
Inference time (s) & $1.823 \times 10^{-1}$ \\
\bottomrule
\end{tabular}
\end{center}

\section{DistillH-Mamba, a lightweight distilled version}

Although our Hypergraph-Mamba model effectively captures the complex dynamics of fall impacts, its computational complexity and memory requirements can limit its deployment on resource-constrained devices. To address this challenge, we use relational knowledge distillation (RKD) to create a lightweight architecture that preserves the essential spatio-temporal relationships while significantly reducing the computational demands. Figure~\ref{fig:distillh_pipeline} gives an overview of this framework.
\begin{center}
\includegraphics[width=0.94\textwidth]{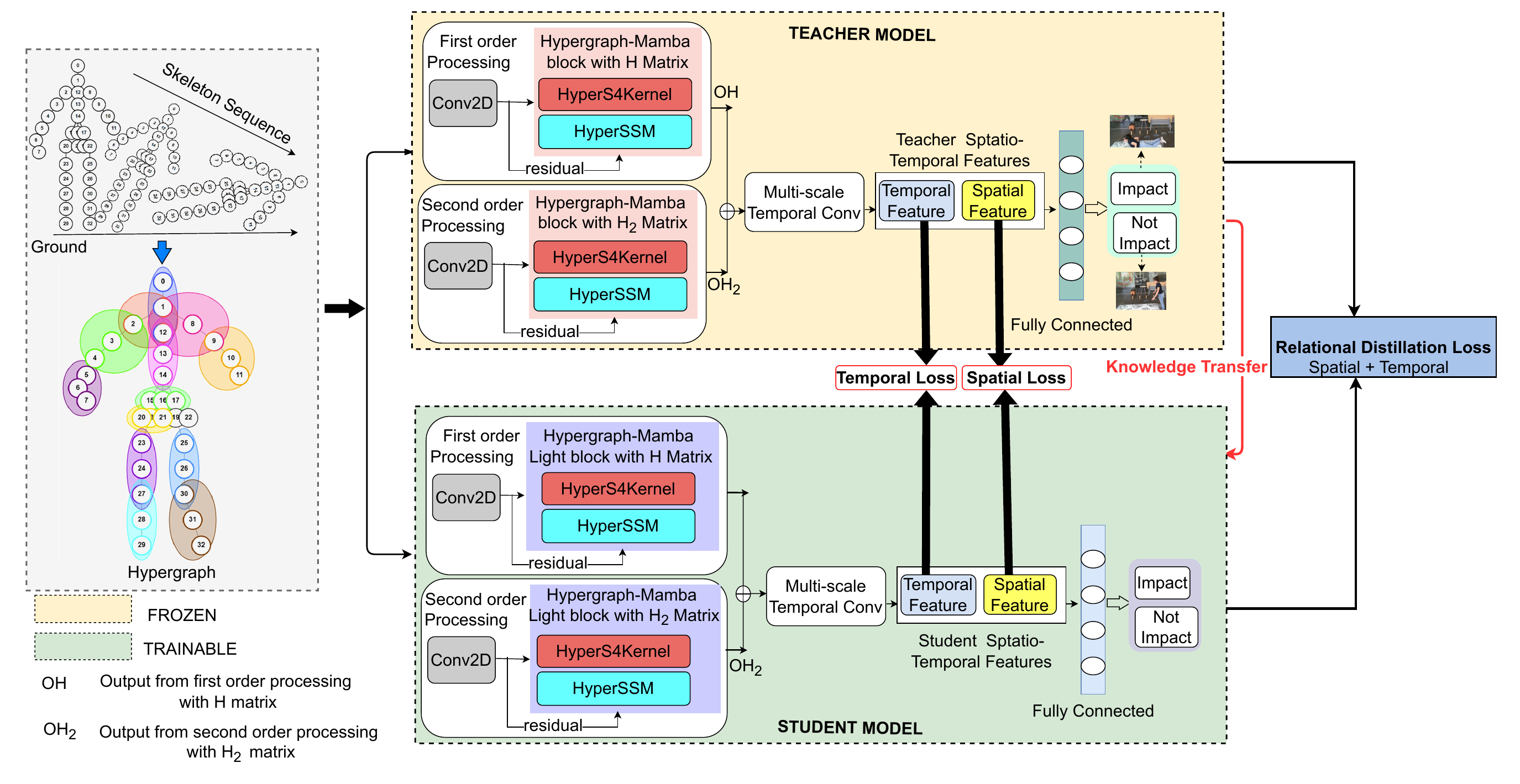}
\captionof{figure}{Overview of the DistillH-Mamba framework, in which relational knowledge is distilled from the Hypergraph-Mamba teacher model to the lightweight student model.}
\label{fig:distillh_pipeline}
\end{center}

\subsection{Motivation for compression}

Real-time fall monitoring systems require deployment on embedded devices or \textit{edge computing} platforms, which are subject to strict resource constraints. The \textit{Hypergraph-Mamba} model, with its $70.1$ million parameters and $2.266 \times 10^7$ FLOPs, is effective for impact detection but can exceed the capabilities of many target devices.
The motivation for developing DistillH-Mamba stems from three critical requirements. The first is to keep a high impact detection accuracy while drastically reducing the computational footprint. The second is to preserve the complex spatio-temporal relationships learned by the teacher model, which are essential to distinguish true impacts from false positives. The third is to develop an architecture adapted to the constraints of embedded devices, paving the way for future continuous fall monitoring applications.

\subsection{Teacher and student models}

Our RKD architecture consists of a teacher-student system. The teacher is the complete Hypergraph-Mamba model, which captures the complex higher-order relationships between joints and the temporal dynamics but is computationally intensive. The student model uses a simplified architecture with reduced dimensionality and optimized components, as detailed in Table~\ref{tab:teacher_student_params}.

\subsubsection{Teacher model}

The teacher model corresponds to the complete \textit{Hypergraph-Mamba} architecture and fully exploits its capacity to capture the complex interactions between joints. This configuration uses all the components developed previously, namely feature extraction with 64 initial convolutional filters, \textit{Hypergraph-Mamba} blocks with state dimensions of 128 for the first order and 64 for the second order, and multi-scale temporal processing with 16 filters per branch.

The teacher model requires 70.1 million parameters to reach its optimal performance of 96.88\% accuracy. This complete configuration captures all the nuances of the spatio-temporal dynamics of impact events, but it generates substantial computational requirements that limit its deployment on constrained devices.

\subsubsection{Student model}

The student model keeps the two-branch hypergraph structure integrating both the first-order ($\mathbf{H}$) and second-order ($\mathbf{H}_2$) relationships while significantly reducing the network capacity. The reductions include decreasing the initial convolutional filters from 64 to 48, halving the state dimensions of the Hypergraph-Mamba blocks (from 128 to 64 for the first order and from 64 to 32 for the second order), and compressing the temporal processing from 16 to 12 filters per branch.

Despite these substantial reductions, the student model keeps a dual-branch hypergraph architecture and therefore the ability to model both the direct joint relationships (through the first-order incidence matrix $\mathbf{H}$) and the complex second-order interactions ($\mathbf{H}_2$). This architectural preservation ensures that the fundamental impact detection mechanisms remain intact despite compression, which allows the student model to benefit fully from the relational knowledge transfer.

\begin{table}[ht]
\centering
\caption{Parameters of the DistillH-Mamba teacher and student models.}
\label{tab:teacher_student_params}
\begin{tabular}{lcc}
\toprule
\textbf{Component} & \textbf{Teacher} & \textbf{Student} \\
\midrule
\multicolumn{3}{l}{\textit{Initial feature extraction}} \\
\midrule
Initial Conv filters & 64 & 48 \\
Branch-X Conv filters & 26 & 26 \\
Branch-Y Conv filters & 33 & 33 \\
\midrule
\multicolumn{3}{l}{\textit{Hypergraph-Mamba blocks}} \\
\midrule
First-order Hypergraph-Mamba d\_state & 128 & 64 \\
Second-order Hypergraph-Mamba d\_state & 64 & 32 \\
Dropout rate & 0.25 & 0.25 \\
\midrule
\multicolumn{3}{l}{\textit{Temporal processing}} \\
\midrule
Conv\_z1 filters & 16 & 12 \\
Conv\_z2 filters & 16 & 12 \\
Conv\_z3 filters & 16 & 12 \\
Temporal kernel sizes & 9, 15, 20 & 9, 15, 20 \\
\midrule
\multicolumn{3}{l}{\textit{Computational metrics}} \\
\midrule
Parameters (M) & 7.012 $\times$ 10$^{1}$ & 2.334 $\times$ 10$^{1}$ \\
FLOPs & 2.266 $\times$ 10$^{7}$ & 3.891 $\times$ 10$^{6}$ \\
Inference time (s) & 1.823 $\times$ 10$^{-1}$ & 4.78 $\times$ 10$^{-2}$ \\
Inference speed (samples/s) & 2.332 $\times$ 10$^{3}$ & 4.592 $\times$ 10$^{3}$ \\
\bottomrule
\end{tabular}
\end{table}

\subsection{Relational knowledge distillation}

While conventional knowledge distillation approaches mainly transfer class probabilities or feature representations, they often fail to preserve the structured relationships that are crucial for skeletal data analysis. For impact detection, the spatio-temporal relationships between joints are fundamental determinants of classification accuracy.

\subsubsection{Preservation of spatial relationships}

We preserve the spatial relationships between joints with a hypergraph relation consistency loss
\begin{equation}
\mathcal{L}_{\text{spatial}} = \| \mathbf{F}^T_{\text{hgcn-x}} - \mathbf{F}^S_{\text{hgcn-x}} \|_F + \| \mathbf{F}^T_{\text{hgcn-y}} - \mathbf{F}^S_{\text{hgcn-y}} \|_F
\end{equation}
where $\mathbf{F}^T$ and $\mathbf{F}^S$ are the hypergraph features of the teacher and student models respectively, with $\mathbf{F}_{\text{hgcn-x}}$ the features of the first-order hypergraph path (processing the original incidence matrix $\mathbf{H}$) and $\mathbf{F}_{\text{hgcn-y}}$ the features of the second-order hypergraph path (processing the derived incidence matrix $\mathbf{H}_2 = \mathbf{H}\mathbf{H}^T$). The Frobenius norm ($\|\cdot\|_F$) effectively captures the global structural similarity between the feature representations.

\subsubsection{Preservation of temporal dynamics}

We maintain the temporal dynamics through a temporal relation distillation loss
\begin{equation}
\mathcal{L}_{\text{temporal}} = \| \Delta \mathbf{F}^T_{\text{hgcn-x}} - \Delta \mathbf{F}^S_{\text{hgcn-x}} \|_F + \| \Delta \mathbf{F}^T_{\text{hgcn-y}} - \Delta \mathbf{F}^S_{\text{hgcn-y}} \|_F
\end{equation}
where $\Delta \mathbf{F} = \mathbf{F}_{t} - \mathbf{F}_{t-1}$ is the temporal difference between consecutive images. This temporal loss is crucial to detect the sudden changes that characterize impact moments, as it ensures that the student model preserves the sensitivity of the teacher to rapid changes in joint dynamics during ground contact.

\subsubsection{Total loss function}

The overall distillation loss combines these relational losses with the standard binary cross-entropy classification loss
\begin{equation}
\mathcal{L}_{\text{total}} = (1-\alpha)\mathcal{L}_{\text{BCE}} + \alpha(\lambda_{\text{spatial}} \mathcal{L}_{\text{spatial}} + \lambda_{\text{temporal}} \mathcal{L}_{\text{temporal}})
\end{equation}
where $\alpha$ controls the overall importance of distillation relative to direct supervision, while $\lambda_{\text{spatial}}$ and $\lambda_{\text{temporal}}$ balance the contributions of the spatial and temporal relational components.

\subsubsection{Detailed training process}

As described above, the teacher is the complete Hypergraph-Mamba model and the student uses the reduced configuration of Table~\ref{tab:teacher_student_params}. Despite these capacity reductions, the student keeps the dual hypergraph structure and therefore the ability to model both the direct joint relationships through the first-order incidence matrix $\mathbf{H}$ and the complex interactions through the second-order representation $\mathbf{H}_2$.
Algorithm~\ref{alg:distillh_mamba} presents the complete training procedure of our DistillH-Mamba architecture, covering both the training of the teacher model and the relational knowledge distillation process for the student model.

\begin{algorithm}[H]
\caption{DistillH-Mamba training process}
\label{alg:distillh_mamba}
\begin{algorithmic}[1]
\REQUIRE Skeletal sequences $S$, ground truth labels $Y$, hyperparameters $\alpha$, $\lambda_{spatial}$, $\lambda_{temporal}$
\ENSURE Trained student model $\theta_S$

\STATE \textbf{Phase 1: Teacher training}
\STATE Initialize the teacher model $\theta_T$ with full capacity (Table~\ref{tab:teacher_student_params})
\STATE Build the dual hypergraphs $\mathbf{H}$ and $\mathbf{H}_2$
\FOR{epoch \textbf{in} training\_epochs}
    \STATE Extract spatio-temporal features with the Hypergraph-Mamba blocks
    \STATE Apply the multi-scale temporal convolutions
    \STATE Compute the classification loss $\mathcal{L}_{BCE}$
    \STATE Update $\theta_T$ by gradient descent
\ENDFOR

\STATE \textbf{Phase 2: Student training with RKD}
\STATE Initialize the student model $\theta_S$ with reduced capacity (Table~\ref{tab:teacher_student_params})
\FOR{epoch \textbf{in} distillation\_epochs}
    \STATE Forward pass through the pre-trained teacher and the student
    \STATE Compute the spatial loss $\mathcal{L}_{spatial} = \|\mathbf{F}^T - \mathbf{F}^S\|_F$
    \STATE Compute the temporal loss $\mathcal{L}_{temporal} = \|\Delta \mathbf{F}^T - \Delta \mathbf{F}^S\|_F$
    \STATE Compute the total loss $\mathcal{L}_{total} = (1-\alpha) \mathcal{L}_{BCE} + \alpha(\lambda_{spatial} \mathcal{L}_{spatial} + \lambda_{temporal} \mathcal{L}_{temporal})$
    \STATE Update $\theta_S$ by gradient descent
\ENDFOR
\STATE \textbf{return} $\theta_S$
\end{algorithmic}
\end{algorithm}

This two-phase process ensures that the student model benefits both from direct task learning and from the transfer of structured knowledge from the teacher model. The result is an efficient DistillH-Mamba model that preserves the critical impact detection capabilities while significantly reducing the computational requirements.

\section{Experiments and results}

We evaluate our DistillH-Mamba architecture for impact detection during falls and analyze how each component, namely the hypergraph structure, the Mamba architecture and knowledge distillation, contributes to the overall performance. Our experiments assess both detection accuracy and computational efficiency, and they show that relational knowledge distillation preserves the critical capabilities while significantly reducing resource requirements.

\subsection{Experimental setup}

This section presents the experimental methodology used to evaluate the effectiveness of our DistillH-Mamba architecture. We detail the datasets, the evaluation protocols, the performance metrics, and the training parameters and hardware configuration used to ensure the reproducibility of the results.

\subsubsection{Datasets}

To evaluate our DistillH-Mamba architecture, we use the same datasets as in the previous chapters, namely the improved UP-Fall 3D skeleton dataset that we developed and the UMAFall dataset for cross-dataset validation, both presented in Chapter~\ref{chap:data}.

Our improved UP-Fall dataset, with its enriched 3D skeletal data and precise impact annotations, is the main basis of the evaluation. The UMAFall dataset is used to validate the generalization ability of our approach on independent data.

\subsubsection{Evaluation metrics}

To evaluate the performance of our impact detection system thoroughly, we use seven key metrics, namely accuracy, precision, specificity, F1-score, recall, FLOPs and inference time. In the context of impact detection, TP are correctly identified impact moments, TN are correctly identified non-impact events, FP are falsely detected impacts, and FN are missed impact moments.

Accuracy measures the ability of the impact detection model to identify correctly both impact moments and non-impact events in fall sequences
\begin{equation}
\text{Accuracy} = \frac{\text{TP} + \text{TN}}{\text{TP} + \text{TN} + \text{FP} + \text{FN}}
\end{equation}

Precision evaluates the accuracy of positive predictions by distinguishing impact moments from non-impact events in fall sequences
\begin{equation}
\text{Precision} = \frac{\text{TP}}{\text{TP} + \text{FP}}
\end{equation}

Specificity measures the ability of the model to identify non-impact events correctly
\begin{equation}
\text{Specificity} = \frac{\text{TN}}{\text{TN} + \text{FP}}
\end{equation}

The F1-score combines precision and recall to provide a balanced evaluation of model performance
\begin{equation}
\text{F1-score} = \frac{2 \cdot \text{Precision} \cdot \text{Recall}}{\text{Precision} + \text{Recall}}
\end{equation}

Recall measures the ability of the model to identify the positive class (impact moments) correctly
\begin{equation}
\text{Recall} = \frac{\text{TP}}{\text{TP} + \text{FN}}
\end{equation}

Inference time measures the time needed to process a skeletal data sequence and produce an impact prediction, expressed in seconds (s). This metric is crucial to assess the feasibility of the model for real-time fall monitoring applications.

FLOPs (floating point operations) measure the number of floating-point operations needed to process a skeletal sequence, expressed in scientific notation ($\times 10^n$). They characterize the computational load of the model, which is useful for deployment on embedded devices.

\subsubsection{Training parameters}

We implemented our lightweight DistillH-Mamba architecture in PyTorch, with model training and evaluation performed on a workstation equipped with an NVIDIA GeForce RTX 3080 Ti Laptop GPU (16 GB VRAM), an Intel Core i7-12700H CPU and 32 GB of RAM. The implementation follows our two-step approach. We first train the complete Hypergraph-Mamba teacher model and then use it to guide the training of the lightweight student model through relational knowledge distillation.

For our evaluation protocol, we split the improved UP-Fall 3D skeleton dataset into three distinct subsets, namely a training set (80\%), a validation set (10\%) and a test set (10\%) for the final performance evaluation.

\subsection{Ablation study}

Table~\ref{tab:ablation_study} presents a comprehensive ablation study comparing the evolution of performance from basic approaches to our final DistillH-Mamba model, evaluated on the validation set.
\begin{center}
\captionof{table}{Ablation study showing the performance progression from baseline models to \textbf{DistillH-Mamba}.
Bold values highlighted in blue indicate the best performance for each metric, obtained by the final proposed variant (\textbf{DistillH-Mamba-Student}).}
\label{tab:ablation_study}
\begin{tabular}{lccccc}
\hline
\textbf{Algorithms} & \textbf{Accuracy} & \textbf{Precision} & \textbf{Recall} & \textbf{Specificity} & \textbf{Inference} \\
 & \textbf{(\%)} & \textbf{(\%)} & \textbf{(\%)} & \textbf{(\%)} & \textbf{(s)} \\
\hline
GCN (basic graph) & 92.00 & 91.43 & 95.59 & 84.38 & $2.364 \times 10^{-1}$ \\
HGCN (simple hypergraph) & 91.58 & 92.04 & 92.22 & 90.85 & $2.038 \times 10^{-1}$ \\
Hypergraph-Mamba (teacher) & 96.88 & 96.08 & 98.12 & 95.40 & $1.823 \times 10^{-1}$ \\
\textbf{DistillH-Mamba-Student} & \bestperf{97.38} & \bestperf{96.38} & \bestperf{98.84} & \bestperf{99.73} & \bestperf{$0.478 \times 10^{-1}$} \\
\hline
\end{tabular}
\end{center}
This progression reveals several crucial insights. Moving from classical graphs (GCN) to hypergraphs (HGCN) brings only a modest change, but integrating the Mamba architecture with hypergraphs (Hypergraph-Mamba) yields a significant performance jump, reaching 96.88\% accuracy.
The most remarkable result is that the DistillH-Mamba student model outperforms the teacher model, with 97.38\% accuracy and 99.73\% specificity, while reducing the inference time by 73.8\%. This improvement can be explained by several potential factors, such as the regularizing effect of relational distillation, which could help the compact model focus on the most discriminative features, or an optimized convergence associated with the reduced number of parameters. The ablation analysis presented in Section~\ref{sec:kd_effectiveness} helps separate these hypotheses.

\subsection{Effectiveness of knowledge distillation}
\label{sec:kd_effectiveness}
Our ablation study in Table~\ref{tab:kd_effectiveness} reveals the critical importance of knowledge distillation for reaching our final performance. Trained only with the standard binary cross-entropy loss (LBCE) without a distillation term, our student model reaches only 94.21\% accuracy with 89.45\% specificity, a significant gap of 2.67 points with the teacher model (96.88\% accuracy, 92.14\% specificity). Our relational knowledge distillation framework substantially outperforms the baseline and standard approaches. While standard knowledge distillation reaches 95.67\% accuracy (+1.46 points over the baseline), our relational knowledge distillation reaches 97.38\% accuracy (+3.17 points over the baseline), even exceeding the performance of the teacher.
Several factors can contribute to this improvement.
\begin{center}
\captionof{table}{Ablation study on the effectiveness of knowledge distillation.
Bold values highlighted in blue indicate the best performance and highlight the effectiveness of our relational distillation approach (RKD).}
\label{tab:kd_effectiveness}
\begin{tabular}{lccccc}
\toprule
\textbf{Method} & \textbf{Accuracy} & \textbf{Precision} & \textbf{Recall} & \textbf{F1-score} & \textbf{Specificity} \\
& \textit{(\%)} & \textit{(\%)} & \textit{(\%)} & \textit{(\%)} & \textit{(\%)} \\
\midrule
Teacher (full capacity) & 96.88 & 96.08 & \bestperf{98.12} & 96.40 & 92.14 \\
Student (without distillation) & 94.21 & 93.45 & 95.12 & 94.28 & 89.45 \\
Student + standard KD & 95.67 & 94.82 & 96.34 & 95.57 & 91.23 \\
\textbf{Student + relational KD (ours)} & \bestperf{97.38} & \bestperf{96.38} & 98.84 & \bestperf{97.51} & \bestperf{99.73} \\
\midrule
\multicolumn{6}{l}{\textit{Improvements over the baseline student model}} \\
Standard KD improvement & +1.46 & +1.37 & +1.22 & +1.29 & +1.78 \\
Our RKD improvement & \bestperf{+3.17} & \bestperf{+2.93} & \bestperf{+3.72} & \bestperf{+3.23} & \bestperf{+10.28} \\
\bottomrule
\end{tabular}
\end{center}
The potential regularizing effect of relational distillation, the focus on the critical spatio-temporal relationships, and the architectural simplification can individually or jointly explain the performance gains observed in our ablation study. More significantly, our approach improves specificity from 89.45\% to 99.73\% (+10.28 points), which is critical to minimize false alarms in emergency response systems. This improvement illustrates the effectiveness of the combined supervision integrated in our total loss function, in which direct guidance from the true classes (LBCE) is enriched by the preservation of the critical spatio-temporal relationships (relational distillation). These results show that this dual approach turns an underperforming compact model into a model that exceeds the capabilities of the teacher. The student benefits simultaneously from explicit supervision and from structural knowledge transfer while achieving substantial computational efficiency gains.

\subsection{Comparison with the state of the art}

We evaluate DistillH-Mamba against state-of-the-art methods through two comprehensive comparisons that demonstrate both its domain-specific and its general competitiveness.

\subsubsection{Comparison with skeleton-based methods}

Table~\ref{tab:skeleton_comparison} presents a direct comparison with recent skeleton-based fall detection methods evaluated on the UP-Fall dataset. Our DistillH-Mamba approach reaches 97.38\% accuracy and a 97.51\% F1-score, which shows strong performance among skeleton-based methods.
Although our accuracy is slightly lower than that of the CNNs (98.62\%), our higher F1-score (97.51\% versus 93.00\%) indicates a better precision-recall balance, which is crucial for reliable fall detection systems. We significantly outperform the other skeleton-based approaches, including ST-GCN (83.57\% F1-score) and BERT-based methods (80.95\% F1-score).
Importantly, DistillH-Mamba is the only skeleton-based approach that explicitly detects impact events within falls, allowing the precise identification of the moment when the body comes into contact with the ground. This capability is crucial for emergency response systems, and existing skeleton-based methods do not offer it.

\begin{center}
\captionof{table}{Comparison with state-of-the-art skeleton-based methods on the UP-Fall dataset, highlighting impact detection capabilities within fall events.
The \textcolor{green}{green check mark} (\checkmark) indicates that the algorithm detects the corresponding event (fall or impact), while the \textcolor{red}{red cross} (X) indicates that it does not. Bold values highlighted in blue indicate the best performance.}
\label{tab:skeleton_comparison}
\begin{tabular}{lccccc}
\hline
\textbf{Method} & \textbf{Type} & \textbf{Fall} & \textbf{Impact} & \textbf{Accuracy (\%)} & \textbf{F1-score (\%)} \\
\hline
LSTM \cite{taufeeque2021multi} & Skeleton & \textcolor{green}{\checkmark} & \textcolor{red}{\sffamily X} & -- & 92.5 \\
CNNs \cite{galvao2021multimodal}& Skeleton & \textcolor{green}{\checkmark} & \textcolor{red}{\sffamily X} & \bestperf{98.62} & 93.00 \\
SDFA \cite{zahan2022sdfa} & Skeleton & \textcolor{green}{\checkmark} & \textcolor{red}{\sffamily X} & 88.71 & -- \\
ST-GCN \cite{yan2023skeleton}& Skeleton & \textcolor{green}{\checkmark} & \textcolor{red}{\sffamily X} & 97.27 & 83.57 \\
BERT \cite{ramirez2023bert}& Skeleton & \textcolor{green}{\checkmark} & \textcolor{red}{\sffamily X} & 81.14 & 80.95 \\
\hline
\textbf{DistillH-Mamba (ours)} & \textbf{Skeleton} & \textbf{\textcolor{green}{\checkmark}} & \textbf{\textcolor{green}{\checkmark}} & 97.38 & \bestperf{97.51} \\
\hline
\end{tabular}
\end{center}

\subsubsection{Comparison with general fall detection methods}

To position our work in the broader landscape of fall detection, Table~\ref{tab:general_comparison} compares DistillH-Mamba with recent fall detection methods across different datasets and sensor modalities.

The comparative analysis reveals significant differences between the modalities used. The Transformer-based method (96.67\% accuracy) combines image data and inertial sensors but has a limited F1-score (82.24\%), which suggests an imbalance between precision and recall. FL-FD reaches a high accuracy (99.92\%) by fusing inertial sensors and image data, while Fall-Mamba (99.63\%) relies exclusively on RGB image data. However, the absence of an F1-score for these two approaches suggests potential compensating weaknesses. A high accuracy without a corresponding F1-score can hide a low sensitivity to true positives or an artificially inflated specificity, which are critical problems in an emergency medical context.
Methods using skeletal data show more balanced performance profiles. MSTSK-GFFk shows consistent performance (96.53\% accuracy, 96.95\% F1-score), while CNN+LSTM reaches 98.59\% accuracy with an F1-score of 92.47\%, which reveals a less optimal precision-recall balance.
Our DistillH-Mamba approach shows a particular robustness, with balanced performance (97.38\% accuracy, 97.51\% F1-score) using exclusively 3D skeletal data, while providing unique impact detection capabilities that none of these general fall detection methods offers. This metric consistency reflects the stability of our model in the face of data variations and edge cases. Only MSTSK-GFFk shows a similar profile with both metrics reported, but our approach outperforms it with a higher F1-score (97.51\% versus 96.95\%), which demonstrates a better generalization ability.
This cross-modal comparison underlines several advantages of our pure skeleton approach, namely privacy preservation compared with methods that require full RGB images, robustness to lighting variations compared with image-based approaches, independence from wearable sensors unlike inertial methods, and above all a consistent metric reliability, unlike approaches that report a single performance measure. This effectiveness with pure skeletal data is a significant advantage for practical applications in which other modalities may not be available, reliable or acceptable from a privacy standpoint.
\begin{center}
\captionof{table}{Comparison with recent state-of-the-art fall detection methods on different datasets.
The \textcolor{green}{green check mark} (\checkmark) indicates that the algorithm detects the event (fall or impact), while the \textcolor{red}{red cross} (X) indicates that it does not.
Bold values highlighted in blue indicate the best performance.}
\label{tab:general_comparison}
\small
\setlength{\tabcolsep}{4pt}
\begin{tabular}{lccccc}
\hline
\textbf{Method} & \textbf{Type} & \textbf{Fall} & \textbf{Impact} & \textbf{Accuracy (\%)} & \textbf{F1-score (\%)} \\
\hline
Transformer-based detection \cite{nunez2024transformer}& Image + Sensor & \textcolor{green}{\checkmark} & \textcolor{red}{\sffamily X} & 96.67 & 82.24 \\
MSTSK-GFFk \cite{amsaprabhaa2023multimodal}& Skeleton & \textcolor{green}{\checkmark} & \textcolor{red}{\sffamily X} & 96.53 & 96.95 \\
FL-FD \cite{qi2023fl}& Sensor + Image & \textcolor{green}{\checkmark} & \textcolor{red}{\sffamily X} & \bestperf{99.92} & -- \\
CNN+LSTM \cite{inturi2023novel} & Skeleton & \textcolor{green}{\checkmark} & \textcolor{red}{\sffamily X} & 98.59 & 92.47 \\
Fall-Mamba \cite{zhang2025fall} & Image & \textcolor{green}{\checkmark} & \textcolor{red}{\sffamily X} & 99.63 & -- \\
\hline
\textbf{DistillH-Mamba (ours)} & \textbf{Skeleton} & \textbf{\textcolor{green}{\checkmark}} & \textbf{\textcolor{green}{\checkmark}} & 97.38 & \bestperf{97.51} \\
\hline
\end{tabular}
\end{center}

\subsection{Cross-dataset validation}

To validate the generalizability and robustness of our proposed DistillH-Mamba model, we conducted two comprehensive evaluations using the UMAFall dataset.

\subsubsection{Cross-dataset transfer evaluation}

To assess generalizability, we performed cross-dataset tests by training our model on the improved UP-Fall 3D skeleton dataset and applying it directly to the UMAFall test set without fine-tuning, a rigorous test of knowledge transfer across variable environments.

Despite the inherent differences between the datasets (camera angles, lighting, subject behavior), our model reaches 94.00\% accuracy and a 94.44\% F1-score with a high specificity (93.22\%), which is crucial to minimize false alarms in real-world monitoring.
As shown in Table~\ref{tab:umafall_comparison}, our method outperforms state-of-the-art models trained directly on UMAFall, including FallNeXt (93.97\% accuracy, 94.41\% F1-score) and LSTM approaches (93.5\% accuracy). These results underline the strength of our dual hypergraph architecture and Mamba-based modeling, which demonstrate a superior cross-dataset generalization for precise impact detection across diverse settings.
\begin{center}
\captionof{table}{Comparison with state-of-the-art methods on the UMAFall dataset.
The \textcolor{green}{green check mark} (\checkmark) indicates that the method detects the fall or the impact, while the \textcolor{red}{red cross} (X) indicates that it does not.
Bold values highlighted in orange are the results obtained by \textbf{cross-dataset transfer}, and bold values highlighted in blue are the results obtained by \textbf{training from scratch}.}
\label{tab:umafall_comparison}
\small
\begin{tabular}{lcccc}
\hline
\textbf{Method} & \textbf{Fall} & \textbf{Impact} & \textbf{Accuracy (\%)} & \textbf{F1-score (\%)} \\
\hline
LSTM \cite{mankodiya2022xai} & \textcolor{green}{\checkmark} & \textcolor{red}{\sffamily X} & 93.5 & -- \\
FallNext \cite{mekruksavanich2022fallnext} & \textcolor{green}{\checkmark} & \textcolor{red}{\sffamily X} & 93.97 & 94.41 \\
\textbf{DistillH-Mamba-Student (Trans.)} & \textbf{\textcolor{green}{\checkmark}} & \textbf{\textcolor{green}{\checkmark}} & \cellcolor{orange!30}\textbf{94.00} & \cellcolor{orange!30}\textbf{94.44} \\
\textbf{DistillH-Mamba-Student (Scratch)} & \textbf{\textcolor{green}{\checkmark}} & \textbf{\textcolor{green}{\checkmark}} & \cellcolor{blue!15}\bestperf{97.62} & \cellcolor{blue!15}\bestperf{97.32} \\
\hline
\multicolumn{5}{l}{\footnotesize Trans. = cross-dataset transfer, Scratch = training \textit{from scratch} on UMAFall}
\end{tabular}
\end{center}

\subsubsection{Direct training and testing on UMAFall}

When trained \textit{from scratch} directly on the UMAFall dataset, our DistillH-Mamba model reaches an even higher performance of 97.62\% accuracy and a 97.32\% F1-score. This performance significantly exceeds both our cross-dataset transfer results (94.00\% accuracy) and the state-of-the-art methods specifically designed for UMAFall. These results further validate the effectiveness of our approach across datasets and experimental conditions.

\subsubsection{Validation on a proprietary dataset}

To evaluate the generalization of the model beyond standard benchmarks, we built a proprietary validation dataset by recording and annotating real human movements, including simulated fall events. Specifically, the author of this thesis performed controlled fall simulations in an indoor environment, captured with an RGB camera at 30 fps. The recorded sequence includes 300 images structured in 3 temporal batches of 100 images each, with skeletal data represented by 33 joints in 3D space (x, y, z coordinates), consistent with the input format of the model. The pre-trained DistillH-Mamba-Student model was evaluated in zero-shot mode, without fine-tuning.

\begin{figure}[ht]
\centering
\includegraphics[width=0.93\textwidth]{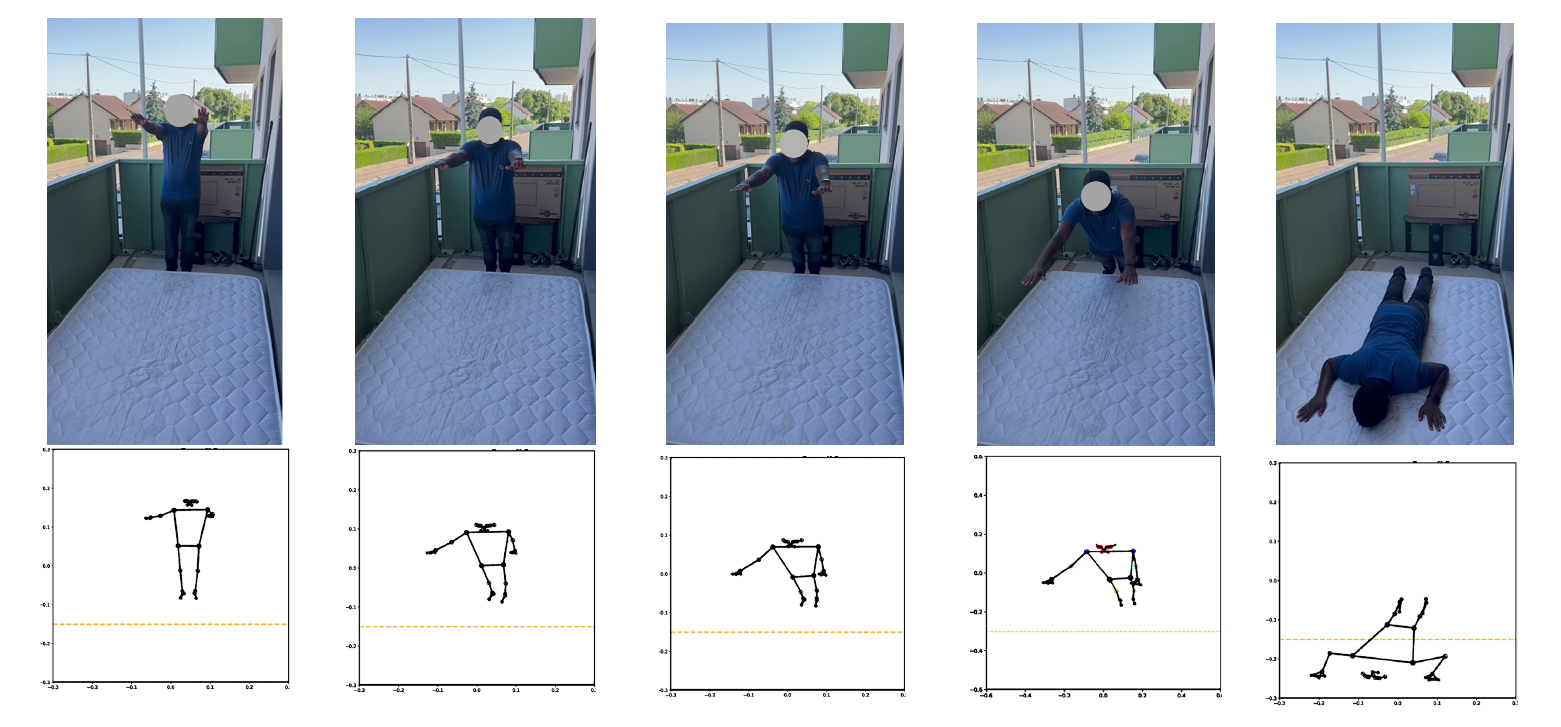}
\caption{Representative images of the proprietary validation dataset showing the progression of a fall with impact. (Top row) Original images capturing the fall sequence from standing to ground contact. (Bottom row) Corresponding extracted skeletal representations used to evaluate impact detection.}
\label{fig:self_created_dataset}
\end{figure}

As illustrated in Figure~\ref{fig:self_created_dataset}, the validation dataset captures realistic fall dynamics from the standing posture to ground contact. Table~\ref{tab:self_created_comparison} compares the performance across the datasets.

\begin{table}[ht]
\centering
\caption{Performance comparison between the reference datasets and the proprietary dataset.}
\label{tab:self_created_comparison}
\begin{tabular}{lccc}
\toprule
\textbf{Metric} & \textbf{UMAFall} & \textbf{UP-Fall} & \textbf{Proprietary} \\
\midrule
Accuracy (\%) & 97.62 & 97.38 & 91.33 \\
Precision (\%) & -- & 96.38 & 89.00 \\
Recall (\%) & 97.32 & 98.84 & 94.89 \\
Specificity (\%) & -- & 99.73 & 88.20 \\
F1-score (\%) & 97.32 & 97.51 & 91.85 \\
\bottomrule
\end{tabular}
\end{table}

The model reached 91.33\% accuracy on this self-recorded dataset, which shows a good generalization ability beyond the reference datasets. It achieves 89.00\% precision and 94.89\% recall, with a 91.85\% F1-score. The specificity of 88.20\% indicates a reasonable ability to identify non-impact events correctly.
Although the performance decrease relative to the reference datasets is expected because of the more challenging and uncontrolled nature of the self-recorded data, these results validate the robustness of the model on independent data and show that it remains competitive under different evaluation conditions.

\subsection{Visual analysis of knowledge transfer}

To validate our knowledge distillation approach, we visualize and compare the attention patterns and feature representations of the teacher and student models. This analysis shows how the spatial relationships and temporal dynamics are effectively preserved despite the significant reduction in model complexity.

\subsubsection{Comparative analysis of spatial attention patterns}

Figure~\ref{fig:spatial_attention} presents a comparative analysis of the spatial attention patterns of the teacher and student models. In first-order processing ($\mathbf{OH}$ features), the teacher model shows variable activation strengths, with joints 0 (nose), 12 (left shoulder) and 31 (right foot index) showing the strongest activations.

\begin{center}
\includegraphics[width=0.9\textwidth]{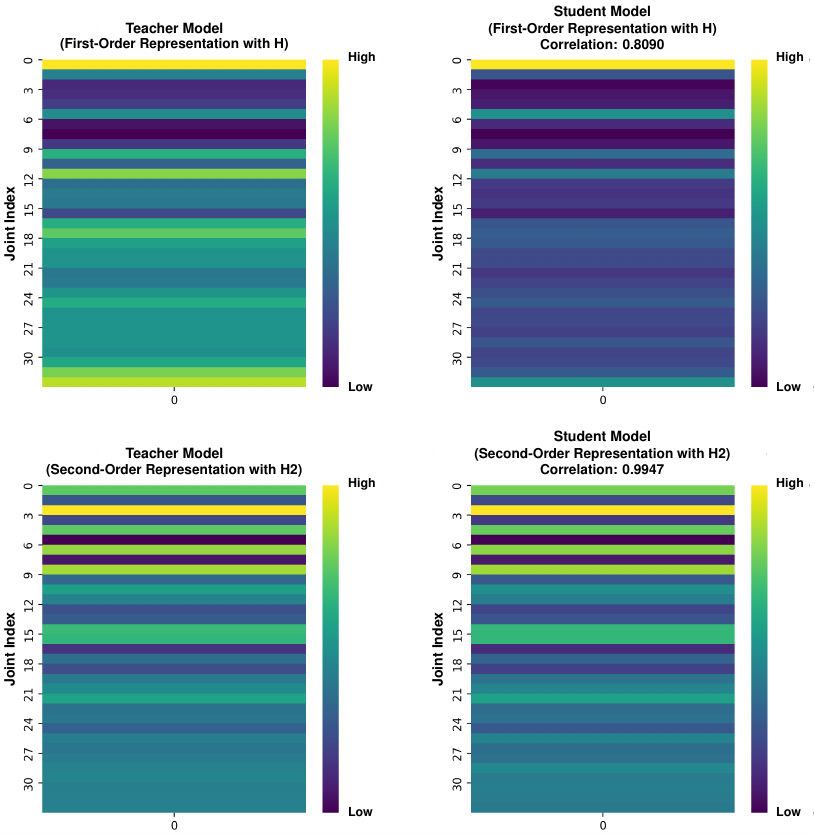}
\captionof{figure}{Visualization of the spatial attention of the $\mathbf{OH}$ and $\mathbf{OH}_2$ features in the teacher and student models.}
\label{fig:spatial_attention}
\end{center}

These joints are the most involved in the impact during falls. The nose is a primary impact point in forward falls, the left shoulder indicates the positioning of the upper body, and the right foot index reveals the dynamics of the lower extremities along the fall trajectory. The student model shows similar patterns, with a correlation coefficient of 0.8090, albeit with a reduced intensity.
The second-order processing visualizations ($\mathbf{OH}_2$ features) highlight critical joint interactions, with particularly strong activations at joints 3 (right outer eye), 6 (left outer eye) and 9 (right mouth corner). These facial joints are essential to detect head positioning during falls, where monitoring the head trajectory is crucial to assess fall severity.
Most remarkably, the student model keeps a high correlation coefficient of 0.9947 with the teacher model in second-order processing. This effective knowledge transfer shows that our approach maintains detection performance while significantly reducing computational demands.

\subsubsection{Comparative analysis of temporal features}

Figure~\ref{fig:temporal_features} visualizes the temporal feature representations of joint 0 (nose) and joint 3 (right outer eye) over 100 time steps and demonstrates an effective knowledge transfer between the teacher and student models. These joints were selected because of their high activation levels in the spatial attention patterns, which allows us to check whether the student model preserves the critical spatio-temporal features during impact events.
The ``First-order representation with H'' ($\mathbf{OH}$ features) shows an exceptional temporal knowledge transfer, with both joints reaching a perfect correlation coefficient ($r = 1.000$) and low root mean square errors (RMSE = 0.050 for joint 0 and RMSE = 0.045 for joint 3). The ``Second-order representation with H2'' ($\mathbf{OH}_2$ features) also shows a perfect correlation for joint 0 ($r = 1.000$, RMSE = 0.050) and joint 3 ($r = 1.000$, RMSE = 0.054).

The visualization clearly shows that, despite a significant model compression, the student model precisely maintains the temporal dynamics of these critical joints throughout the fall sequence. The shaded purple areas represent the range of potential feature values, while the nearly identical feature trajectories of the teacher (blue) and of the student (red) confirm an exceptional preservation of the temporal patterns.
The two representations reveal complementary aspects of the temporal impact dynamics. The first-order representation captures direct joint movements, while the second-order representation reveals more complex oscillatory patterns characteristic of impact events. These results demonstrate that our relational distillation approach effectively preserves the critical spatio-temporal dynamics needed for precise impact detection while significantly reducing the computational requirements.

\begin{center}
\includegraphics[width=0.9\textwidth]{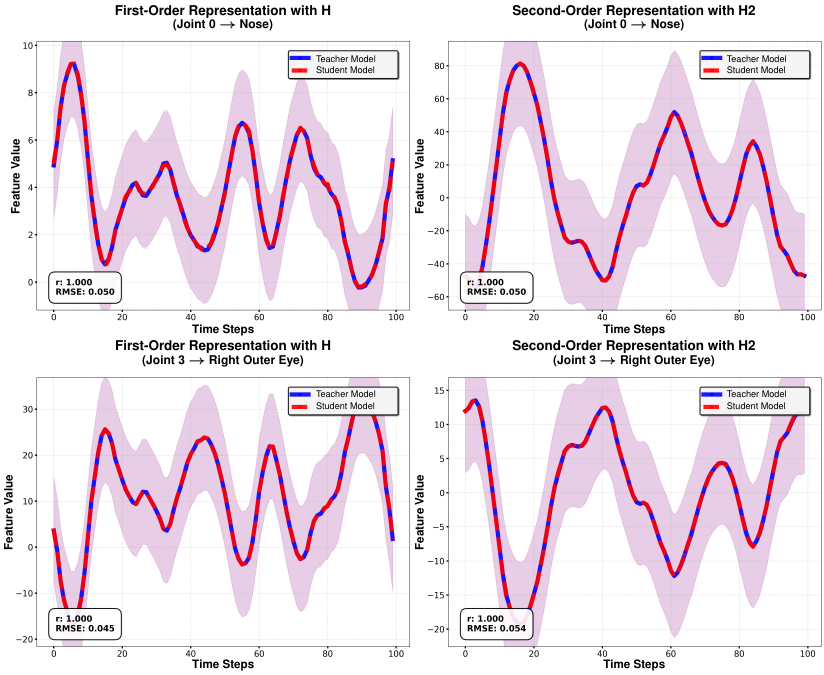}
\captionof{figure}{Visualization of the temporal features of the $\mathbf{OH}$ and $\mathbf{OH}_2$ representations for joints 0 (nose) and 3 (right outer eye) in the teacher (blue) and student (red) models, with correlation coefficients (r) and RMSE values.}
\label{fig:temporal_features}
\end{center}

\subsection{Computational efficiency analysis}

A main contribution of our work is the development of a lightweight impact detection model with significantly reduced computational requirements and a high detection accuracy. Table~\ref{tab:computational_efficiency} compares the computational efficiency metrics of our proposed models and of STGCN, a state-of-the-art reference architecture for skeleton-based fall detection that we reimplemented following the original design for comparison.
The DistillH-Mamba-Student model achieves substantial efficiency improvements on all metrics compared with the teacher model. The number of parameters is reduced by 66.70\%, from 70.12M to 23.34M, with a corresponding reduction of the memory footprint from 280.46 MB to 93.37 MB (66.70\% reduction). This parameter reduction directly contributes to an 82.83\% decrease in floating-point operations (FLOPs). From a practical deployment standpoint, these improvements translate into a 73.80\% reduction in inference time per sequence, which allows the student model to process almost twice as many samples per second (97.02\% improvement in inference speed).
Compared with STGCN, our student model shows even more remarkable efficiency gains. Its memory footprint is 4.6 times smaller (93.37 MB versus 431.43 MB), it has significantly fewer parameters than the 107.86M of STGCN, and its inference speed is approximately 3.6 times higher. The memory requirement of 93.37 MB is well within the capabilities of smartphones (4 to 12 GB of RAM), Raspberry Pi devices (4 to 8 GB of RAM) and dedicated health monitors (1 to 2 GB of RAM). This processing efficiency, combined with the reduced memory footprint, makes our lightweight model suitable for deployment on resource-constrained devices such as wearable sensors or edge computing platforms, a critical requirement for real-time fall monitoring systems in healthcare applications.
\begin{center}
\captionof{table}{Computational efficiency comparison between the \textbf{DistillH-Mamba} and \textbf{STGCN} models on the improved UP-Fall dataset (3D skeleton).
The \bestperf{Improvement (\%)} column highlighted in blue shows the improvements of the student model over the teacher (\textbf{DistillH-Mamba-Student versus Teacher}).}
\label{tab:computational_efficiency}
\begin{tabular}{lcccc}
\toprule
\textbf{Metric} &
\shortstack{\textbf{DistillH-Mamba} \\ \textbf{Teacher}} &
\shortstack{\textbf{DistillH-Mamba} \\ \textbf{Student}} &
\bestperf{\shortstack{\textbf{Improvement}$^{\ddagger}$ \\ \textbf{(\%)}}} &
\textbf{STGCN} \\
\midrule
Parameters (M) & 70.12 & 23.34 & \bestperf{66.70} & 107.86 \\
Memory footprint (MB) & 280.46 & 93.37 & \bestperf{66.70} & 431.43 \\
FLOPs & $2.266 \times 10^7$ & $3.891 \times 10^6$ & \bestperf{82.83} & $9.717 \times 10^7$ \\
Inference time (s) & $1.823 \times 10^{-1}$ & $4.78 \times 10^{-2}$ & \bestperf{73.80}$^{*}$ & $6.208 \times 10^{-1}$ \\
Inference speed (samples/s) & $2.332 \times 10^3$ & $4.592 \times 10^3$ & \bestperf{97.02}$^{\dagger}$ & $1.262 \times 10^3$ \\
\bottomrule
\end{tabular}
\vspace{2mm}
\footnotesize
$^{*}$Time reduction, lower is better \quad
$^{\dagger}$Speed improvement, higher is better \quad
$^{\ddagger}$Improvement between DistillH-Mamba-Teacher and DistillH-Mamba-Student
\end{center}
These results demonstrate that our approach achieves a superior impact detection performance while remaining computationally feasible for practical applications that require timely and accurate detection of fall events.

\section{Conclusion}

This chapter presented our main contribution, the Hypergraph-Mamba architecture, together with its optimized version DistillH-Mamba, both designed to improve precise impact detection during falls. All experimental results confirm the effectiveness of this approach, which relies on an innovative combination of dual hypergraph modeling and selective state-space models.
Hypergraph-Mamba overcomes the limitations of conventional approaches by exploiting first-order and second-order relationships simultaneously, which allows the representation of complex multi-joint coordinations that classical graphs cannot model. Integrating the Mamba state-space model strengthens the sensitivity to the sudden changes associated with impacts while keeping a linear computational complexity. The relational knowledge distillation strategy significantly improves performance, with the DistillH-Mamba student model outperforming the teacher with 97.38\% accuracy and 99.73\% specificity while clearly reducing the computational resources. The robustness of our approach is confirmed by tests on different datasets such as UMAFall, where performance remains high despite varied acquisition conditions. The qualitative analysis of knowledge transfer shows that the critical spatio-temporal patterns are well preserved, which strengthens the value of our approach for impact detection in real contexts.

\section{Limitations and perspectives}

Although our DistillH-Mamba architecture achieved remarkable performance for impact detection during falls, several limitations deserve to be highlighted, and they open promising perspectives for future work.

\subsection{Identified limitations}

Our research has two major limitations that condition the practical applicability and the scope of our contributions.

First, our approach relies on the reliable extraction of 3D skeletal data with MediaPipe BlazePose. Pose estimation errors, partial occlusions or difficult lighting conditions directly affect the construction of the hypergraphs and the accuracy of impact detection. This dependence on computer vision limits robustness in real home environments, although this limitation is shared by all approaches based on skeletal analysis.

Second, our evaluation focused on young and healthy populations simulating falls in the laboratory. Ethical constraints prevented the acquisition of real data from older adults, who nevertheless have significantly different characteristics, with altered movement patterns, varied morphologies and specific neuromuscular pathologies. The lack of validation on these target populations raises questions about the adaptability of our model to real end users.

These limitations condition the transferability of our results to real clinical applications and are priority directions for future research.

\subsection{Improvement perspectives}

These limitations open two avenues of improvement for future work.

To reduce the dependence on pose estimation quality, a promising approach would be to identify automatically a reduced subset of joints that are critical for impact detection. This joint feature selection, relying on importance analysis techniques or on learned attention masks, would reduce the sensitivity to pose estimation errors while preserving performance. Integrating complementary sensing modalities that are robust to degraded conditions, such as millimeter-wave radar or thermal cameras, is also a promising direction to ensure reliable monitoring at night or under occlusion.

To adapt to real older populations, transfer learning or domain adaptation techniques could adjust the models trained on young adults to the specific characteristics of older adults without requiring new datasets of real falls. Multi-site federated learning, which preserves the confidentiality of individual data while allowing collective learning, would offer an ethically acceptable way to refine the models on diverse populations, including older adults with various neuromuscular pathologies.


\chapter*{General conclusion and perspectives}
\addcontentsline{toc}{chapter}{General conclusion and perspectives}
\adjustmtc
\markright{\MakeUppercase{General conclusion and perspectives}}

\section*{Summary of contributions}
This thesis addressed the complex problem of precisely detecting the impact instant during falls, a major scientific and technological challenge in the context of global population ageing. Unlike existing approaches that focus on global fall detection, our work focused specifically on identifying the exact moment when the body comes into contact with the ground, which allows a faster medical intervention and an optimized dispatch of emergency services.

Our research led to four main contributions that directly address the scientific challenges identified in the state of the art.
Our first methodological contribution established a robust baseline by applying classical machine learning techniques combined with a rigorous selection of the most discriminative inertial variables. This approach identified the five most relevant variables among the 37 available ones and reached 99.5\% accuracy with the SVM algorithm on the preprocessed data. This contribution demonstrated the feasibility of impact detection while revealing the limitations of conventional approaches in capturing complex spatio-temporal relationships.
The second contribution substantially improved the UP-Fall dataset through optimized preprocessing techniques for the inertial data and the creation of a new UP-Fall 3D Skeleton dataset. This new resource, publicly available on Zenodo, includes precise temporal annotations of impact instants and fills a critical gap in the resources available to the scientific community. A quantitative validation with confusion matrices showed an improvement in annotation quality from 73.2\% to 100\% accuracy. This contribution is the empirical foundation on which all our subsequent approaches rely.
The third contribution introduced a hybrid STGCN-GRU-BiLSTM architecture relying only on image data. It combines spatio-temporal graph convolutional networks with bidirectional recurrent networks to improve the modeling of spatio-temporal relationships in 3D skeletal data extracted from video sequences. This approach outperformed standard methods with 97.50\% accuracy and demonstrated the effectiveness of bidirectional modeling for capturing the complex spatial and temporal dependencies characteristic of fall events. This contribution nevertheless revealed the limitations of standard graphs restricted to pairwise relationships between joints.
Our major contribution (Chapter~\ref{chap:hmamba}) is the development of the Hypergraph-Mamba architecture, which for the first time integrates hypergraphs with selective state-space models for impact detection. This new approach captures higher-order relationships between multiple joints simultaneously, overcoming the limitations of standard graphs restricted to pairwise relationships, while processing temporal sequences efficiently with linear complexity. To optimize practical deployment, we developed DistillH-Mamba, a lightweight version based on relational knowledge distillation that preserves the critical spatio-temporal relationships while reducing the inference time by 73.8\%. This optimized version reaches 97.38\% accuracy, even outperforming the teacher model, while allowing deployment on embedded devices without compromising performance.

Together, these contributions establish a new paradigm for impact detection during falls, offering both a higher accuracy and a computational efficiency compatible with real-time applications. They pave the way for more effective and accessible monitoring systems to protect vulnerable people.

\section*{Scientific and technical contributions}

Our work makes several significant scientific and technical contributions to fall detection and human motion analysis.

The main scientific contribution is the introduction of the precise impact detection paradigm, as distinct from global fall detection. This approach enables a fine temporal characterization of fall events, opening new perspectives for the biomechanical understanding of falls, the improvement of medical interventions and the effective dispatch of emergency services.
Methodologically, integrating hypergraphs with state-space models is a major conceptual advance. This combination jointly models the complex higher-order relationships between joints and the temporal dynamics of movement sequences, overcoming the fundamental limitations of existing approaches based on pairwise relationships.
Relational knowledge distillation is also a significant technical contribution. Our approach specifically preserves the spatial and temporal relationships that are critical for impact detection, unlike conventional distillation techniques that focus only on individual responses or features.
From a computational standpoint, the use of state-space models (Mamba) addresses the trade-off between accuracy and efficiency. The linear temporal complexity of these models, combined with their selective modeling ability, is a significant advance for processing long temporal sequences in real time.
Our methodological contributions to data preprocessing and annotation also set new quality standards for fall detection datasets, with reproducible and quantitatively validated techniques.

\section*{Limitations and challenges}

Despite the significant advances made, several limitations and challenges remain and deserve to be highlighted to guide future research.
A fundamental limitation concerns the generalization of our approaches to more diverse populations. Our validations mainly relied on datasets involving young healthy adults simulating falls. Extending them to real older adults, with their physiological and pathological specificities, is a major challenge that requires methodological adaptations and in-depth clinical validation.
Ethical and regulatory constraints significantly limit the collection of real fall data from vulnerable populations. This structural limitation affects the availability of representative training data and forces the use of simulated data whose fidelity to real conditions remains questionable.
The complexity of real environments is also an important challenge. Our validations took place under controlled laboratory conditions, whereas practical deployments will face the variability of home environments, various interferences and variable lighting conditions.
Technically, although our approaches achieve remarkable performance, the interpretability of deep learning models remains limited. This opacity can hinder clinical adoption, where understanding the decision mechanisms is crucial for the trust of practitioners.
Finally, the industrial scale-up and standardization of the developed solutions are considerable organizational and economic challenges that require multidisciplinary collaborations and substantial investment.

\section*{Applications and societal impact}

The contributions of this thesis aim at a significant societal impact, particularly in the context of global population ageing and of the associated challenges of caring for vulnerable people.
The immediate application of our work concerns the improvement of home medical monitoring systems. Precise detection of the impact instant allows a substantial reduction of the intervention time of emergency services, a critical factor to minimize post-fall complications and improve the chances of recovery. This ability to intervene quickly and in a targeted way can make the difference between a full recovery and permanent after-effects.
Optimizing the dispatch of emergency services is another major societal impact. Precise impact detection not only reduces false alarms but also provides intervention teams with contextual information on the potential severity of the event, which allows a more efficient allocation of medical resources and a better preparation of the teams.
Economically, our solutions contribute to reducing the public health costs associated with falls. Preventing complications, shortening hospital stays and reducing unnecessary interventions generate substantial savings for health systems.
The technological accessibility of our approaches, notably thanks to the distillation techniques developed, democratizes access to advanced monitoring technologies. Deployment on low-cost embedded devices makes these solutions accessible to economically disadvantaged populations, thereby contributing to reducing health inequalities.

Our contributions to open research, notably the publication of the UP-Fall 3D Skeleton dataset, accelerate the progress of the international scientific community. This collaborative approach favors distributed innovation and the cross-validation of the developed approaches.

Finally, the impact on the quality of life of vulnerable people and of their families is considerable. The reassurance provided by reliable monitoring systems allows vulnerable people to keep their autonomy longer, which delays the need for institutionalization and preserves their dignity and psychological well-being.

Together, these contributions position our work as an essential link in the connected health ecosystem and contribute to building a more inclusive society that is better adapted to the challenges of demographic ageing. The scientific and technical foundations established in this thesis provide a solid basis for developing new solutions that address current and future societal challenges.

\section*{Research perspectives}

This thesis established new approaches for precise impact detection during falls, from dataset improvement to the development of the Hypergraph-Mamba architecture and of its optimized version DistillH-Mamba, which is compatible with embedded deployment.
Despite these advances, several promising research directions emerge from our work. We identify three lines of investigation that are natural extensions of our contributions while addressing new scientific and application challenges for the evolution of connected health technologies.

\subsection*{Research topic 1. Federated learning for personalizing impact detection models while preserving privacy}

\textbf{Scientific context.} Our work demonstrated the effectiveness of Hypergraph-Mamba architectures on young and healthy populations simulating falls in a controlled laboratory environment. However, large-scale clinical deployment faces three major obstacles. The first is the inter-population variability related to age, pathologies (Parkinson's disease, hemiplegia, balance disorders) and diverse morphologies. The second is the ethical and regulatory constraints (GDPR) that strictly forbid the centralization and sharing of sensitive medical data between healthcare institutions. The third is the lack of architectures able to learn continuously from local specificities while benefiting from the collective multi-site experience.

\textbf{Scientific question.} How can we develop distributed federated learning architectures able to adapt Hypergraph-Mamba models to the clinical specificities of heterogeneous vulnerable populations, while preserving the confidentiality of individual data and minimizing inter-site communication?

\textbf{Research directions.}
\begin{itemize}
    \item Adapting the selectivity mechanisms of state-space models (Mamba) to federated learning, with selective parameter aggregation and minimal communication between distributed nodes
    \item Developing federated aggregation protocols that preserve patient-specific anatomical hypergraph structures without revealing individual body configurations
    \item Designing differential privacy mechanisms adapted to skeletal time sequences, minimizing re-identification risks while maintaining the clinical utility of the models
    \item Prospective multi-center clinical validation (nursing homes, hospital geriatric departments) with real vulnerable populations presenting various neuromotor pathologies
\end{itemize}

\textbf{Expected impact.} Enabling an ethical, GDPR-compliant, large-scale clinical deployment that preserves the privacy of the monitored people and benefits from collective multi-site learning to improve detection performance continuously.

\subsection*{Research topic 2. Automated assessment of impact severity to prioritize emergency interventions}

\textbf{Scientific context.} Precise detection of the impact instant is a major advance to reduce intervention delays, but it provides no information on the severity of the event. Emergency services and SAMU dispatchers (the French emergency medical service) lack objective indicators to assess quickly the probable severity of injuries. This leads either to a costly over-mobilization of heavy resources for minor impacts or to dangerous underestimations that delay critical interventions. An automated severity estimate would allow optimal triage and a rational allocation of emergency resources.

\textbf{Scientific question.} How can the severity of a fall impact be estimated automatically from 3D skeletal motion data alone, without additional sensors or body instrumentation?

\textbf{Research directions.}
\begin{itemize}
    \item Developing models that combine biomechanical approaches and deep learning to estimate impact forces from 3D skeleton trajectories
    \item Analyzing severity indicators such as the velocity at impact, the fall angle, the body area hit and the energy of the movement
    \item Automatic multi-level severity classification (minor, moderate, severe or critical impact) based on validated clinical criteria
    \item Personalization according to patient characteristics (age, estimated morphology, observed mobility) to adjust risk thresholds
    \item Validation against real hospital data correlating fall characteristics with confirmed medical diagnoses
\end{itemize}

\textbf{Expected impact.} A decision support system that provides SAMU dispatchers with an objective and instant severity estimate, allowing efficient triage and an optimal allocation of emergency resources according to the actual severity of the event.

\subsection*{Research topic 3. Adaptive multimodal fusion for robust impact detection in degraded home environments}

\textbf{Scientific context.} Detection systems based only on RGB vision perform well under controlled laboratory conditions but show critical failure rates in real home environments, with weak or absent lighting (nighttime accounting for 40\% of falls), frequent occlusions by furniture, unfavorable viewing angles and reflections on glass surfaces. These failures generate either dangerous false negatives (undetected falls at night) or numerous false positives (normal movements misinterpreted) that compromise acceptability. Integrating complementary sensing modalities that are robust to degraded conditions could resolve these critical limitations.

\textbf{Scientific question.} How can multimodal fusion architectures with dynamic confidence be designed to maintain a reliable detection of fall impacts despite the partial or complete degradation of some sensing modalities, while avoiding false alarms?

\textbf{Research directions.}
\begin{itemize}
    \item Building unified multimodal hypergraph representations that fuse heterogeneous visual data (RGB-D, thermal cameras insensitive to lighting), millimeter-wave radar signals (micro-Doppler signatures through obstacles) and acoustic signatures (spectro-temporal analysis of fall sounds)
    \item Developing cross-modal attention mechanisms for an adaptive real-time weighting according to the instantaneous quality and estimated reliability of each sensor stream
    \item Explicit handling of multimodal uncertainty, with automatic detection of sensor failures and selective predictive abstention strategies when confidence is insufficient
    \item Learning that is robust to corruptions through adversarial augmentations that systematically simulate real degraded conditions (lighting variations, progressive occlusions, acoustic noise)
    \item Validation in instrumented apartment-laboratories (living labs) with controlled experimental protocols simulating nighttime conditions, programmed occlusions and environmental interference
\end{itemize}

\textbf{Expected impact.} Monitoring systems that work 24 hours a day in varied real home conditions, drastically reducing the nighttime false negatives that are currently critical and the daytime false alarms that compromise user acceptability.

\vspace{0.5cm}

These three research directions form a coherent and complementary whole that addresses the main scientific and application challenges identified. The first deals with ethical multi-site deployment and adaptation to heterogeneous populations, the second enriches the clinical information to optimize the response of emergency services, and the third resolves the technical failures that limit operation in real conditions. Each is a realistic research program of three to four years with identifiable scientific milestones, clearly defined obstacles and a measurable societal impact for improving the care of falls in vulnerable people.

\cleardoublepage\phantomsection
\addcontentsline{toc}{chapter}{Bibliography}
\thispagestyle{empty}
\clearpage

\bibliographystyle{IEEEtran}

\bibliography{biblio}

\thispagestyle{empty}

\cleardoublepage\phantomsection
\thispagestyle{empty}
\newpage $\ $
\newpage
\thispagestyle{empty}
\setlength{\baselineskip}{11pt}
\setpapersize{A4}
\clearpage
\thispagestyle{empty}

\vspace*{-4cm}

\noindent
\centering
\fcolorbox{black}{white}{%
\begin{minipage}{16.5cm}
\centering
\begin{tabular}{m{3cm}|m{10cm}|m{3.5cm}}
\centering\includegraphics[width=2.5cm]{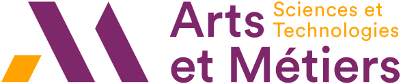} &
\centering
\textbf{\Large Tresor KOFFI}\\[0.3cm]
\textbf{\large ACTIVITY RECOGNITION USING MULTIMODAL DATA AND ARTIFICIAL INTELLIGENCE: APPLICATION TO THE DETECTION OF THE IMPACT MOMENT IN HUMAN FALLS} &
\hspace{-1.2cm}\centering\includegraphics[width=2.5cm]{images/CESI_LINEACT.jpg}
\end{tabular}
\end{minipage}%
}

\vspace{0.5cm}

\noindent
\centering
\fcolorbox{redTemplate}{white}{%
\begin{minipage}{16.5cm}
\vspace{0.2cm}
\justifying
\textbf{\large Abstract:} Global demographic aging is accompanied by a significant increase in falls among elderly people, the second leading cause of accidental death in this population. This thesis proposes innovative approaches for precise detection of the impact moment during falls, focusing on identifying the exact instant of ground contact to reduce false alarms and optimize emergency response.
Our first contribution establishes a robust baseline using classical machine learning techniques with careful selection of discriminant inertial variables, achieving 99.5\% accuracy. The second contribution improves the UP-Fall dataset and constructs a new 3D skeletal dataset with precise impact annotations, publicly available via Zenodo. The third contribution presents a hybrid STGCN-GRU-BiLSTM architecture for enhanced spatio-temporal modeling of 3D skeletal data.
Our major contribution, Hypergraph-Mamba, integrates hypergraphs with selective state-space models, capturing higher-order relationships efficiently. Its lightweight variant, DistillH-Mamba, preserves essential spatio-temporal knowledge while reducing inference time by 73.8\%, enabling deployment on embedded devices.
Experimental validations on multiple datasets demonstrate the robustness and generalization of our approaches, providing accurate, efficient, and deployable systems for medical surveillance and fall management in elderly care.

\vspace{0.2cm}
\textbf{\large Keywords:} Fall detection, impact detection, spatio-temporal graphs, hypergraphs, state-space models, Mamba, relational knowledge distillation, 3D skeletal data, machine learning, deep learning, emergency services, elderly people.
\vspace{0.2cm}
\end{minipage}%
}

\vspace{0.2cm}

\noindent
\centering
\fcolorbox{redTemplate}{white}{%
\begin{minipage}{16.5cm}
\vspace{0.2cm}
\justifying
\textbf{\large Résumé :} Le vieillissement démographique mondial s'accompagne d'une augmentation des chutes chez les personnes âgées, deuxième cause de décès accidentels dans cette population. Cette thèse propose des approches innovantes pour la détection précise de l'instant d'impact lors des chutes, en ciblant l'identification du moment exact de contact avec le sol afin de réduire les fausses alertes et d'optimiser l'intervention des services d'urgence.
Notre première contribution établit une base de référence robuste à l'aide de techniques classiques d'apprentissage automatique avec sélection rigoureuse des variables inertielles discriminantes, atteignant 99,5\% de précision. La deuxième contribution améliore le jeu de données UP-Fall et crée un nouveau jeu de données squelettiques 3D, avec annotations d'impact précises, accessible publiquement via Zenodo. La troisième contribution présente une architecture hybride STGCN-GRU-BiLSTM pour améliorer la modélisation spatio-temporelle des données squelettiques 3D.
Notre contribution majeure, Hypergraph-Mamba, intègre hypergraphes et modèles d'état-espace sélectifs, capturant efficacement les relations d'ordre supérieur entre articulations. Sa version allégée, DistillH-Mamba, préserve les connaissances spatio-temporelles essentielles tout en réduisant de 73,8\% le temps d'inférence, permettant le déploiement sur dispositifs embarqués.
Les validations expérimentales sur plusieurs jeux de données démontrent la robustesse et la capacité de généralisation de nos approches, fournissant des systèmes précis, efficaces et déployables pour la surveillance médicale et la gestion des chutes chez les personnes âgées.

\vspace{0.2cm}
\textbf{\large Mots clés :} Détection de chutes, détection d'impact, graphes spatio-temporels, hypergraphes, modèles d'état-espace, Mamba, distillation de connaissances relationnelles, données squelettiques 3D, apprentissage automatique, apprentissage profond, services d'urgence, personnes âgées.
\vspace{0.2cm}
\end{minipage}%
}

\end{document}